\documentclass{article}

\PassOptionsToPackage{round,authoryear}{natbib}
\usepackage[main, final]{neurips_2026}

\usepackage[utf8]{inputenc}
\usepackage[T1]{fontenc}
\usepackage{url}
\usepackage{microtype}

\usepackage{makecell}
\usepackage{booktabs}
\usepackage{longtable}
\usepackage{array}
\usepackage[table]{xcolor}
\usepackage[most]{tcolorbox}
\usepackage{graphicx}
\usepackage{tabularx}
\usepackage{float}

\newcommand{\best}[1]{\textbf{#1}}
\newcommand{\second}[1]{\underline{#1}}
\usepackage{mathtools}
\usepackage{mdframed}
\usepackage{amsthm, amsfonts, amssymb}
\usepackage{thmtools}
\usepackage{listings}
\floatstyle{plain}
\newfloat{algorithm}{tbp}{loa}
\floatname{algorithm}{Algorithm}
\definecolor{codecomment}{HTML}{26869A}
\definecolor{codekeyword}{HTML}{B51659}
\lstdefinestyle{cahmdcode}{
    language=Python,
    basicstyle=\fontsize{9}{11}\selectfont\ttfamily\color{black},
    keywordstyle=\color{codekeyword}\bfseries,
    commentstyle=\color{codecomment},
    mathescape=true, columns=fullflexible, keepspaces=true,
    showstringspaces=false, aboveskip=5pt, belowskip=5pt,
    numbers=none
}
\usepackage{enumitem}
\usepackage{etoc}
\usepackage{wrapfig}
\usepackage{caption}
\usepackage{tikz}
\usetikzlibrary{arrows.meta}

\usepackage[colorlinks,linktoc=all,pagebackref=true]{hyperref}
\usepackage[all]{hypcap}
\usepackage[nameinlink,capitalise, noabbrev]{cleveref}

\definecolor{darkgreen}{RGB}{0,75,0}
\definecolor{green}{RGB}{0,100,0}

\hypersetup{citecolor=darkgreen,linkcolor=darkgreen,urlcolor=darkgreen}

\declaretheoremstyle[
    spaceabove    = \parsep,
    spacebelow    = \parsep,
    bodyfont      = \normalfont\itshape,
]{theoremsty}

\declaretheoremstyle[
    spaceabove    = \parsep,
    spacebelow    = \parsep,
    bodyfont      = \normalfont,
]{normalsty}

\mdfdefinestyle{coloredstyle}{
    leftline          = false,
    rightline         = false,
    topline           = false,
    bottomline        = false,
    backgroundcolor   = gray!10,
    innertopmargin    = 1.5ex,
    innerbottommargin = 0.7ex,
    innerleftmargin   = 1.ex,
    innerrightmargin  = 1.ex,
    skipabove         = \topskip,
    skipbelow         = \parskip
}

\declaretheorem[name=Proposition, style=theoremsty, mdframed={style = coloredstyle}]{proposition}

\declaretheorem[name=Proposition, style=theoremsty, mdframed={style = coloredstyle}, numberwithin=section]{proposition_ap}
\declaretheorem[name=Corollary, style=theoremsty, mdframed={style = coloredstyle}, numberwithin=section]{corollary_ap}
\declaretheorem[name=Lemma, style=theoremsty, mdframed={style = coloredstyle}, numberwithin=section]{lemma_ap}

\expandafter\def\csname theHproposition_ap\endcsname{\theHsection.\arabic{proposition_ap}}
\crefname{proposition_ap}{Proposition}{Propositions}
\Crefname{proposition_ap}{Proposition}{Propositions}
\crefname{lemma_ap}{Lemma}{Lemmas}
\Crefname{lemma_ap}{Lemma}{Lemmas}

\declaretheorem[name=Remark, style=normalsty]{remark}

\etocframedstyle[1]{\textbf{\textsc{Table of Contents}}}
\etocsettocdepth{3}

\newcommand{\green}[1]{\textcolor{green}{#1}}
\newcommand{\blue}[1]{\textcolor{blue}{#1}}
\newcommand{\red}[1]{\textcolor{red}{#1}}

\newcommand{\calD}{\mathcal{D}}
\newcommand{\calI}{\mathcal{I}}
\newcommand{\calJ}{\mathcal{J}}
\newcommand{\calL}{\mathcal{L}}
\newcommand{\calN}{\mathcal{N}}
\newcommand{\calP}{\mathcal{P}}
\newcommand{\calV}{\mathcal{V}}
\newcommand{\calX}{\mathcal{X}}
\newcommand{\calZ}{\mathcal{Z}}
\newcommand{\bbE}{\mathbb{E}}
\newcommand{\bbI}{\mathbb{I}}
\newcommand{\bbN}{\mathbb{N}}
\newcommand{\bbR}{\mathbb{R}}
\newcommand{\lbra}[1]{\left[#1\right]}
\newcommand{\mbra}[1]{\left\{#1\right\}}
\newcommand{\sbra}[1]{\left(#1\right)}
\newcommand{\norm}[1]{\left\lVert #1 \right\rVert}
\newcommand{\abs}[1]{\left| #1\right|}
\newcommand{\dt}{\text{disc}}
\newcommand{\ct}{\text{cts}}

\newtcolorbox{xraycard}{
    enhanced,
    colback=gray!10,
    colframe=gray!10,
    arc=10pt,
    boxrule=0pt,
    left=6pt, right=6pt, top=3pt, bottom=3pt,
    width=\linewidth,
    before skip=3pt, after skip=3pt,
    shadow={2mm}{-2mm}{0mm}{gray!20}
}

\newtcolorbox{findingbox}[1]{
    enhanced,
    colback=white,
    colframe=black,
    arc=4pt,
    boxrule=0.6pt,
    attach boxed title to top left={xshift=3mm, yshift=-2mm},
    boxed title style={
        colframe=black,
        colback=white,
        boxrule=0.6pt,
        arc=2pt
    },
    title={\textbf{\sffamily\tiny #1}},
    coltitle=black,
    fontupper=\scriptsize\sffamily,
    left=2pt, right=2pt, top=4pt, bottom=2pt,
    valign=center,
    width=\linewidth
}

\newcommand{\xrayblock}[3]{
    \begin{xraycard}
        \begin{minipage}[c]{0.58\linewidth}
            \centering
            \begin{minipage}{0.32\linewidth}
                \centering \textbf{\tiny Original Frontal}\\[0pt]
                \includegraphics[width=\linewidth]{figures/figures_iu_xray/frontal_sample#1_original}
            \end{minipage}\hfill
            \begin{minipage}{0.32\linewidth}
                \centering \textbf{\tiny Missing Frontal}\\[0pt]
                \includegraphics[width=\linewidth]{figures/figures_iu_xray/frontal_sample#1_missing}
            \end{minipage}\hfill
            \begin{minipage}{0.32\linewidth}
                \centering \textbf{\tiny Imputed Frontal}\\[0pt]
                \includegraphics[width=\linewidth]{figures/figures_iu_xray/frontal_sample#1_imputed}
            \end{minipage}
        \end{minipage}
        \hfill
        \begin{minipage}[c]{0.40\linewidth}
            \begin{findingbox}{Original finding}
                #2
            \end{findingbox}
        \end{minipage}

        \vspace{2pt}

        \begin{minipage}[c]{0.58\linewidth}
            \centering
            \begin{minipage}{0.32\linewidth}
                \centering \textbf{\tiny Original Lateral}\\[0pt]
                \includegraphics[width=\linewidth]{figures/figures_iu_xray/lateral_sample#1_original}
            \end{minipage}\hfill
            \begin{minipage}{0.32\linewidth}
                \centering \textbf{\tiny Missing Lateral}\\[0pt]
                \includegraphics[width=\linewidth]{figures/figures_iu_xray/lateral_sample#1_missing}
            \end{minipage}\hfill
            \begin{minipage}{0.32\linewidth}
                \centering \textbf{\tiny Imputed Lateral}\\[0pt]
                \includegraphics[width=\linewidth]{figures/figures_iu_xray/lateral_sample#1_imputed}
            \end{minipage}
        \end{minipage}
        \hfill
        \begin{minipage}[c]{0.40\linewidth}
            \begin{findingbox}{Imputed finding}
                #3
            \end{findingbox}
        \end{minipage}
    \end{xraycard}
}

\title{Continuously-Augmented Hybrid Masked Diffusion Model for Data Imputation}

\author{Kijung Jeon \\
  Georgia Institute of Technology \\
  \texttt{kjeon@gatech.edu}
  \And
  Molei Tao \\
  Georgia Institute of Technology \\
  \texttt{mtao@gatech.edu}
}

\begin{document}

\maketitle

\begin{abstract}
Missing data is pervasive in real-world datasets, arising from sensor failures, image occlusions, and incomplete reporting. Completing such datasets requires generating plausible values for the missing entries conditioned on the observed ones, while preserving the observations exactly. Recent Gaussian diffusion imputers reconstruct missing values by progressively removing noise, with observed-value consistency handled through conditional training or sampling-time corrections such as clamping, projection, and repainting. Masked diffusion instead learns to fill masked entries from available context, directly reflecting the imputation task. To leverage this inductive bias for imputation, we introduce Continuously-Augmented Hybrid Masked Diffusion (CAHMD), a masked diffusion framework for hybrid data whose conditional sampler leaves observed coordinates unchanged by construction. CAHMD extends masked diffusion beyond purely discrete data by attaching coordinate-wise auxiliary continuous latents to masked entries, providing a denoising channel before values are revealed. When training data are partially observed, we also introduce observed-mask gating, an observed-data masked reconstruction principle that uses available entries as pseudo-missing targets and avoids repeated EM-style imputation steps. Across tabular, image, and image--caption benchmarks, CAHMD gives a strong reconstruction--perception--efficiency trade-off while reducing the training cost of EM-style self-imputation and the inference cost of repainting-style inner loops.\footnote{Code is available at \url{https://github.com/KraitGit/CAHMD}.}
\end{abstract}

\vspace{-10pt}
\section{Introduction \& Related Works}
\vspace{-5pt}
\label{sec:introduction}

Missing data imputation is naturally a conditional generation problem. Given observations $x_\Omega$ and an observation mask $O\in\{0,1\}^d$ with $\Omega=\{u\in[d]:O^u=1\}$, a model generates $\hat x_{\Omega^c}\sim p_\theta(\cdot\mid x_\Omega)$ to approximate the data conditional $p_{\rm data}(x_{\Omega^c}\mid x_\Omega)$, while preserving $\hat x_\Omega=x_\Omega$ exactly. This ``probabilistic yet constraint-preserving'' nature distinguishes imputation from standard unconditional generation. While diffusion models have recently become a dominant approach for imputation due to their generative capability, most existing diffusion-based imputation methods are built on continuous Gaussian noising processes. In practice, these methods fall into two broad approaches that differ in how they incorporate observed-data conditioning.

\textbf{Approach I: Conditional Training.} \quad
A direct approach is to train a diffusion model conditioned on the observed values and the mask, explicitly learning $p_\theta(x_{\Omega^c} \mid x_\Omega)$ \citep{tashiro2021csdi, zheng2022diffusion}. Conceptually, this targets the correct conditional distribution and can yield an exact sampler in the idealized limit where the learned backward process matches the true conditional backward process. Such models can preserve observed context exactly. Their generalization across missingness patterns depends on training coverage, especially when test masks differ from those used for training. This coverage issue also matters for masked diffusion; preserving observed values alone does not establish correct conditional sampling.

\textbf{Approach II: Unconditional Training with Conditional Sampling.} \quad
The second approach learns an unconditional prior $p_\theta(x)$ and performs imputation via approximate conditional sampling, including gradient guidance such as DPS \citep{chung2023diffusion}, decomposition methods such as DDRM \citep{kawar2022denoising} and DDNM \citep{wang2023zero}, and iterative projection strategies from constrained diffusion \citep{christopher2024constrained}. Rather than learning the true conditional backward process, these methods approximate $p_\theta(x_{t-1} \mid x_t, x_{\Omega}, t)$, with $t$ denoting the diffusion timestep, by adding inference-time consistency corrections, such as likelihood gradients, projections, or analytic updates. While effective, these corrections directly adjust intermediate samples to match the observations, which can introduce a mismatch with the learned unconditional backward dynamics. To better align generated values with the observed context, strong baselines such as RePaint \citep{lugmayr2022repaint} and DiffPuter \citep{zhang2025diffputer} use additional inner resampling loops, at the cost of increased inference time.

\textbf{Our Perspective: Masking as an Imputation Inductive Bias.} \quad
Imputation requires reconstructing missing values from observed context. Masked diffusion directly reflects this structure by learning to \textit{recover masked entries}, providing a natural inductive bias for imputation, while Gaussian diffusion learns to \textit{denoise corrupted values} conditioned on the observations. We therefore adapt a Masked Diffusion framework \citep{hoogeboom2021autoregressive, sahoo2024simple, chang2022maskgit} to the imputation problem, using mask-and-reveal dynamics that leave currently unmasked coordinates fixed while generating values for the remaining masked coordinates. When this framework is extended to hybrid data, however, continuous features pose a challenge: directly revealing a point prediction from a mask fixes the continuous value in one step, which can make reliable reconstruction difficult when the observed context is ambiguous. We address this limitation by introducing auxiliary continuous latent variables for masked coordinates, following the continuous augmentation in CADD \citep{zheng2025continuously}. The resulting framework, Continuously-Augmented Hybrid Masked Diffusion (CAHMD), refines continuous values through these latents while retaining the mask-and-reveal structure. Unlike CADD, which is a discrete-space generative model, CAHMD uses this augmentation for imputation with fixed observed coordinates, hybrid continuous--discrete variables, and incomplete-data training through observed-mask gating.

Our main contributions are summarized as follows:
\vspace{-5pt}
\begin{itemize}[leftmargin=12pt]
    \item \textbf{Hybrid masked diffusion for imputation.} We formulate imputation as conditional generation with a hard observed-coordinate constraint and introduce CAHMD, whose monotone masked backward process preserves observed entries by construction while the auxiliary latent \(z_t\) provides a denoising channel for continuous and hybrid values. This framework avoids the RePaint-style inference inner loops used by strong Gaussian diffusion baselines, significantly reducing the cost of conditional sampling.

    \item \textbf{Observed-mask gating for incomplete training data.} We introduce observed-mask gating, an observed-data masked reconstruction objective for CAHMD that further masks available entries and uses them as pseudo-missing targets. This preserves the masked conditional learning principle while avoiding repeated EM-style self-imputation, reducing the training cost for imputation from incomplete data.

\end{itemize}

\begin{figure}[!t]
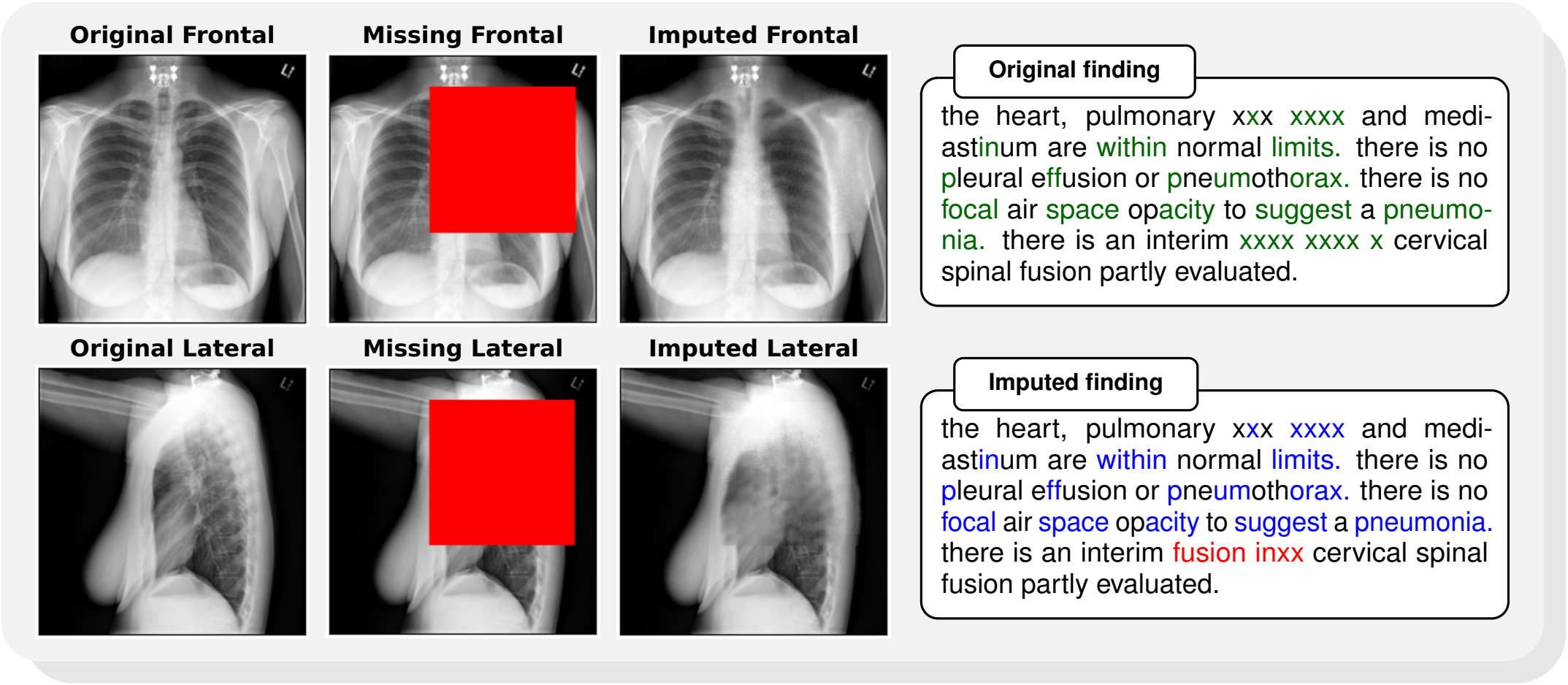

    \centering
    \begingroup
    \fontfamily{DejaVuSans-TLF}\selectfont
    \xrayblock{0006}
    {the heart, pulmonary x\green{x}x \green{xxxx} and mediast\green{in}um are \green{within} normal \green{limits.} there is no \green{p}leural e\green{ff}usion or \green{p}ne\green{um}oth\green{orax.} there is no \green{focal} air \green{space} op\green{acity} to \green{suggest} a \green{pneumonia.} there is an interim \green{xxxx} \green{xxxx} \green{x} cervical spinal fusion partly evaluated.}
    {the heart, pulmonary x\blue{x}x \blue{xxxx} and mediast\blue{in}um are \blue{within} normal \blue{limits.} there is no \blue{p}leural e\blue{ff}usion or \blue{p}ne\blue{um}oth\blue{orax.} there is no \blue{focal} air \blue{space} op\blue{acity} to \blue{suggest} a \blue{pneumonia.} there is an interim \red{fusion inxx} cervical spinal fusion partly evaluated.}
    \par
    \endgroup
    \vspace{1.0em}
    \caption{\textbf{Qualitative comparison of multimodal data imputation on the IU-Xray dataset.}
    CAHMD's in-sample scores are FID 18.4, LPIPS 0.147, and text token-matching accuracy 70.5\%.
    Red blocks mark masked image regions; \green{green} marks missing ground-truth text.
    Generated tokens are \blue{blue} when correct and \red{red} otherwise; `xxxx' denotes de-identified sensitive information.}
    \label{fig:sample_0008}
    \vspace{-20pt}
\end{figure}

\vspace{-10pt}
\section{Problem Formulation and Notations}
\vspace{-3pt}

\label{sec:problem_formulation}

\subsection{Problem Setup: Missing Data Imputation}
\vspace{-3pt}
We consider the task of probabilistic imputation from partially observed data. Let $\calX$ denote the space of complete data vectors with $d$ features. Let $x_0 = (x_0^u)_{u=1}^d \in \calX$ denote a complete data vector drawn from an unknown data distribution $p_{\text{data}}(x_0)$. In this task, we observe only a subset of coordinates specified by a binary mask $O \in \mbra{0,1}^d$, where $O^u=1$ denotes an observed feature and $O^u=0$ a missing one. We define the observed index set as $\Omega := \mbra{u \in [d] \mid O^u=1}$ and the partial observation as $x_\Omega := (x_0^u)_{u \in \Omega}$.

The goal is to learn a conditional model $p_\theta(\cdot\mid x_\Omega)$ approximating $p_{\rm data}(x_{\Omega^c}\mid x_\Omega)$, and generate a completed sample $\hat x\in\calX$ that preserves the observations:
\begin{equation*}
    \hat{x}_{\Omega^c}\sim p_\theta(\cdot\mid x_\Omega),\qquad\hat x_\Omega=x_\Omega.
\end{equation*}

\subsection{Hybrid Data Representation and Masked States}
We consider hybrid data containing both continuous and discrete features. The feature indices are partitioned as $[d] = \calI_\ct \sqcup \calI_\dt$. For each coordinate $u \in [d]$, the feature space is defined as
\begin{equation*}
    \calX_u :=
    \begin{cases}
    \bbR, & u \in \calI_\ct,\\
    \calV_u, & u \in \calI_\dt,
    \end{cases}
    \qquad
    \calX := \prod_{u=1}^d \calX_u,
\end{equation*}
where $\calV_u$ is the finite vocabulary for discrete coordinate $u \in \calI_\dt$. To represent masked states, we introduce a mask symbol $m \notin \calX_u$ and define the extended feature spaces $\tilde{\calX}_u := \calX_u \cup \mbra{m}$ with $\tilde{\calX} := \prod_{u=1}^d \tilde{\calX}_u$. At diffusion timestep $t\in\{0,\ldots,T\}$, with terminal timestep $T$, let $M_t\in\mbra{0,1}^d$ denote the diffusion mask, whose dynamics are described in \cref{subsec:cahmd_framework}. The coordinate-wise operator $\mathsf{mask}(\cdot,\cdot): \tilde{\calX} \times \mbra{0,1}^d \to \tilde{\calX}$ leaves $x^u$ unchanged when $M_t^u=0$ and replaces it with $m$ when $M_t^u=1$. For a diffusion state $x_t$, its mask is uniquely recovered as $M_t^u=\bbI(x_t^u=m)$.

\vspace{-5pt}
\section{Continuously-Augmented Hybrid Masked Diffusion}
\vspace{-5pt}

\label{sec:main_results}

\begin{figure}[t]
  \centering
  \includegraphics{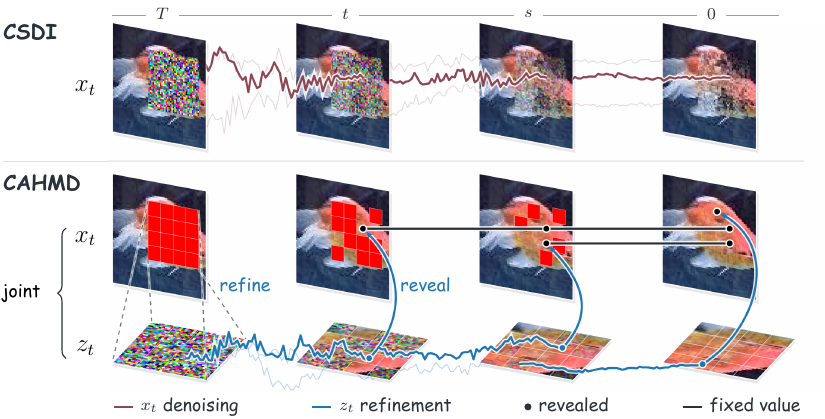}
  \caption{\textbf{Conditional imputation: Gaussian denoising vs. latent refinement and reveal.} \textbf{Top:} CSDI jointly denoises all missing values from Gaussian noise via $p_\theta(x_s\mid x_t,t)$, conditioned on the observations. \textbf{Bottom:} CAHMD refines latents before revealing missing values via $p_\theta(x_s\mid x_t,z_t,t)$. Revealed values remain fixed and guide subsequent predictions. Red patches indicate masks.}
  \label{fig:csdi_cahmd_comparison}
  \vspace{-8pt}
\end{figure}

\suppressfloats[t]
\begin{figure}[t]
  \centering
  \includegraphics[width=\linewidth]{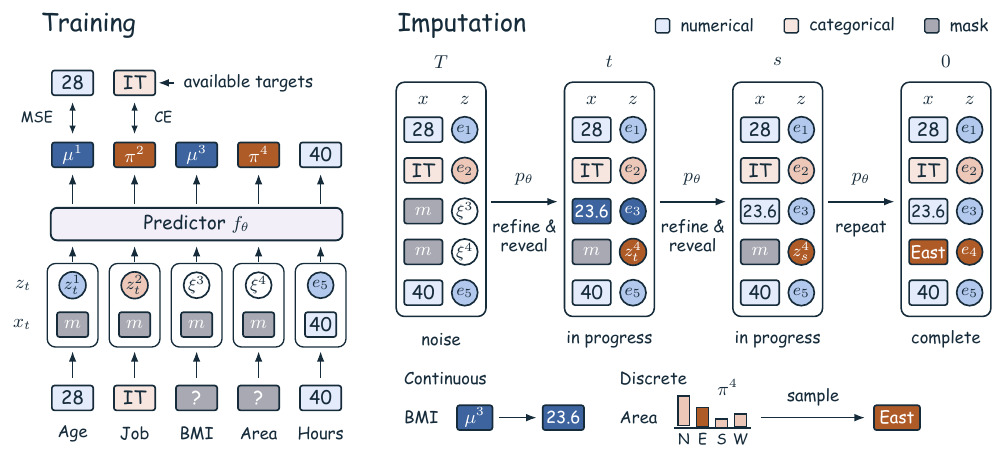}
  \caption{\textbf{CAHMD algorithm overview.} Training uses observed-mask gating to reconstruct masked observed entries; imputation refines latents and reveals missing values while keeping unmasked entries fixed. Here, $\xi^u\sim\mathcal{N}(0,I)$ denotes Gaussian noise and $e_u=e(x_0^u)$ the clean embedding. Dark colors (\textcolor[HTML]{3D649F}{\rule{0.6em}{0.6em}}\,\textcolor[HTML]{AF5B28}{\rule{0.6em}{0.6em}}) highlight predictions, refinement, and reveals.}
  \label{fig:cahmd_overview}
  \vspace{-35pt}
\end{figure}
Imputation uses available context to fill missing entries, which can then help reconstruct the rest, making masked diffusion's mask-and-reveal dynamics a natural starting point. Extending this structure from discrete tokens to hybrid data, however, raises a difficulty: a direct point-prediction reveal fixes a continuous value without first sufficiently refining it. CAHMD therefore attaches a continuous latent to each masked entry, allowing the model to refine its prediction before revealing and fixing the value (\cref{fig:cahmd_overview,fig:csdi_cahmd_comparison}). In this formulation, the masked data state $x_t$ and continuous latent $z_t\in\calZ$ together form the \textit{augmented state} $s_t:=(x_t,z_t)\in\tilde{\calX}\times\calZ$, with clean latent $z_0=e(x_0)$ defined using identity embeddings for continuous features and token embeddings for discrete features.

We first describe the forward and backward dynamics assuming access to complete data $x_0$ (\cref{subsec:cahmd_framework,subsec:training_loss}), then address training on incomplete data and conditional imputation in \cref{sec:imputation_adaptation}.
\par
\vspace{-5pt}
\subsection{Forward Dynamics of CAHMD}
\label{subsec:cahmd_framework}

CAHMD progressively masks $x_t$ and adds Gaussian noise to masked coordinates of $z_t$. We first define coordinate-wise updates, then describe how masking is shared within groups.

\textbf{Monotone Masking.} \quad
Following absorbing masked diffusion \citep{austin2021structured,sahoo2024simple}, we progressively mask coordinates starting from $M_0=0$. Once masked, a coordinate stays masked; otherwise, it remains unmasked with probability $\alpha_t\in[0,1]$ at step $t$:
\begin{equation*}
    q(M_t^u=1 \mid M_{t-1}^u) =
    \begin{cases}
        1 - \alpha_t, & \text{if } M_{t-1}^u = 0, \\
        1, & \text{if } M_{t-1}^u = 1.
    \end{cases}
\end{equation*}
The cumulative keep probability is $\bar\alpha_t=\prod_{i=1}^t\alpha_i$, with $\bar\alpha_0=1$ and $0\leq\bar\alpha_T\le\bar\alpha_t<1$ for $t\ge1$. We update $x_t=\mathsf{mask}(x_{t-1},M_t)$, preserving unmasked values and replacing masked ones with $m$.

\textbf{Forward Gaussian Noising of the Latent.} \quad
Following the continuous augmentation principle of CADD \citep{zheng2025continuously}, we pair masking with continuous noising to enable refinement before reveal. The latent retains its clean embedding $z_0^u=e_u(x_0^u)$ while a coordinate is unmasked; once masked, it carries a noisy version of that embedding. We control the noise level through a nonincreasing cumulative signal schedule $\bar\gamma_t(u)$, with $\bar\gamma_0(u)=1$ and $0\le\bar\gamma_t(u)<1$ for $t\ge1$. At any fixed time $t$, we sample the forward marginal directly as
\begingroup
\setlength{\abovedisplayskip}{4pt}
\setlength{\belowdisplayskip}{4pt}
\setlength{\abovedisplayshortskip}{3pt}
\setlength{\belowdisplayshortskip}{3pt}
\begin{equation}
\label{eq:latent_forward_marginal}
z_t^u\sim q(z_t^u\mid z_0^u,M_t^u)=
\begin{cases}
\delta(z_t^u-z_0^u), & M_t^u=0,\\
\calN\bigl(z_t^u;\sqrt{\bar\gamma_t(u)}z_0^u,(1-\bar\gamma_t(u))I\bigr), & M_t^u=1.
\end{cases}
\end{equation}
\endgroup
Newly masked coordinates jump to this noise level; already masked coordinates take a Gaussian step with signal factor $\gamma_t(u)=\bar\gamma_t(u)/\bar\gamma_{t-1}(u)$ (set to $1$ when the denominator is zero). This makes the marginal independent of the first masking time; see \cref{app:eq:latent_forward_transition} for the stepwise kernels.

\textbf{Independent and Grouped Masking.} \quad
In imputation tasks, missing entries may often occur together, for example in occluded image regions or missing time intervals. As noted by \citet{tashiro2021csdi}, matching training masks to missingness patterns can help the model learn the conditional distributions needed at test time. To use this inductive bias for imputation, we apply grouped masking with a partition $W=\{P_1,\ldots,P_K\}\sim p(w)$ sampled independently of $x_0$, with disjoint groups satisfying $\bigsqcup_{k=1}^K P_k=[d]$. Define the coordinate-to-group map by $g_W(u)=k$ for $u\in P_k$.

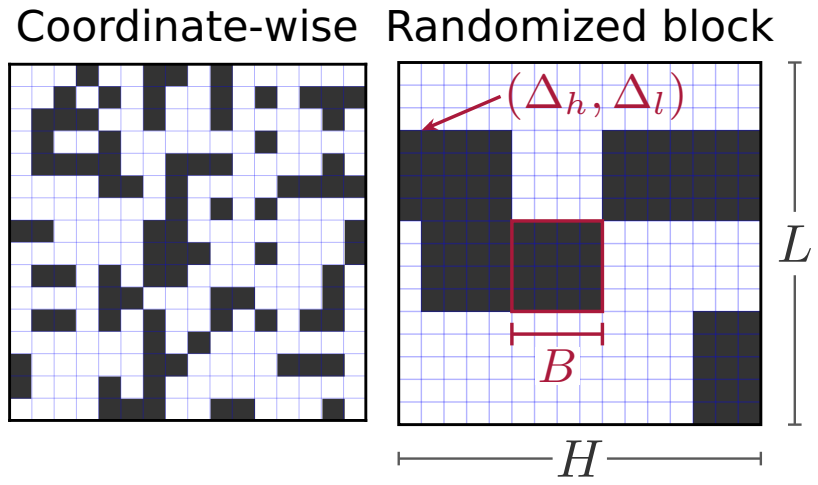
\begin{wrapfigure}[11]{r}{0.38\textwidth}
  \vspace{-15pt}
  \centering
  \makebox[\linewidth][l]{\begin{minipage}{0.94\linewidth}
  {\color{black}\fontfamily{DejaVuSans-TLF}\selectfont
  \begin{minipage}[t]{0.48\linewidth}
    \centering
    {\fontsize{8}{10}\selectfont\makebox[\linewidth][c]{Coordinate-wise}\par}\vspace{3pt}
    \includegraphics[width=\linewidth,viewport=307 464 495 651,clip]{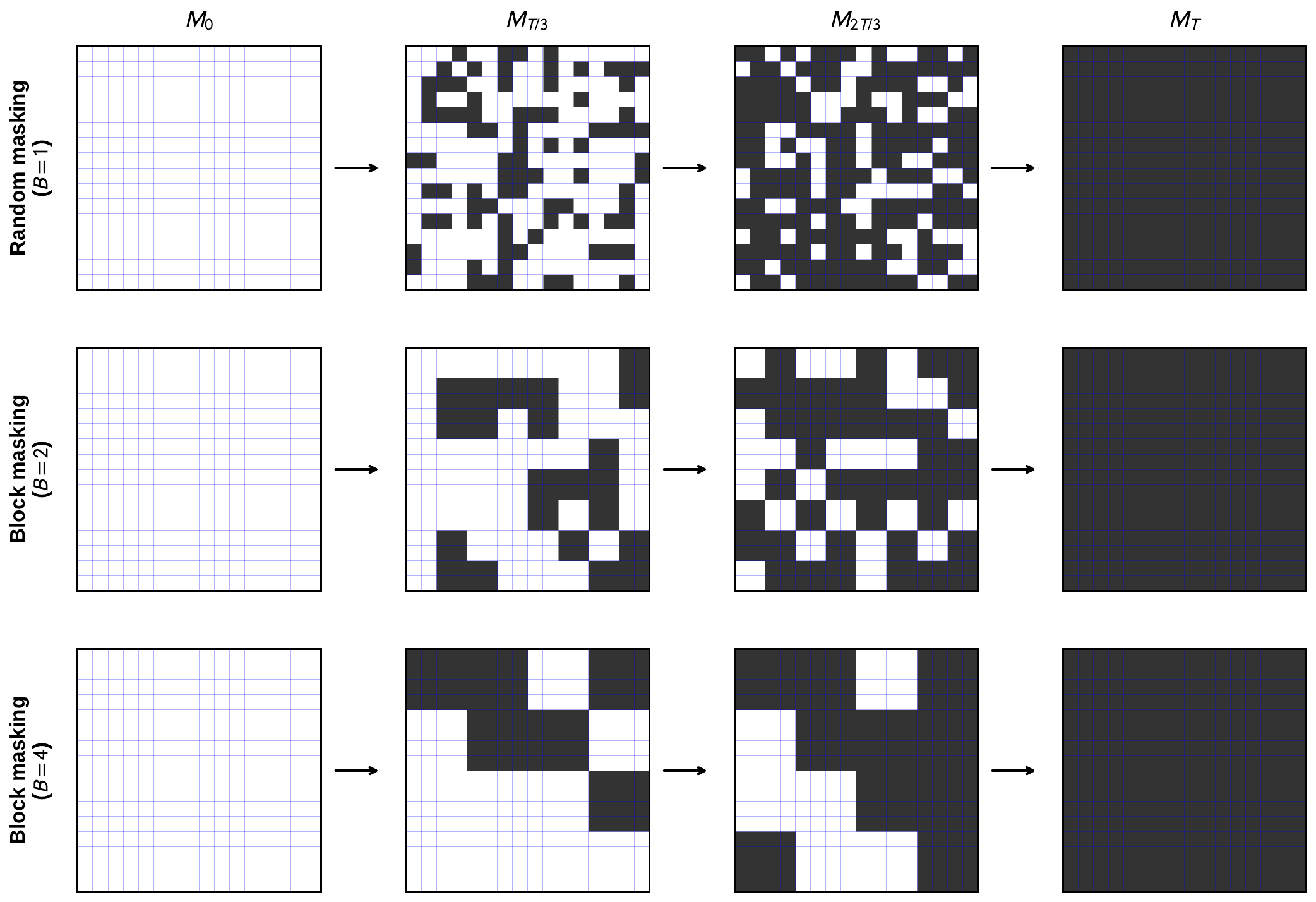}
  \end{minipage}\hfill
  \begin{minipage}[t]{0.48\linewidth}
    \centering
    {\fontsize{8}{10}\selectfont\makebox[\linewidth][c]{Randomized block}\par}\vspace{3pt}
    \begin{tikzpicture}[x=\dimexpr\linewidth/16\relax,y=-\dimexpr\linewidth/16\relax,
        dimension/.style={draw=black!65,line width=0.45pt},
        accent/.style={draw={rgb,255:red,170;green,64;blue,59},line width=0.65pt},
        accent label/.style={text={rgb,255:red,170;green,64;blue,59},fill=white,inner sep=0.5pt,
          font=\fontsize{9}{11}\selectfont}]
      \path[use as bounding box] (0,0) rectangle (16,18.6);
      \begin{pgfinterruptboundingbox}
        \begin{scope}
          \clip (0,0) rectangle (16,16);
          \fill[white] (0,0) rectangle (16,16);
          \foreach \x/\y in {-3/3,1/3,9/3,13/3,1/7,5/7,13/11,13/15} {
            \fill[black!80] (\x,\y) rectangle ++(4,4);
          }
          \foreach \k in {1,...,15} {
            \draw[blue,opacity=0.3,line width=0.27pt] (\k,0) -- (\k,16);
            \draw[blue,opacity=0.3,line width=0.27pt] (0,\k) -- (16,\k);
          }
        \end{scope}
        \draw[black,line width=0.55pt] (0,0) rectangle (16,16);
        \draw[dimension] (17.2,0) -- (17.8,0) (17.2,16) -- (17.8,16);
        \draw[dimension] (17.5,0) -- (17.5,6.6) (17.5,9.4) -- (17.5,16);
        \node[text=black!80,fill=white,inner sep=0.3pt] at (17.5,8) {$L$};
        \draw[dimension] (0,17.2) -- (0,17.8) (16,17.2) -- (16,17.8);
        \draw[dimension] (0,17.5) -- (6.8,17.5) (9.2,17.5) -- (16,17.5);
        \node[text=black!80,fill=white,inner sep=0.3pt] at (8,17.5) {$H$};
        \draw[accent,-{Stealth[length=3pt,width=2.3pt]}] (4.5,1.5) -- (1,3);
        \node[accent label,fill=none,anchor=west] at (4.5,1.5) {$(\Delta_h,\Delta_l)$};
        \draw[accent] (5,7) rectangle (9,11);
        \draw[accent] (5,11.5) -- (5,12.5) (9,11.5) -- (9,12.5);
        \draw[accent] (5,12) -- (9,12);
        \node[accent label] at (7,13.4) {$B$};
      \end{pgfinterruptboundingbox}
    \end{tikzpicture}
  \end{minipage}\par}
  \end{minipage}}\par
  \captionsetup{font=normalsize,skip=3pt}
  \vspace{-2.05pt}
  \caption{\textbf{Masking schemes.} Dark cells are masked; right: $B=4$, offset $(1,3)$.}
  \label{fig:masking_schemes}
  \vspace{-6pt}
\end{wrapfigure}

Given $W$, group masks $G_t^k$ follow the same absorbing transition independently: $q(G_t\mid G_{t-1},W)=\prod_{k=1}^K q(G_t^k\mid G_{t-1}^k,W)$. Set $M_t^u:=G_t^{g_W(u)}$, so each group is masked and revealed together. \Cref{fig:masking_schemes} illustrates two representative masking schemes.

\Needspace{11\baselineskip}
\noindent\textbf{Coordinate-wise Masking} (General Data): \(p(w)\) is degenerate on the singleton partition \(\Pi=\mbra{\mbra{1},\dots,\mbra{d}}\), so \(K=d\) and \(g_W(u)=u\), recovering feature-wise independent masking.

\noindent\textbf{Randomized Block Masking} (Grid Data): For an $H\times L$ lattice ($d=HL$), sample a block size $B$ uniformly from $\{1,\ldots,B_{\max}\}$, where $B_{\max}$ is the maximum. Given $B$, sample the horizontal and vertical offsets $\Delta_h,\Delta_l$ independently and uniformly from $\{0,\ldots,B-1\}$. This sampling procedure induces $p(w)$ over the resulting grid partitions (\cref{app:fig:masking_mechanism}).

\WFclear
\vspace{-5pt}
\subsection{Backward Dynamics of CAHMD}
\label{subsec:training_loss}
The masking and latent-noising updates in \cref{subsec:cahmd_framework} define the joint forward transition $q(s_t\mid s_{t-1},x_0,W)=\sum_{M_t}q(M_t\mid M_{t-1},W)\allowbreak\,q(z_t\mid z_{t-1},M_{t-1},M_t,x_0)\allowbreak\,\delta\!\left(x_t-\mathsf{mask}(x_{t-1},M_t)\right)$. From this process, we derive the corresponding backward posterior $q(s_{t-1}\mid s_t,x_0,W)$ in the factorized form below, with details in \cref{app:prop:Backward factorization,app:lem:Exact backward transition kernel of z}.
\begingroup
\mdfsetup{nobreak=true}
\setlength{\abovedisplayskip}{5pt}
\setlength{\belowdisplayskip}{5pt}
\setlength{\abovedisplayshortskip}{3pt}
\setlength{\belowdisplayshortskip}{3pt}
\begin{proposition}[Backward Decomposition]
\label{prop:backward_decomposition}
    Given the partition $W$, the exact backward kernel factorizes as:
    \begin{equation*}
        \resizebox{\linewidth}{!}{$\displaystyle
        q(s_{t-1} \mid s_t, x_0, W)
        = \mkern-10mu\sum_{M_{t-1}\in\{0,1\}^d}\mkern-10mu q(M_{t-1} \mid M_t, W)\,
        q(z_{t-1} \mid z_t, M_{t-1}, M_t, x_0)\,
        \delta\Bigl(x_{t-1} - \mathsf{mask}(x_0, M_{t-1})\Bigr).
        $}
    \end{equation*}
    Here, the joint latent denoising kernel is the product over coordinates of the following kernels:
    \begin{equation}
\label{eq:backward_latent}
        q(z_{t-1}^u \mid z_t^u, M_{t-1}^u, M_t^u, x_0^u)
        =
        \begin{cases}
            \delta(z_{t-1}^u - z_0^u), & \quad \text{if } M_t^u=0, \\
            \delta(z_{t-1}^u - z_0^u), & \quad \text{if } M_{t-1}^u = 0,\ M_t^u=1, \\
            \calN(z_{t-1}^u; \tilde{\mu}_t^u, \tilde{\beta}_t(u) I), & \quad \text{if } M_{t-1}^u = M_t^u=1,
        \end{cases}
    \end{equation}
    where the posterior parameters are defined using $\gamma_t(u)$ and $\bar{\gamma}_t(u)$:
    \begin{equation*}
        \resizebox{\linewidth}{!}{$\displaystyle
        \tilde{\mu}_t^u := \frac{\sqrt{\bar{\gamma}_{t-1}(u)}(1-\gamma_t(u))}{1-\bar{\gamma}_t(u)} z_0^u + \frac{\sqrt{\gamma_t(u)} (1-\bar{\gamma}_{t-1}(u)) }{1-\bar{\gamma}_t(u)} z_t^u,
        \qquad \tilde{\beta}_t(u) := \frac{(1-\bar{\gamma}_{t-1}(u))(1-\gamma_t(u))}{1-\bar{\gamma}_t(u)}.
        $}
    \end{equation*}
\end{proposition}
\endgroup
With \(k=g_W(u)\), the mask transition \(q(M_{t-1}^u \mid M_t^u,W)=q(G_{t-1}^k \mid G_t^k,W)\) operates independently on groups, as derived in \cref{app:lem:Exact backward transition of the mask}. For a masked group, the reveal probability is $q(G_{t-1}^k=0\mid G_t^k=1,W)=(\bar\alpha_{t-1}-\bar\alpha_t)/(1-\bar\alpha_t)$. Thus, given $x_0$ and $W$, the mask transition above and the latent transition in \cref{eq:backward_latent} give closed-form backward updates, so learning reduces to predicting the clean data $x_0$ from $s_t$.

\noindent\textbf{Learned Backward Kernel.} \quad
CAHMD therefore learns a clean-data predictor and plugs it into the closed-form backward dynamics via
\begin{equation}
\label{eq:learned_backward_kernel}
    p_\theta(s_{t-1} \mid s_t, t, W) := \int q(s_{t-1} \mid s_t, x_0, W)\, p_\theta(x_0 \mid s_t, t) \, dx_0.
\end{equation}
In practice, one backward step predicts \(\hat{x}_0 \sim p_\theta(\cdot \mid s_t,t)\) and then samples \(s_{t-1}\sim q(\cdot \mid s_t,\hat{x}_0,W)\).

\textbf{Clean Data Predictor Parameterization.} \quad
A shared network $(\mu_\theta,\pi_\theta)=f_\theta(s_t,t)$ parameterizes the clean-data predictor, which factorizes as $p_\theta(x_0\mid s_t,t)=\prod_{u=1}^d p_\theta(x_0^u\mid s_t,t)$. On masked coordinates, continuous heads output point predictions and discrete heads output categorical probabilities:
\begin{equation*}
    p_\theta(x_0^u \mid s_t,t) = \delta\!\left(x_0^u-\mu_\theta^u(s_t,t)\right),\ u\in\calI_\ct
    \qquad
    p_\theta(x_0^u \mid s_t,t) = \mathrm{Cat}\!\left(x_0^u;\pi_\theta^u(s_t,t)\right),\ u\in\calI_\dt.
\end{equation*}
The heads above apply only when $M_t^u=1$; for $M_t^u=0$, the predictor copies $x_t^u$ exactly, preserving the currently unmasked value and its clean embedding in the backward step.
\vspace{-5pt}
\subsection{Hybrid Path Matching and Training Objective}
\label{subsec:training_objective}
\vspace{-5pt}
Although maximizing an ELBO is a natural training objective, continuous reveals place Dirac masses at the predicted values, making the KL divergence infinite when predictions differ from the targets. We therefore use \textit{hybrid path matching}, comparing $q(s_{t-1}\mid s_t,x_0,W)$ and $p_\theta(s_{t-1}\mid s_t,t,W)$ with a distance that accounts for both continuous and discrete features.

\textbf{Hybrid metric.} For $\tau,\epsilon_\ct,\epsilon_\dt>0$, let $\epsilon_u$ be the weight for feature $u$. Set $r_u(m)=0$, $r_u(x)=x$ for continuous values, and $r_u(x)=\operatorname{onehot}(x)/\sqrt2$ for categories. Define
\begingroup
\setlength{\belowdisplayskip}{4pt}
\setlength{\belowdisplayshortskip}{4pt}
\begin{equation*}
 \Phi_u(s^u):=(\sqrt\tau\,\bbI(x^u=m),r_u(x^u),\sqrt{\epsilon_u}z^u),
 \qquad d(s,\hat s)^2:=\sum_u\|\Phi_u(s^u)-\Phi_u(\hat s^u)\|^2.
\end{equation*}
\endgroup
Under this choice, the metric naturally compares whether coordinates are masked, their numerical or categorical values, and the distance between their continuous latents. By \cref{prop:hybrid_traj_objective_rigorous}, the loss below bounds the generation error under the stated assumptions.
\vspace{-5pt}
\begingroup
\mdfsetup{nobreak=true}
\setlength{\abovedisplayskip}{5pt}
\setlength{\belowdisplayskip}{5pt}
\setlength{\abovedisplayshortskip}{3pt}
\setlength{\belowdisplayshortskip}{3pt}
\begin{proposition}[Explicit CAHMD Training Loss and Error Bound]
\label{prop:training_loss}
Let $t \sim \text{Unif}(\{1, \dots, T\})$, $W \sim p(w)$, $x_0 \sim p_{\text{data}}$, and $s_t \sim q(\cdot \mid x_0, W)$ with induced mask $M_t$. Define the hybrid path matching loss
\begin{equation*}
    \begin{aligned}
    \calL_{\epsilon, \tau}(\theta) := \mathbb{E}\bigg[
    &\sum_{u \in \calI_{\dt}} M_t^u \Gamma_t^{\epsilon, \tau}(u)\,
    \ell_{\text{CE}}\Bigl(x_0^u; \pi_\theta^u(s_t, t)\Bigr)  + \sum_{u \in \calI_{\ct}} M_t^u \Lambda_t^{\epsilon, \tau}(u)\,
    \norm{x_0^u - \mu_\theta^u(s_t, t)}^2
    \bigg],
    \end{aligned}
\end{equation*}
with time-dependent weights
\begin{equation*}
    \Gamma_t^{\epsilon,\tau}(u):=\rho_t^{\rm flip}(1+\epsilon_\dt\Delta_u^2)+\rho_t^{\rm keep}\epsilon_\dt A_t(u)^2\Delta_u^2,
    \quad
    \Lambda_t^{\epsilon,\tau}(u):=\rho_t^{\rm flip}(1+\epsilon_\ct)+\rho_t^{\rm keep}\epsilon_\ct A_t(u)^2
\end{equation*}
where $\Delta_u := \sup_{x, \hat{x} \in \calV_u} \norm{e_u(x) - e_u(\hat{x})}_2$ is the discrete embedding diameter, and the schedule terms are defined as:
\begin{equation*}
    \rho_t^{\text{flip}} := \frac{\bar{\alpha}_{t-1} - \bar{\alpha}_t}{1-\bar{\alpha}_t}, \qquad
    \rho_t^{\text{keep}} := \frac{1-\bar{\alpha}_{t-1}}{1-\bar{\alpha}_t}, \qquad
    A_t(u) := \frac{\sqrt{\bar{\gamma}_{t-1}(u)}(1-\gamma_t(u))}{1-\bar{\gamma}_t(u)}.
\end{equation*}
Under the moment and kernel-stability assumptions stated in \cref{prop:hybrid_traj_objective_rigorous}, the generation error satisfies
\begin{equation*}
 W_{1,d}^2(q(s_0),p_\theta(s_0))
 \lesssim \calL_{\epsilon,\tau}(\theta)+\mathcal C_{\rm prior},
\end{equation*}
where $\mathcal C_{\rm prior}:=\mathbb E_W[W_{2,d}^2(q(s_T\mid W),p(s_T\mid W))]$ quantifies the prior mismatch and $W_{p,d}$ denotes the $p$-Wasserstein distance with metric $d$.
\end{proposition}
\endgroup

In practice, we adopt the following stabilized weights: $\Gamma_t(u)=1$ and $\Lambda_t(u)=2\rho_t^{\rm flip}+\rho_t^{\rm keep}A_t(u)^2$, and denote the resulting loss by $\calL$. These weights give $\calL_{\epsilon,\tau}\le\max\{\epsilon_\ct,1+\epsilon_\dt\Delta_{\max}^2\}\calL$, where $\Delta_{\max}:=\max_{u\in\calI_\dt}\Delta_u$. We discuss the rationale and empirical ablations in \cref{app:tab:raw_weight_sweep}.
\vspace{-5pt}
\begin{figure}[!t]
    \centering
    \includegraphics[width=\textwidth]{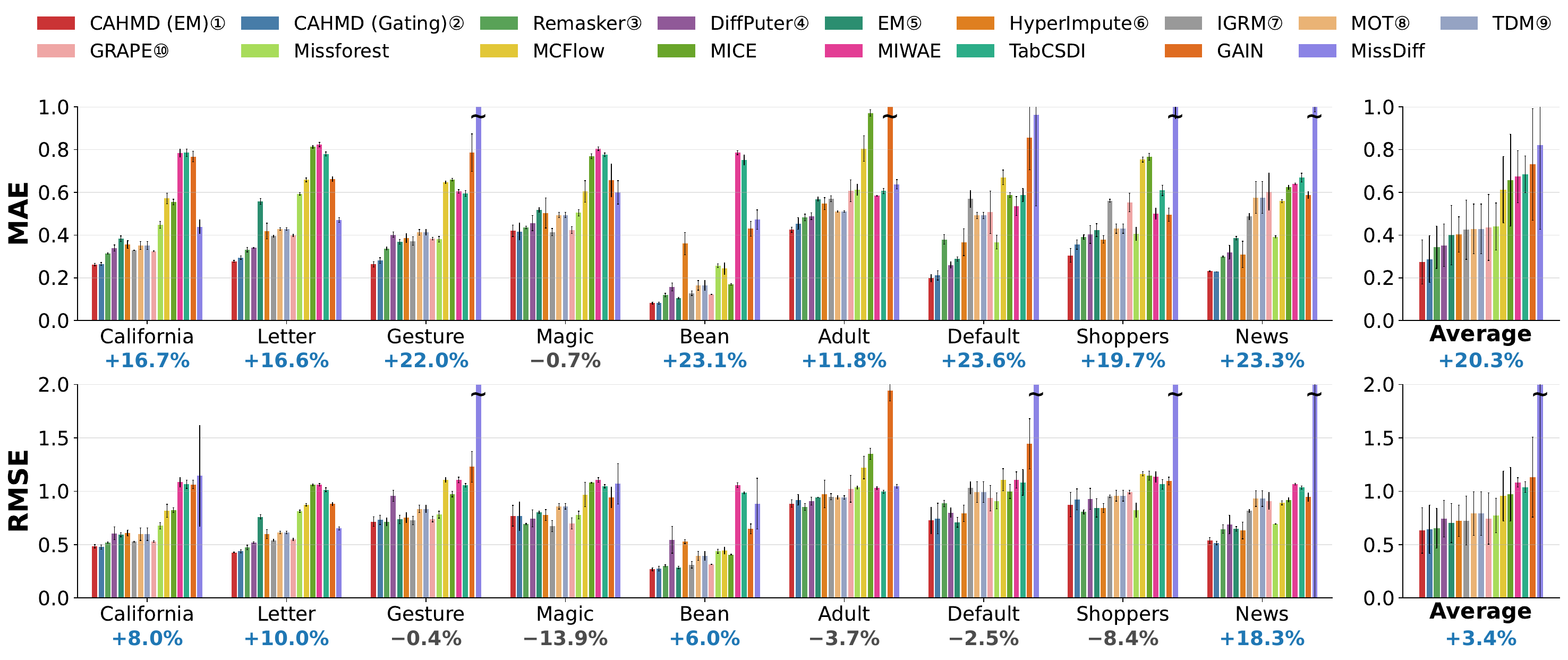}
    \caption{\textbf{Imputation performance on tabular datasets under MNAR setting.} The bar plot represents the train (in-sample) MAE $(\downarrow)$, RMSE $(\downarrow)$. The results are obtained with a missing rate of 30\% and averaged over 5 independent random missingness, where the error bar represents the standard deviation. Percentages show error reduction of the better CAHMD variant versus the best non-CAHMD baseline; negative values indicate higher error.}
    \label{fig:tabular_mnar_results}
    \vspace{-15pt}
\end{figure}
\Needspace{5\baselineskip}
\subsection{Adaptation to Missing Data Imputation}
\label{sec:imputation_adaptation}
\textbf{Learning from Incomplete Data.} \quad
The complete-data objective in \cref{prop:training_loss} requires clean targets that are unavailable at missing coordinates. To obtain supervision from incomplete examples, we instead use the entries that are observed, following the principle of learning from observed data in CSDI \citep{tashiro2021csdi} and Ambient Diffusion \citep{daras2023ambient}. In CAHMD, we similarly further mask observed entries and reconstruct their known values from the remaining context. This \emph{observed-mask gating} retains the mask-and-predict structure of masked generative models \citep{hoogeboom2021autoregressive,sahoo2024simple,chang2022maskgit}, using known observed values as reconstruction targets. For observation mask $O$, define the effective training mask $\widetilde M_t:=M_t\vee(1-O)$ and set $x_t=\mathsf{mask}(x_0,\widetilde M_t)$. Observed coordinates follow the forward corruption; originally missing coordinates remain masked with independent $z_t^u\sim\calN(0,I)$, the zero-signal limit used when clean values are unavailable. The gate $O^u\widetilde M_t^u$ selects masked observed entries for the reconstruction loss:
\begingroup
\thinmuskip=1mu
\medmuskip=2mu
\thickmuskip=3mu
\setlength{\abovedisplayskip}{5pt}
\setlength{\belowdisplayskip}{5pt}
\begin{equation*}
 \calL_{\rm obs}(\theta):=\mathbb E\!\left[
 \sum_{u\in\calI_\dt}\mkern-4mu O^u\widetilde M_t^u\Gamma_t(u)
 \ell_{\rm CE}(x_0^u;\pi_\theta^u(s_t,t,\widetilde M_t))+
 \mkern-2mu\sum_{u\in\calI_\ct}\mkern-4mu O^u\widetilde M_t^u\Lambda_t(u)
 |x_0^u-\mu_\theta^u(s_t,t,\widetilde M_t)|^2\right].
\end{equation*}
\endgroup
We remark that when all training entries are observed ($O=\mathbf{1}$), $\widetilde M_t=M_t$ and $O^u\widetilde M_t^u=M_t^u$, so $\calL_{\rm obs}$ reduces to the complete-data objective $\calL$.

\vspace{-4pt}
\textbf{EM-style alternative.} \quad
Another option is to alternate between imputing originally missing entries with the current model and optimizing $\calL$ on the completed data, as in DiffPuter \citep[Section~3.2]{zhang2025diffputer}. This directly uses the complete-data objective but requires repeated imputation steps. We use observed-mask gating by default and evaluate this EM-style variant in our tabular experiments.

\vspace{-4pt}
\noindent\textbf{Conditional Imputation.} \quad
We now describe how to use the learned model for conditional imputation. Starting at $t=T$, we set $M_T=1-O$ and initialize $(x_T^u,z_T^u)$ as $(x_0^u,e_u(x_0^u))$ for observed entries and $(m,\xi^u)$ otherwise, with independent $\xi^u\sim\calN(0,I)$. The backward updates in \cref{prop:backward_decomposition} then preserve observed values. With the singleton partition $W$ (coordinate-wise masking or block masking with $B=1$), exact conditional sampling holds under the following assumptions.
\par
\begingroup
\mdfsetup{skipabove=3pt,skipbelow=3pt}
\begin{proposition}[Validity of Conditional Sampling; \cref{app:prop:exact_conditional_sampling}]
\label{prop:conditional_validity}
Let $\bar\gamma_T=0$ and $0<\bar\alpha_T<1$. If $p_\theta(s_{t-1}\mid s_t,t,W)=q(s_{t-1}\mid s_t,W)$ at every backward step, the sampler above yields $\hat x_{\Omega^c}\sim p_{\rm data}(\cdot\mid x_\Omega)$ with $\hat x_\Omega=x_\Omega$.
\end{proposition}
\endgroup
\vspace{-2pt}
We summarize our training loss and conditional imputation in \cref{alg:gated_training,alg:conditional_imputation}.
\vspace{4pt}
\begingroup
\setlength{\intextsep}{0pt}
\begin{figure}[H]
\centering
\crefname{equation}{Eq.}{Eqs.}
\begin{minipage}[t]{0.485\linewidth}
\hrule height 0.8pt
\vspace{2pt}
\captionsetup{type=algorithm,position=top,skip=3pt,labelfont=bf,labelsep=space,justification=raggedright,singlelinecheck=false}
\caption{Training loss (Observed-Gating)}
\label{alg:gated_training}
\hrule height 0.4pt
\begin{lstlisting}[style=cahmdcode,aboveskip=2pt,belowskip=0pt]
# $x_0$: observed entries; $O$: observed mask
$t\sim\mathrm{Unif}(1,\ldots,T),\quad W\sim p(w)$
$M_t\sim q(\cdot\mid W),\quad\widetilde M_t=M_t\vee(1-O)$
$x_t=\mathsf{mask}(x_0,\widetilde M_t),\quad z_t\sim\calN(0,I)$
# noise_latents via $\text{\cref{eq:latent_forward_marginal}}$
$z_t[O]=$ noise_latents($x_0[O],\widetilde M_t[O],t$)
$\mu,\pi=f_\theta(x_t,z_t,t,\widetilde M_t)$
loss = $\sum_{u\in\calI_\ct} (O\odot\widetilde M_t)^u\Lambda_t(u)|x_0^u-\mu^u|^2$
loss += $\sum_{u\in\calI_\dt} (O\odot\widetilde M_t)^u\Gamma_t(u)\ell_{\rm CE}(x_0^u;\pi^u)$
return loss
\end{lstlisting}
\end{minipage}\hfill
\begin{minipage}[t]{0.485\linewidth}
\hrule height 0.8pt
\vspace{2pt}
\captionsetup{type=algorithm,position=top,skip=3pt,labelfont=bf,labelsep=space,justification=raggedright,singlelinecheck=false}
\caption{Imputation}
\label{alg:conditional_imputation}
\hrule height 0.4pt
\begin{lstlisting}[style=cahmdcode,aboveskip=2pt,belowskip=0pt]
# $x_0$: observed entries; $O$: observed mask
# $W$: specified partition in $\operatorname{supp}p(w)$
$M_{T}=1-O,\quad x_{T}=\mathsf{mask}(x_0,M_{T})$
$z_{T}\sim\calN(0,I),\quad z_{T}[O]=e(x_0[O])$
for $t$ in range($T$, 0, -1):
    $\hat x_0\sim p_\theta(\cdot\mid x_t,z_t,t)$  # copy unmasked
    $M_{t-1}\sim q(\cdot\mid M_t,W)$  # $\text{\cref{subsec:training_loss}}$
    $x_{t-1}=\mathsf{mask}(\hat x_0,M_{t-1})$
    $z_{t-1}\sim q(\cdot\mid z_t,M_{t-1},M_t,\hat x_0)$  # $\text{\cref{eq:backward_latent}}$
return $x_0$
\end{lstlisting}
\end{minipage}
\par\nointerlineskip
\rule{0.485\linewidth}{0.8pt}\hfill\rule{0.485\linewidth}{0.8pt}
\end{figure}
\endgroup

\vspace{-10pt}
\Needspace{14\baselineskip}
\section{Experiments}
\label{sec:experiments}
\vspace{-7pt}

\begin{wraptable}{r}{0.52\textwidth}
\vspace{-14pt}
\centering
\caption{\textbf{Out-of-sample tabular imputation.} MNAR 30\% test performance averaged over datasets. Gain is relative to the best non-CAHMD baseline.}
\label{tab:mnar_test_avg_tabular}
\vspace{-6pt}
\scriptsize
\setlength{\tabcolsep}{2.4pt}
\renewcommand{\arraystretch}{0.98}
\begin{tabular}{lccccc}
\toprule
Metric & CAHMD & DiffPuter & ReMasker & HyperImpute & Gain \\
\midrule
MAE \(\downarrow\) & \cellcolor{black!5}\best{0.265} & \second{0.322} & 0.344 & 0.356 & \best{17.6\%} \\
RMSE \(\downarrow\) & \cellcolor{black!5}\best{0.572} & \second{0.646} & 0.992 & 1.464 & \best{11.5\%} \\
ACC \(\uparrow\) & \cellcolor{black!5}\best{0.637} & 0.612 & \second{0.633} & 0.608 & \best{0.6\%} \\
\bottomrule
\end{tabular}
\vspace{-5pt}
\end{wraptable}

We evaluate the performance of CAHMD across three distinct domains: tabular data, image data, and multimodal data (image with captions). We measure imputation quality using MAE and RMSE for continuous features, and accuracy (ACC) for discrete features. For perceptual quality in the image domain, we additionally report FID \citep{heusel2017gans} and LPIPS \citep{zhang2018unreasonable}. Detailed experimental setups, including hyperparameters, dataset descriptions, and missing mechanism generation, are provided in  \cref{app:sec:Experiment settings and Supplementary Results}.

\vspace{-7pt}
\subsection{Imputation on Tabular Data}
\vspace{-5pt}
\label{sec:exp_tabular}
\vspace{-5pt}
\begin{wrapfigure}{r}{0.52\textwidth}
    \vspace{-28pt}
    \centering
    \includegraphics[width=\linewidth]{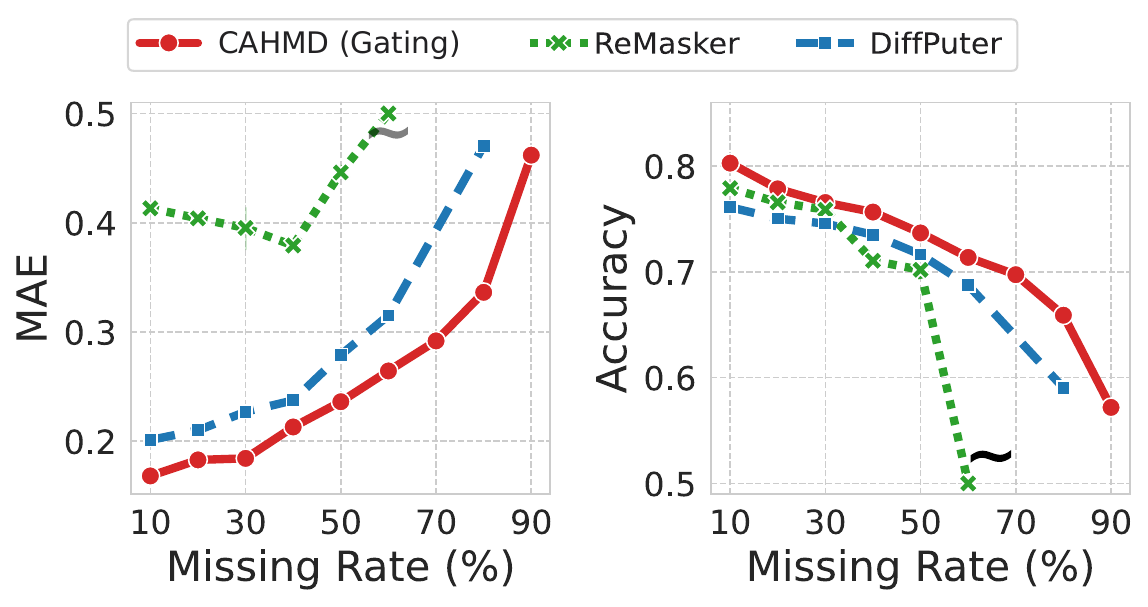}
    \caption{\textbf{Robustness to Missing Rates.} MAE and Accuracy on Default under MCAR missing rates from 10\% to 90\%.}
    \label{fig:robustness_analysis}
    \vspace{-15pt}
\end{wrapfigure}

\textbf{Setup.} Following the experimental setup established in DiffPuter \citep{zhang2025diffputer}, we conduct evaluations on various datasets from the UCI Machine Learning Repository \citep{uci_repository} and the California Housing dataset \citep{pace1997sparse}. These datasets vary significantly in scale and feature types, comprising both continuous-only and hybrid data types.

We benchmark CAHMD against several competitive baselines categorized into four groups:
1) \textit{Deep Generative Models}: TabCSDI \citep{zheng2022diffusion}, MissDiff \citep{ouyang2023missdiff}, MCFlow \citep{richardson2020mcflow}, and DiffPuter \citep{zhang2025diffputer};
2) \textit{Graph-based Methods}: GRAPE \citep{you2020handling} and IGRM \citep{zhong2023data};
3) \textit{Recent SOTA Methods}: ReMasker \citep{du2024remasker} and HyperImpute \citep{jarrett2022hyperimpute};
4) \textit{Distribution-matching Methods}: TDM \citep{zhao2023transformed} and MOT \citep{muzellec2020missing}.

\vspace{-4pt}
\textbf{Results.} \cref{fig:tabular_mnar_results} summarizes per-dataset in-sample continuous-feature imputation, while \cref{tab:mnar_test_avg_tabular} reports summarized out-of-sample results under MNAR 30\%. CAHMD improves the average MAE and RMSE over the strongest non-CAHMD baseline by \(17.6\%\) and \(11.5\%\), respectively, and slightly improves average ACC by \(0.6\%\). Dataset-level MNAR 30\% results are reported in \cref{tab:mnar_best3_train_long,tab:mnar_best3_test_long}. The larger gains in MAE and RMSE indicate more accurate continuous-value reconstruction, while the smaller ACC gain shows that categorical prediction remains competitive. Together, these results support using a shared model for mixed-type imputation.

\vspace{-4pt}
\begingroup
\setlength{\intextsep}{5pt}
\begin{wrapfigure}{r}{0.48\textwidth}
\vspace{-8pt}
\centering
\includegraphics[width=0.88\linewidth]{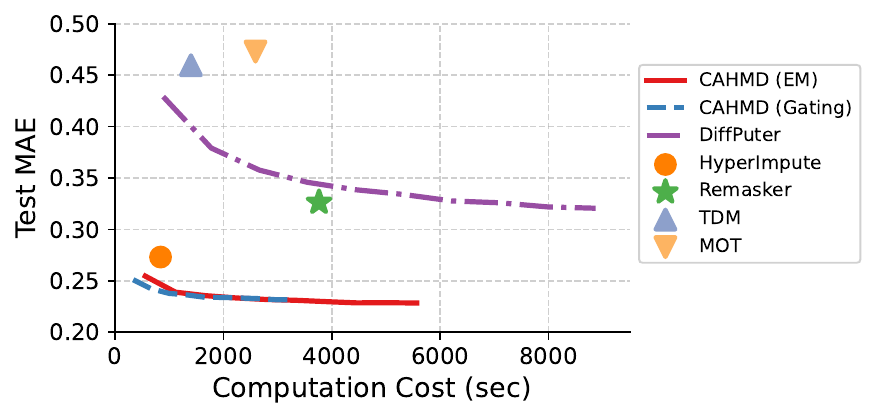}
\captionsetup{skip=3pt}
\caption{\textbf{Efficiency on News.} Test MAE vs. combined time for training and imputation (MCAR 30\%).}
\label{fig:efficiency_news}
\vspace{3pt}
\captionsetup{type=table,skip=3pt}
\caption{\textbf{IEEE-CIS imputation.} Training time (min) includes imputation during training.}
\label{tab:ieee_main}
\small
\setlength{\tabcolsep}{2pt}
\renewcommand{\arraystretch}{1.04}
\begin{tabular}{@{}lrrrr@{}}
\toprule
Method & MAE $\downarrow$ & RMSE $\downarrow$ & \makecell{ACC\\(\%) $\uparrow$} & \makecell{Training\\time $\downarrow$} \\
\midrule
DiffPuter & 0.212 & 1.547 & 64.8 & 360.8 \\
\rowcolor{black!4}
CAHMD & \best{0.083} & \best{0.444} & \best{75.5} & \best{19.9} \\
\bottomrule
\end{tabular}
\vspace{-6pt}
\end{wrapfigure}
\textbf{Robustness under high missing rates.} As illustrated in \cref{fig:robustness_analysis}, CAHMD remains competitive across missing rates and degrades more gradually than baselines, whereas strong baselines such as ReMasker begin to degrade rapidly around 50\% missingness; performance naturally drops at very high missingness due to scarce observed data and increased conditional uncertainty.

\textbf{Computational cost analysis (EM vs Gating).} \quad
Observed-mask gating avoids repeated EM-style self-imputation, giving comparable tabular quality at lower training cost (\cref{fig:tabular_mnar_results,fig:efficiency_news}). Separately, the CAHMD sampler preserves observed values without RePainting inner loops. Given the prohibitive sampling cost in the image domain, we use observed-mask gating as the default practical training route for image experiments.

\noindent\textbf{High-dimensional hybrid data.} To demonstrate CAHMD's ability to handle high-dimensional hybrid data, we evaluate it on IEEE-CIS \citep{ieeecis2019fraud}, which contains 383 continuous and 49 categorical features with 45.2\% natural missingness. We additionally mask 30\% of observed test entries and evaluate only on these held-out values. CAHMD improves continuous-value reconstruction (MAE/RMSE) and categorical prediction (ACC), while reducing total training time from 360.8 to 19.9 minutes (\cref{tab:ieee_main}). Thus, in this setting, better imputation across both feature types comes with substantially lower computational cost; see \cref{app:tab:ieee_scalability} for details.
\par\WFclear
\endgroup
\vspace{-10pt}
\subsection{Imputation on Image Data}
\vspace{-5pt}
\label{sec:exp_image}
\begin{table*}[t]
\centering
\caption{Quantitative comparison on image imputation (In-sample). We report RMSE ($\downarrow$), FID ($\downarrow$), and LPIPS ($\downarrow$). The top block presents results for FMNIST and CIFAR-10, and the bottom block for CelebA and Tiny-ImageNet. \best{Bold}=best; \second{underline}=second best.}
\label{tab:image_main_results}
\vspace{-5pt}

\renewcommand{\arraystretch}{1.15}
\setlength{\tabcolsep}{4.2pt}
\small

\resizebox{0.985\textwidth}{!}{
\begin{tabular}{l*{12}{c}}
\toprule
& \multicolumn{6}{c}{\textbf{FMNIST}} & \multicolumn{6}{c}{\textbf{CIFAR-10}} \\
\cmidrule(lr){2-7}\cmidrule(lr){8-13}
& \multicolumn{3}{c}{Block (30\%)} & \multicolumn{3}{c}{MNAR}
& \multicolumn{3}{c}{Block (30\%)} & \multicolumn{3}{c}{MNAR} \\
\cmidrule(lr){2-4}\cmidrule(lr){5-7}\cmidrule(lr){8-10}\cmidrule(lr){11-13}
\textbf{Method}
& RMSE & FID & LPIPS
& RMSE & FID & LPIPS
& RMSE & FID & LPIPS
& RMSE & FID & LPIPS \\
\midrule
AmbientDiff & \best{0.131} & 8.58 & 0.068 & \best{0.104} & \second{3.65} & \best{0.032} & \best{0.152} & 24.32 & 0.198 & 0.132 & 20.35 & 0.168 \\
DiffPuter   & 0.188 & \best{2.42} & \second{0.063} & 0.212 & 26.02 & 0.107 & 0.223 & \second{12.19} & \second{0.190} & 0.114 & \second{18.69} & \second{0.107} \\
CSDI        & 0.215 & 35.08 & 0.141 & \second{0.111} & \best{3.03} & \best{0.032} & 0.195 & 30.44 & 0.231 & \second{0.102} & 43.45 & 0.183 \\
PRDIM       & 0.268 & 45.79 & 0.169 & 0.119 & 4.05 & 0.040 & 0.246 & 46.84 & 0.275 & 0.129 & 49.02 & 0.222 \\
MisGAN      & 0.213 & 14.51 & 0.100 & 0.314 & 75.53 & 0.190 & 0.263 & 26.96 & 0.257 & 0.340 & 121.1 & 0.446 \\
MCFlow      & 0.507 & 53.82 & 0.207 & 0.332 & 62.33 & 0.201 & 0.461 & 96.11 & 0.362 & 0.375 & 177.8 & 0.522 \\

\addlinespace[0.25em]
\midrule
\rowcolor{black!4}
\textbf{CAHMD (Ours)}
& \second{0.150} & \second{5.31} & \best{0.058}
& 0.118 & 4.33 & \second{0.038}
& \second{0.188} & \best{9.03} & \best{0.159}
& \best{0.039} & \best{7.21} & \best{0.036} \\

\midrule
\addlinespace[0.45em]

& \multicolumn{6}{c}{\textbf{CelebA}} & \multicolumn{6}{c}{\textbf{Tiny-ImageNet}} \\
\cmidrule(lr){2-7}\cmidrule(lr){8-13}
& \multicolumn{3}{c}{Block (30\%)} & \multicolumn{3}{c}{MNAR}
& \multicolumn{3}{c}{Block (30\%)} & \multicolumn{3}{c}{MNAR} \\
\cmidrule(lr){2-4}\cmidrule(lr){5-7}\cmidrule(lr){8-10}\cmidrule(lr){11-13}
\textbf{Method}
& RMSE & FID & LPIPS
& RMSE & FID & LPIPS
& RMSE & FID & LPIPS
& RMSE & FID & LPIPS \\
\midrule

AmbientDiff & \best{0.131} & 9.63 & 0.114 & 0.119 & 18.94 & \second{0.114} & \best{0.176} & 31.27 & 0.237 & 0.176 & 24.43 & 0.208 \\
DiffPuter   & 0.194 & \best{1.40} & \second{0.101} & 0.200 & 73.59 & 0.271 & 0.278 & \second{15.55} & \second{0.204} & 0.176 & \best{4.99} & \best{0.088} \\
CSDI        & 0.217 & 65.43 & 0.250 & 0.094 & \second{16.50} & 0.117 & 0.238 & 26.68 & 0.227 & \second{0.140} & 19.66 & 0.190 \\
PRDIM       & 0.407 & 121.63 & 0.431 & \second{0.092} & 17.74 & 0.133 & 0.304 & 72.63 & 0.290 & 0.163 & 19.83 & 0.215 \\
MisGAN      & 0.469 & 29.60 & 0.189 & 1.034 & 204.07 & 0.533 & 0.256 & 24.47 & 0.224 & 0.430 & 79.30 & 0.478 \\
MCFlow      & 0.219 & 60.92 & 0.215 & 0.351 & 157.72 & 0.437 & 0.246 & 65.93 & 0.307 & 0.348 & 115.1 & 0.447 \\

\addlinespace[0.25em]
\midrule
\rowcolor{black!4}
\textbf{CAHMD (Ours)}
& \second{0.138} & \second{4.72} & \best{0.090} & \best{0.033} & \best{4.59} & \best{0.036}
& \second{0.202} & \best{9.71} & \best{0.165}
& \best{0.135} & \second{8.52}  & \second{0.108} \\
\bottomrule
\end{tabular}
}
\vspace{-15pt}
\end{table*}

\textbf{Setup.}
We evaluate image imputation on FMNIST \citep{xiao2017fashion}, CIFAR-10 \citep{krizhevsky2009learning}, CelebA \citep{karras2018progressive, liu2015faceattributes}, and Tiny-ImageNet \citep{le2015tiny, russakovsky2015imagenet} under block-MCAR and PRDIM-style MNAR missingness. CAHMD uses randomized block masking for block missingness and coordinate-wise masking for MNAR. Baselines include Ambient Diffusion \citep{daras2023ambient}, CSDI \citep{tashiro2021csdi}, DiffPuter \citep{zhang2025diffputer}, MCFlow \citep{richardson2020mcflow}, MisGAN \citep{li2019misgan}, and PRDIM \citep{sim2026missing}.

\begin{wraptable}{r}{0.54\textwidth}
\vspace{-13pt}
\centering
\captionsetup{skip=3pt}
\caption{\textbf{Out-of-sample IU X-Ray imputation.} CheX-F1 uses CheXbert \citep{smit2020chexbert}; $K$ counts RePainting inner loops. Under token-level masking, E-step times are 7.1/72.8 minutes for TabDiff ($K=1/10$) and 0 for CAHMD.}
\label{tab:iuxray_baseline}
\label{app:tab:whole_word_control}
\scriptsize
\setlength{\tabcolsep}{2.6pt}
\resizebox{\linewidth}{!}{
\begin{tabular}{@{}lcccccc@{}}
\toprule
Method & $K$ & RMSE \(\downarrow\) & FID \(\downarrow\) & LPIPS \(\downarrow\) & ACC \(\uparrow\) & CheX-F1 \(\uparrow\) \\
\midrule
\multicolumn{7}{c}{Token-level masking} \\
\midrule
TabDiff & 1 & 0.160 & 61.6 & 0.245 & 0.512 & \second{0.669} \\
TabDiff & 10 & \second{0.134} & \second{49.8} & \second{0.220} & \second{0.691} & 0.659 \\
\rowcolor{black!4}
CAHMD & --- & \best{0.111} & \best{33.0} & \best{0.163} & \best{0.697} & \best{0.697} \\
\midrule
\multicolumn{7}{c}{Whole-word masking} \\
\midrule
TabDiff & 1 & 0.167 & 41.0 & 0.207 & 0.607 & 0.690 \\
TabDiff & 10 & \second{0.143} & \second{36.9} & \second{0.186} & \second{0.608} & \second{0.699} \\
\rowcolor{black!4}
CAHMD & --- & \best{0.123} & \best{34.5} & \best{0.172} & \best{0.687} & \best{0.738} \\
\bottomrule
\end{tabular}}
\vspace{-6pt}
\end{wraptable}
\noindent\textbf{Results and Efficiency.}
As shown in \cref{tab:image_main_results}, CAHMD remains consistently competitive across RMSE, FID, and LPIPS; additional out-of-sample image results are reported in \cref{app:tab:image_heldout_results}. These metrics emphasize complementary aspects of image imputation: RMSE measures pixel-level reconstruction error, LPIPS measures paired perceptual distance, and FID compares distributions of image features. This distinction is important for imputation, where a useful completion should be both faithful to the observed context and visually plausible in the missing region. AmbientDiff is often strong on RMSE, and DiffPuter can be strong on perceptual metrics in some block-missing settings; CAHMD instead balances these objectives across datasets and missingness mechanisms. Beyond imputation quality, CAHMD also offers a clear efficiency advantage over repainting-based diffusion baselines. For instance, the reported CelebA training times are 119.4 hours for DiffPuter and 20.6 hours for CAHMD, making CAHMD $5.8\times$ faster in this training comparison.
\vspace{-10pt}
\par\WFclear
\Needspace{18\baselineskip}
\subsection{Imputation on Image--Caption Data}
\vspace{-5pt}
\label{sec:exp_multimodal}

\noindent
\begin{wrapfigure}{r}{0.35\textwidth}
\vspace{-20pt}
\centering
\includegraphics{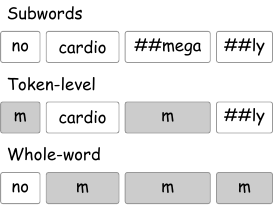}\par
\caption{\textbf{Text masking in IU X-Ray.} Illustrative split of ``no cardiomegaly''; gray boxes are masked. \texttt{\#\#} marks word continuations in the used tokenizer for IU X-Ray.}
\label{fig:text_masking}
\vspace{-6pt}
\end{wrapfigure}\ignorespaces
To evaluate joint image--text imputation, we use IU X-Ray \citep{demner2016preparing}, which pairs chest X-rays with clinical reports. We apply 30\% block masking to images and mask approximately 30\% of text tokens, using token-level or whole-word masking (\cref{fig:text_masking}). For comparison, we adapt a TabDiff-style mixed-type diffusion model \citep{shi2025tabdiff} with EM-style training and RePainting-style image resampling.

\noindent CAHMD improves all five image and text metrics under both masking protocols while avoiding repeated E-step repainting (\cref{tab:iuxray_baseline}), combining better reconstruction of both modalities with lower training cost. Its gains under whole-word masking further show that the advantage is not limited to completing partially visible words. Qualitative examples appear in \cref{fig:sample_0008,app:sec:supp_image_with_caption_experiments}.
\par\WFclear

\vspace{-10pt}
\subsection{Component Ablations}
\vspace{-5pt}
\label{sec:component_ablations}
In this subsection, we use targeted ablations to ask: (1) whether \(z_t\) is necessary, (2) whether block-structured training drives image gains, and (3) how much delayed unmasking affects image imputation.

\begin{figure}[H]
\vspace{-6pt}
\centering
\begin{minipage}[t]{0.32\linewidth}
\begin{minipage}[c][88pt][c]{\linewidth}
\centering
\small
\setlength{\tabcolsep}{2pt}
\renewcommand{\arraystretch}{1.05}
\begin{tabular}{@{}llrr@{}}
\toprule
Dataset & Metric & With $z$ & No $z$ \\
\midrule
News & ACC $\uparrow$ & \textbf{0.43} & 0.19 \\
 & RMSE $\downarrow$ & \textbf{0.52} & 0.63 \\
\addlinespace[2pt]
CIFAR-10 & RMSE $\downarrow$ & \textbf{0.040} & 0.041 \\
 & FID $\downarrow$ & \textbf{9.3} & 85.7 \\
 & LPIPS $\downarrow$ & \textbf{0.036} & 0.288 \\
\bottomrule
\end{tabular}
\end{minipage}
\end{minipage}\hfill
\begin{minipage}[t]{0.32\linewidth}
\begin{minipage}[c][88pt][c]{\linewidth}
\includegraphics[width=\linewidth]{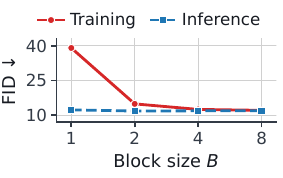}
\end{minipage}
\end{minipage}\hfill
\begin{minipage}[t]{0.32\linewidth}
\begin{minipage}[c][88pt][c]{\linewidth}
\includegraphics[width=\linewidth]{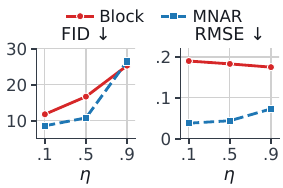}
\end{minipage}
\end{minipage}
\captionsetup{skip=4pt}
\caption{\textbf{Component ablations.} \textbf{Left:} $z_t$ continuous latent ablation under MNAR. \textbf{Middle:} Training and inference block-size sweeps on CIFAR-10 (Block 30\%). \textbf{Right:} Delayed unmasking on CIFAR-10 (Block 30\% / MNAR); smaller $\eta$ delays reveal.}
\label{fig:component_ablations}
\vspace{-6pt}
\end{figure}
\textbf{\(z_t\)-ablation.} The auxiliary latent is not cosmetic: removing it substantially degrades News accuracy and CIFAR-10 perceptual quality (\cref{fig:component_ablations}, left). This supports \(z_t\) as the core continuous-refinement channel, especially for perceptual quality not captured by RMSE alone.

\textbf{Partition block-size.} This separates training-time structure from inference-time refinement: increasing training \(B\) from 1 to larger blocks substantially improves FID, while inference \(B\) is relatively flat once the model is trained (\cref{fig:component_ablations}, middle). This suggests block masking is mainly a training-time inductive bias for spatially coherent completions.

\textbf{Delayed-unmasking.} In the image setup, delayed unmasking prohibits reveal moves during the early backward phase \(t>\eta T\). Revealing values too early can hurt perceptual quality; smaller \(\eta\) gives \(z_t\) more time to denoise before reveal (\cref{fig:component_ablations}, right). Thus, delayed unmasking acts as a sampler refinement for better using the \(z_t\)-channel.

\Needspace{8\baselineskip}
\vspace{-10pt}
\section{Conclusion}
\vspace{-5pt}
\label{main:sec:Conclusion}

We adopt masked diffusion as a natural inductive bias for imputation. Building on this principle, we proposed CAHMD, which aligns the backward generative process with missingness so that observed coordinates remain fixed by construction. By augmenting masked features with auxiliary continuous latents, CAHMD harmonizes discrete masking with continuous value refinement for hybrid data. Empirically, CAHMD shows strong performance across tabular, image, and multimodal datasets, offering a favorable trade-off between imputation fidelity and computational efficiency. As limitations, CAHMD balances reconstruction fidelity, perceptual plausibility, and efficiency rather than optimizing every metric uniformly, and observed-mask gating does not by itself remove arbitrary MNAR selection bias. As a promising future work, we expect that our structural partitioning framework could be used to design MNAR-adaptive masking patterns during training.

\begin{ack}
The authors acknowledge partial support from NSF Grant DMS-2513699 (KJ \& MT), DOE Grant SC0026274 (KJ \& MT), and the Richard Duke Fellowship (MT).
Part of the work was done when MT was at the Simons Institute for the Theory of Computing, for which he is grateful.
\end{ack}

\clearpage
\appendix
\crefalias{section}{appendix}
\crefalias{subsection}{subappendix}
\numberwithin{table}{section}
\tableofcontents
\clearpage

\section{Table of Key Notation}
\label{app:sec:notation}

\begin{table}[!htbp]
\captionsetup{font=normalsize,labelfont=normalfont,textfont=normalfont,justification=centering,singlelinecheck=true,position=top,skip=10pt}
\caption{Table of Key Notation}
\label{tab:notation}
\centering
\small
\color{black}
\arrayrulecolor{black}
\setlength{\aboverulesep}{3pt}
\setlength{\belowrulesep}{3pt}
\setlength{\extrarowheight}{0pt}
\setlength{\tabcolsep}{4pt}
\begin{tabular}{@{}c@{\hspace{12pt}}l@{\hspace{12pt}}l@{}}
\toprule
\textbf{Symbol} & \textbf{Definition} & \textbf{Description}\\
\midrule
$x_0,\calX$ & Clean data and data space & $x_0\sim p_{\rm data},\quad x_0\in\calX=\prod_{u=1}^d\calX_u$\\
\addlinespace[4pt]
$\calI_\ct,\calI_\dt$ & Continuous / discrete indices & $[d]=\calI_\ct\sqcup\calI_\dt$\\
\addlinespace[4pt]
$\calV_u$ & Discrete vocabulary & $\calX_u=\bbR\ (u\in\calI_\ct),\quad\calX_u=\calV_u\ (u\in\calI_\dt)$\\
\addlinespace[4pt]
$m,\tilde{\calX}$ & Extended feature space & $m\notin\calX_u,\quad\tilde{\calX}=\prod_u(\calX_u\cup\{m\})$\\
\addlinespace[4pt]
$O$ & Observation mask & $O\in\{0,1\}^d,\quad O^u=1\ \text{for observed entries}$\\
\addlinespace[4pt]
$\Omega$ & Observed index set & $\Omega=\{u\in[d]:O^u=1\}$\\
\addlinespace[4pt]
$\hat x$ & Completed sample & $\hat x_\Omega=x_\Omega,\quad\hat x_{\Omega^c}\sim p_\theta(\cdot\mid x_\Omega)$\\
\addlinespace[4pt]
$s_t$ & Augmented state & $s_t=(x_t,z_t)\in\tilde{\calX}\times\calZ$\\
\addlinespace[4pt]
$e$ & Clean embedding & $e_u(x)=\begin{cases}x,&u\in\calI_\ct,\\\text{token embedding of }x,&u\in\calI_\dt.\end{cases}$\\
\midrule
$t$ & Diffusion timestep & $t\in\{0,\ldots,T\}$\\
\addlinespace[4pt]
$T$ & Terminal timestep & $M_T=1-O\ \text{at imputation initialization}$\\
\addlinespace[4pt]
$M_t$ & Diffusion mask & $M_t\in\{0,1\}^d,\quad M_t^u=1\ \Longleftrightarrow\ x_t^u=m$\\
\addlinespace[4pt]
$\widetilde M_t$ & Effective training mask & $\widetilde M_t=M_t\vee(1-O)$\\
\addlinespace[4pt]
$W$ & Coordinate partition & $W=\{P_1,\ldots,P_K\},\quad\bigsqcup_kP_k=[d]$\\
\addlinespace[4pt]
$p(w)$ & Partition prior & $W\sim p(w),\quad W\perp x_0$\\
\addlinespace[4pt]
$g_W(u)$ & Coordinate-to-group map & $g_W(u)=k\ \Longleftrightarrow\ u\in P_k$\\
\addlinespace[4pt]
$G_t^k$ & Group mask & $G_t^k\in\{0,1\},\quad M_t^u=G_t^{g_W(u)}$\\
\addlinespace[4pt]
$B$ & Partition block size & $B\sim\mathrm{Unif}\{1,\ldots,B_{\max}\}$\\
\addlinespace[4pt]
$B_{\max}$ & Maximum block size & $1\le B\le B_{\max}$\\
\addlinespace[4pt]
$\Delta_h,\Delta_l$ & Horizontal / vertical offsets & $\Delta_h,\Delta_l\mid B\overset{\rm iid}{\sim}\mathrm{Unif}\{0,\ldots,B-1\}$\\
\addlinespace[4pt]
$\bar\alpha_t,\bar\gamma_t(u)$ & Mask and latent schedules & $\bar\alpha_t=\prod_{i=1}^t\alpha_i,\quad\bar\gamma_t(u)=\prod_{i=1}^t\gamma_i(u)$\\
\midrule
$f_\theta$ & Shared prediction network & $(\mu_\theta,\pi_\theta)=f_\theta(s_t,t)$\\
\addlinespace[4pt]
$p_\theta$ & Clean-data predictor & $p_\theta(x_0\mid s_t,t)=\prod_u p_\theta(x_0^u\mid s_t,t)$\\
\addlinespace[4pt]
$\mu_\theta^u,\pi_\theta^u$ & Masked prediction heads & $p_\theta(x_0^u\mid s_t,t)=\begin{cases}\delta(x_0^u-\mu_\theta^u),&u\in\calI_\ct,\\\mathrm{Cat}(x_0^u;\pi_\theta^u),&u\in\calI_\dt.\end{cases}$\\
\addlinespace[4pt]
$\rho_t^{\rm flip},\rho_t^{\rm keep}$ & Reveal / keep probabilities & $\rho_t^{\rm flip}=\frac{\bar\alpha_{t-1}-\bar\alpha_t}{1-\bar\alpha_t},\quad\rho_t^{\rm keep}=1-\rho_t^{\rm flip}$\\
\addlinespace[4pt]
$\eta$ & Delayed-unmasking threshold & $\text{Reveal enabled only for }t\le\eta T$\\
\bottomrule
\end{tabular}

\end{table}

\clearpage
\section{Theoretical framework for Continuously-augmented Hybrid Masked Diffusion Model (CAHMD)}
In this section, we introduce a continuously-augmented Hybrid masked diffusion model in which (i) the observed data contain both continuous and discrete features, and (ii) an auxiliary continuous variable $z_t$ is attached to each feature and is ``activated'' only when that feature is masked, following the design principle of CADD \citep{zheng2025continuously}-style constructions.

\subsection{Notations for CAHMD framework}
Let a clean datum be a vector $x_0 = (x_0^u)_{u \in [d]}$ distributed as $x_0 \sim p_\text{data}$. We fix a partition of feature indices as
\begin{equation*}
    [d] = \calI_{\ct} \sqcup \calI_{\dt}, \quad \abs{\calI_\ct} = d_\ct, \quad \abs{\calI_\dt} = d_\dt, \quad d=d_\ct + d_\dt
\end{equation*}
The training set is $\calD = \mbra{x_0^{(i)}}_{i=1}^n$ with i.i.d. samples $x_0^{(i)} \sim p_\text{data}$, and we set the diffusion index to be $t \in \mbra{0,1,...,T}$.

For each continuous feature $u \in \calI_\ct$, the clean value lies in $\calX_u := \bbR$. For each discrete feature $u\in \calI_\dt$, we fix a finite vocabulary $\calV_u$ and set $\calX_u := \calV_u$. The clean data space is the product $\calX := \prod_{u=1}^d \calX_u$.

\textbf{Masked features and Binary mask.} \quad
In this paper, we use a single mask symbol $m$, and for each feature $u \in [d]$, we define the extended feature space $\tilde{\calX}_u := \calX_u \cup \mbra{m}, m \notin \calX_u$. Under these notations, we set the hybrid-type variable including mask to be $x_t := (x_t^u)_{u \in [d]} \in \tilde{\calX}$ at time $t$, with $ \tilde{\calX}:= \prod_{u=1}^d \tilde{\calX}_u$.

At time $t$, the diffusion mask $M_t \in \mbra{0,1}^d$ specifies which coordinates are masked. We use the coordinate-wise masking operator $\mathsf{mask}(\cdot,\cdot): \tilde{\calX} \times \mbra{0,1}^d \to \tilde{\calX}$, defined by
\begin{equation*}
    \mbra{\mathsf{mask}(x,M_t)}^u :=
    \begin{cases}
    x^u, & M_t^u=0,\\
    m, & M_t^u=1.
    \end{cases}
\end{equation*}
In particular, the mask is uniquely recovered from the data state via $M_t^u = \bbI(x_t^u=m)$, provided $m \notin \calX_u$.

\begin{remark}[Information degeneracy between $x_t$ and $M_t$]
\label{app:remark:Mask information extraction}
We note that the mask state $m$ is a distinguished symbol in each coordinate space $\tilde{\calX}_u = \calX_u \cup \mbra{m}$ such that $m \notin \calX_u$. Also, the information of mask process $M_t^u$ can be deduced by observing $x_t^u$ and conversely, one can deterministically identify $x_t$ based on $x_0, M_t$ as follows:
\begin{equation*}
    M_t^u = \bbI(x_t^u = m) =
    \begin{cases}
        1, & x_t^u = m \\
        0, & x_t^u \neq m
    \end{cases}, \qquad
    x_t^u = [\mathsf{mask}(x_0,M_t)]^u =
    \begin{cases}
        x_0^u, &M_t^u=0,\\
        m, &M_t^u = 1
    \end{cases}
\end{equation*}
Hence, conditioning on $x_0$, the pairs $(x_t, z_t)$ and $(M_t, z_t)$ provide equivalent descriptions of the state.
\end{remark}

\vspace{1mm}
\begin{remark}[Implementation of the mask symbol $m$]
    \quad Constructing the augmented space $\tilde{\calX}_u$ implies separating the mask token from valid data values.
    For discrete features, this is straightforward: we index the valid vocabulary as $\calV_u := \mbra{1, \dots, \abs{\calV_u}}$ and assign the mask token to $m = \abs{\calV_u} + 1$.

    For continuous features, the symbolic mask is represented by a numerical placeholder together with an explicit binary mask. We use zero as the placeholder and supply the mask to the network. A genuine zero is therefore distinguished by its mask bit as an input of network.
\end{remark}

\textbf{Continuous augmentation.} \quad
We also augment the diffusion model with a continuous variable $z_t = (z_t^u)_{u \in [d]}$. To allow different embedding dimensions for continuous and discrete features while keeping notation simple, we set $d_{z,\ct}=1$ and fix $d_{z,\dt}\in\bbN$ and define the feature-wise augmented space
\begin{equation*}
    \calZ_u := \begin{cases}
        \bbR^{d_{z,\ct}},& \quad u \in \calI_\ct \\
        \bbR^{d_{z, \dt}},&  \quad u \in \calI_\dt
    \end{cases}
\end{equation*}
Thus, $z_t^u \in \calZ_u$ for each $u \in [d]$, and $z_t \in \calZ := \prod_{u=1}^d \calZ_u$. We also fix a deterministic embedding $e = (e_1, ..., e_d)$ defined feature-wise by functions $e_u : \calX_u \rightarrow \calZ_u$, and set
\begin{equation*}
    z_0^u := e_u(x_0^u), \qquad z_0 := e(x_0).
\end{equation*}
Intuitively, for $u \in \calI_\dt$, $e_u$ is a token embedding; for $u \in \calI_\ct$, $e_u$ is the identity. Finally, the full augmented state variable is $s_t := (x_t, z_t) \in \tilde{\calX} \times \calZ$.

\subsection{Forward process and transition kernels}
\label{app:subsec:forward_transitions}
Fix a clean sample $x_0 \in \calX$ and its clean augmentation $z_0 = e(x_0) \in \calZ$. We define a forward Markov chain $q$ on augmented states $s_t = (x_t, z_t)$ for time $t \in \mbra{0,1,...,T}$, initialized at $s_0 = (x_0, z_0)$. The forward corruption is driven by the resulting mask process $(M_t, G_t)$ from a coordinate partition $W$ and a Gaussian noising process on $z_t$ that is activated only on masked coordinates.

\textbf{Coordinate Partition ($W$).} \quad
We formalize the latent structure $W$ as a \textit{random partition} of the feature indices $[d]$, which governs the granularity of the masking process in CAHMD.

Let $\calP([d])$ denote the set of all partitions of $[d]$. We define $W$ as a random variable taking values in $\calP([d])$ with distribution $p(w)$, independently of $x_0$. A realization $W = \mbra{P_1, \dots, P_K} \in \calP([d])$ decomposes the feature space into disjoint blocks such that $\bigsqcup_{k=1}^K P_k = [d]$. This partition induces a unique group mapping $g_W: [d] \to [K]$ defined by
\begin{equation*}
    g_W(u) = k \iff u \in P_k.
\end{equation*}
Crucially, this structural grouping imposes a shared masking constraint: all features belonging to the same partition block $P_k$ are strictly coupled to share an identical mask status (i.e., they are masked or unmasked simultaneously) throughout the forward process.

In this paper, we focus on two specific designs for $p(w)$, encompassing both general data and spatially structured data:

\vspace{1mm}
\noindent\textbf{1) Coordinate-wise Masking (General Data).} \quad
 In this masking scheme, $p(w)$ is a degenerate distribution supported solely on the singleton partition $\Pi = \mbra{\mbra{1}, \dots, \mbra{d}} \in \calP([d])$. Consequently, $K=d$ and $g_W(u)=u$ for all $u$, meaning each feature forms its own group. This recovers standard feature-wise independent masking, where the group-level mask $G_t$ is identical to the feature-level mask $M_t$.

\vspace{1mm}
\noindent\textbf{2) Randomized Block Masking (Grid-structured Data).} \quad
To capture spatial dependencies while maintaining the tractability of disjoint groups, we adopt a \textit{randomized grid partition} strategy.
We view the feature space as a 2D lattice $[H]\times[L]$ (i.e., $d=HL$), with horizontal size $H$ and vertical size $L$.

We define the family of grid partitions $\calP_{\text{block}}$ constructively. For a fixed block size $B \in \{1, \dots, B_{\max}\}$ and a spatial offset $\delta=(\Delta_h,\Delta_l) \in \{0, \dots, B-1\}^2$, let $\Pi_{B, \delta}$ denote the partition induced by shifting a $B\times B$ grid by $\delta$ and intersecting its cells with the finite lattice. The support of our latent variable $W$ is the family of all such grid partitions:
\begin{equation*}
    \calP_{\text{block}} := \bigcup_{B=1}^{B_{\max}} \Big\{ \Pi_{B, \delta} \mid \delta \in \{0, \dots, B-1\}^2 \Big\}.
\end{equation*}
As in \cref{subsec:cahmd_framework}, the prior $p(w)$ is induced by sampling $B$ uniformly and, given $B$, sampling $\Delta_h,\Delta_l$ independently and uniformly:
\begin{equation*}
    p(B,\delta)=p(B)\,p(\Delta_h\mid B)\,p(\Delta_l\mid B) = \frac{1}{B_{\max}} \cdot \frac{1}{B^2}.
\end{equation*}
The sampled pair determines $W=\Pi_{B,\delta}$. If several pairs yield the same partition, their probabilities add; $p(w)$ is not generally uniform over distinct partitions.
Under this design, the realization $W$ represents a grid of disjoint $B\times B$ patches, clipped at the boundary. The masking dynamics evolve on these patches $G_t$, effectively unifying coordinate-wise and block masking into a single continuum:
\begin{itemize}
    \item \textbf{Case $B=1$:} The patches are $1 \times 1$ units, recovering standard coordinate-wise independent masking.
    \item \textbf{Case $B > 1$:} The model captures spatial correlations by masking contiguous $B \times B$ regions simultaneously.
\end{itemize}
Crucially, because the grid $W$ is fixed for a given trajectory, the partition blocks $P_k \in W$ remain strictly disjoint, ensuring that the transition kernel factorizes tractably.

\begin{figure}[ht]
    \centering
    \includegraphics[width=\linewidth]{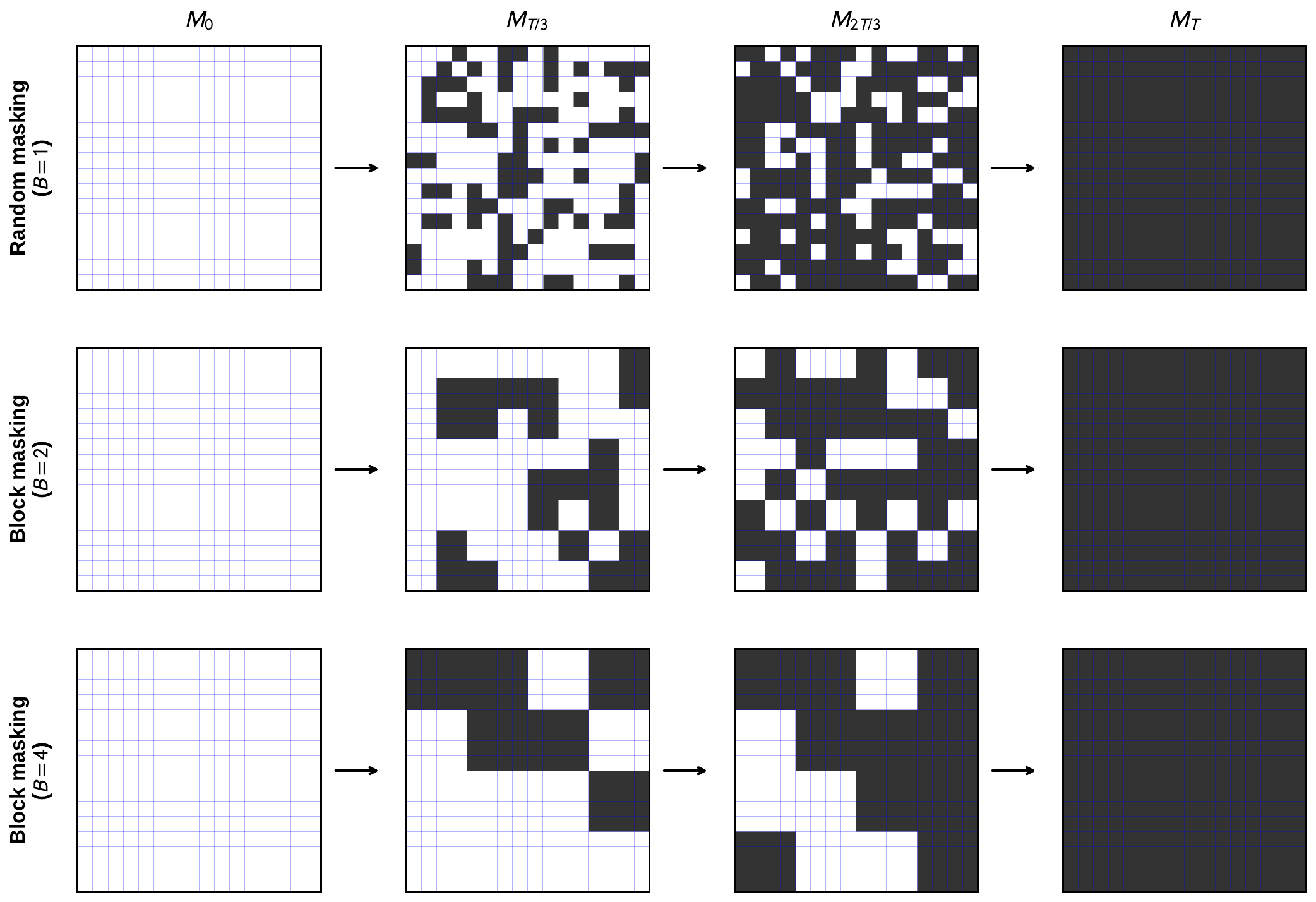}
    \caption{\textbf{Visualization of the monotonic forward masking process with varying partition scales.}
    The rows illustrate the effect of the underlying partition $W$ (primarily determined by block size $B$) on the masking pattern.
    The top row ($B=1$) shows coordinate-wise random masking.
    The middle and bottom rows ($B=2, 4$) demonstrate block masking, where contiguous regions defined by the partition $W$ are masked simultaneously.
    In all schemes, the mask evolves monotonically from fully observed ($M_0$) to fully masked ($M_T$) if $\bar{\alpha}_T=0$.}
    \label{app:fig:masking_mechanism}
\end{figure}

\textbf{Monotone Group Masking Dynamics ($G_t, M_t$).} \quad
The masking process evolves on the group-level indicators $G_t \in \mbra{0,1}^K$. Given a nonincreasing cumulative keep schedule with $\bar\alpha_0=1$ and $0\le\bar\alpha_t<1$ for $t\ge1$, define $\alpha_t=\bar\alpha_t/\bar\alpha_{t-1}$ when the denominator is positive; otherwise, set $\alpha_t=1$, since all coordinates are already masked and remain so.
The group mask evolution factorizes conditionally on $W$:
\begin{equation*}
    q(G_t \mid G_{t-1}, W) = \prod_{k=1}^K q(G_t^k \mid G_{t-1}^k, W).
\end{equation*}
The stepwise transition probabilities are governed by the step keep ratio $\alpha_t$ and are defined explicitly for all state pairs $(i, j)$ where $G_t^k=i$ and $G_{t-1}^k=j$:
\begin{equation*}
    q(G_t^k=i \mid G_{t-1}^k=j, W) =
    \begin{cases}
        \alpha_t, & (i,j) = (0,0) \quad (\text{remain unmasked}), \\
        1-\alpha_t, & (i,j) = (1,0) \quad (\text{newly mask}), \\
        1, & (i,j) = (1,1) \quad (\text{stay masked}), \\
        0, & (i,j) = (0,1) \quad (\text{impossible}).
    \end{cases}
\end{equation*}
The feature-level mask is deterministically lifted via $M_t^u := G_t^{g_W(u)}$. This implies that each feature mask inherits the transition dynamics of its corresponding group $k=g_W(u)$:
\begin{equation*}
    q(M_t^u \mid M_{t-1}^u, W) = q(G_t^k \mid G_{t-1}^k, W).
\end{equation*}

\textbf{Masking forward kernel ($x_t$).} \quad
The forward transition of the data state $x_t$ is deterministic given the updated mask $M_t$. Specifically:
\begin{equation*}
    q(x_t \mid x_{t-1}, M_t) = \delta\Bigl(x_t - \mathsf{mask}(x_{t-1}, M_t)\Bigr).
\end{equation*}
This ensures that unmasked features are retained ($x_t^u = x_{t-1}^u$) while newly masked features are replaced by the mask token $m$.

\textbf{Gaussian noising forward kernel ($z_t$).} \quad
To define the transition for the augmentation variable $z_t$, we first introduce feature-type dependent \textit{cumulative signal level} schedules $\bar\gamma_t^\ct,\bar\gamma_t^\dt\in[0,1]$, nonincreasing in $t$, with $\bar\gamma_t(u)<1$ for $t\ge1$ with $\bar{\gamma}_0^\ct = \bar{\gamma}_0^\dt = 1$.
For $t \geq 1$, we denote the per-coordinate cumulative signal level as
\begin{equation*}
    \bar{\gamma}_t(u) =
    \begin{cases}
        \bar{\gamma}_t^\ct, &\quad u \in \calI_\ct,\\
        \bar{\gamma}_t^\dt, &\quad u \in \calI_\dt,
    \end{cases}
\end{equation*}
and the \textit{step signal level} as $\gamma_t(u):=\bar\gamma_t(u)/\bar\gamma_{t-1}(u)$ when the denominator is positive, and $\gamma_t(u)=1$ otherwise.

With these schedules defined, the forward transition of $z_t$ is activated by the mask trajectory $(M_{t-1}, M_t)$, where the kernel factorizes across coordinates:
\begin{equation*}
    q(z_t \mid z_{t-1}, M_{t-1}, M_t, x_0) = \prod_{u=1}^d q(z_t^u \mid z_{t-1}^u, M_{t-1}^u, M_t^u, x_0^u).
\end{equation*}
For a single coordinate $u$, the transition is defined by cases:
\begin{equation}
\label{app:eq:latent_forward_transition}
    q(z_t^u \mid z_{t-1}^u, M_{t-1}^u, M_t^u, x_0^u) :=
    \begin{cases}
    \delta(z_t^u - z_0^u), & M_t^u=0, \\
    \calN \sbra{ z_t^u; \sqrt{\bar{\gamma}_t(u)} z_0^u, (1 - \bar{\gamma}_t(u)) I}, & M_t^u = 1, \quad  M_{t-1}^u = 0\\
    \calN \sbra{ z_t^u; \sqrt{\gamma_t(u)} z_{t-1}^u, (1 - \gamma_t(u)) I}, & M_t^u = 1, \quad M_{t-1}^u = 1
    \end{cases}
\end{equation}
where $z_0^u = e_u(x_0^u)$. This definition ensures that if a feature is unmasked ($M_t^u=0$), $z_t^u$ remains the clean embedding. If it is newly masked, $z_t^u$ jumps to a noisy state derived from $z_0^u$. If it stays masked, standard Gaussian diffusion continues.
These updates give each masked coordinate the same cumulative noise level at time $t$, regardless of when it was first masked. Thus these cases recover the marginal in \cref{eq:latent_forward_marginal}:
\begin{equation*}
    q(z_t^u \mid z_0^u, M_t^u) =
    \begin{cases}
    \delta(z_t^u - z_0^u), & M_t^u=0, \\
    \calN \sbra{ z_t^u; \sqrt{\bar{\gamma}_t(u)} z_0^u, (1 - \bar{\gamma}_t(u)) I}, & M_t^u = 1.
    \end{cases}
\end{equation*}

\subsection{Backward process and transition kernels}
We now derive the exact backward transition kernel conditioned on the partition $W$:
\begin{equation*}
    q(s_{t-1} \mid s_t, x_0, W) = q(x_{t-1}, z_{t-1} \mid x_t, z_t, x_0, W), \qquad s_t = (x_t, z_t).
\end{equation*}
We first derive the backward kernel assuming that the clean datum $x_0$ is known. This gives closed-form updates, which we later combine with a learned clean-data predictor to construct the sampling kernel (\cref{app:subsec:Parametrized backward process and transition kernels}).

\textbf{Backward kernel factorization.} \quad
Given the partition $W$, the forward process structure implies that the backward step decomposes into a mask transition and a Gaussian denoising step.
\begin{proposition_ap}[Backward factorization]
\label{app:prop:Backward factorization}
For each $t \geq 1$, the exact backward kernel admits the following decomposition:
\begin{equation*}
\begin{aligned}
    q(x_{t-1}, z_{t-1} \mid x_t, z_t, x_0, W)
    &= \sum_{M_{t-1} \in \mbra{0,1}^d}
    \delta(x_{t-1} - \mathsf{mask}(x_0, M_{t-1})) \\
    &\quad \times q(M_{t-1} \mid M_t, W)
    q(z_{t-1} \mid M_{t-1}, M_t, z_t, x_0).
\end{aligned}
\end{equation*}
where $M_t = (\bbI(x_t^u=m))_{u=1}^d$ is the mask process at time $t$ extracted from $x_t$.
\end{proposition_ap}
\begin{proof}
    From \cref{app:remark:Mask information extraction}, conditioning on $(x_t, x_0)$ is informationally equivalent to conditioning on $(M_t, x_0)$.
    By introducing the latent variable $M_{t-1}$ via the law of total probability and applying the chain rule, we derive the factorization as follows:
    \begin{align*}
        q(x_{t-1}, z_{t-1} \mid x_t, z_t, x_0, W)
        &\overset{(\circ)}{=} \sum_{M_{t-1} \in \mbra{0,1}^d}
        q(x_{t-1}, z_{t-1}, M_{t-1} \mid M_t, z_t, x_0, W) \\
        &\overset{(\triangle)}{=} \sum_{M_{t-1}}
        q(x_{t-1} \mid M_{t-1}, z_{t-1}, M_t, z_t, x_0, W) \\
        &\qquad\quad \times q(M_{t-1}, z_{t-1} \mid M_t, z_t, x_0, W) \\
        &= \sum_{M_{t-1}} \delta(x_{t-1} - \mathsf{mask}(x_0, M_{t-1}))
        q(M_{t-1} \mid M_t, W) \\
        &\qquad\quad \times q(z_{t-1} \mid M_{t-1}, M_t, z_t, x_0).
    \end{align*}
    Here, $(\circ)$ holds by marginalizing the joint distribution over all possible previous mask states $M_{t-1}$, and $(\triangle)$ follows from the chain rule of probability $p(A,B \mid C) = p(A \mid B,C)p(B \mid C)$.
    Note that $x_{t-1}$ is deterministically fixed to $\mathsf{mask}(x_0, M_{t-1})$ regardless of other variables, yielding the Dirac delta function.

To justify the final factorization, note that, given $x_0$ and $M_t$, the distribution of $z_t$ does not depend on when coordinates were first masked. Hence $z_t$ provides no additional information about $M_{t-1}$; moreover, the mask process is independent of $x_0$ given $W$. Together, these give
\begin{equation*}
q(M_{t-1}\mid M_t,z_t,x_0,W)
=q(M_{t-1}\mid M_t,x_0,W)
=q(M_{t-1}\mid M_t,W).
\end{equation*}
Once the adjacent masks are fixed, the latent backward kernel depends only on $z_t$ and $x_0$, so its conditioning on $W$ can also be dropped. This establishes the stated factorization and completes the proof.
\end{proof}

\textbf{Masking backward kernel.} \quad
The key advantage of introducing the latent variable $W$ for mask configuration is that the backward mask probability becomes tractable by operating on the group level.

\begin{lemma_ap}[Exact backward transition of the mask]
\label{app:lem:Exact backward transition of the mask}
For each $t \geq 1$, the exact backward kernel $q(M_{t-1} \mid M_t, W)$ is induced by the independent group-wise posteriors:
\begin{equation*}
    q(M_{t-1} \mid M_t, W) = \prod_{k=1}^K q(G_{t-1}^k \mid G_t^k, W),
\end{equation*}
The group-wise posterior probabilities $q(G_{t-1}^k=j \mid G_t^k=i, W)$ are given by:
\begin{equation*}
    q(G_{t-1}^k=j \mid G_t^k=i, W) =
    \begin{cases}
        1, & (i,j) = (0,0) \quad (\text{remain unmasked}) \\
        0, & (i,j) = (0,1) \quad (\text{impossible}) \\
        \rho_t^{\text{flip}}, & (i,j) = (1,0) \quad (\text{flip to unmasked}) \\
        \rho_t^{\text{keep}}, & (i,j) = (1,1) \quad (\text{keep masked})
    \end{cases}
\end{equation*}
where the transition probabilities are defined as:
\begin{equation*}
    \rho_t^{\text{flip}} := \frac{\bar{\alpha}_{t-1} - \bar{\alpha}_t}{1-\bar{\alpha}_t}, \qquad \rho_t^{\text{keep}} := \frac{1-\bar{\alpha}_{t-1}}{1-\bar{\alpha}_t}.
\end{equation*}
Consequently, the marginal backward probability for any feature $u$  follows the same closed-form:
\begin{equation*}
    q(M_{t-1}^u \mid M_t^u, W) = q(G_{t-1}^k \mid G_t^k,  W).
\end{equation*}
where $g_W(u)=k$.
\end{lemma_ap}

\begin{proof}
    Conditioned on $W$, the group masks $\{G^k\}$ evolve independently, which implies the factorization of the joint backward kernel. For a specific group $k$, we apply Bayes' rule to the transition probabilities.

    For the flip case ($G_t^k=1 \to G_{t-1}^k=0$), using the definitions $q(G_t^k=0 \mid W) = \bar{\alpha}_t$ and the forward transition $q(G_t^k=1\mid G_{t-1}^k=0,W) = 1 - \alpha_t$:
    \begin{align*}
        q(G_{t-1}^k=0 \mid G_t^k=1, W)
        &= \frac{q(G_t^k=1\mid G_{t-1}^k=0,W) \, q(G_{t-1}^k=0 \mid W)}{q(G_t^k=1 \mid W)} \\
        &= \frac{(1 - \alpha_t) \bar{\alpha}_{t-1}}{1 - \bar{\alpha}_t}
        = \frac{\bar{\alpha}_{t-1} - (\alpha_t \bar{\alpha}_{t-1})}{1 - \bar{\alpha}_t}
        = \frac{\bar{\alpha}_{t-1} - \bar{\alpha}_t}{1 - \bar{\alpha}_t}.
    \end{align*}
    Similarly, for the keep case ($G_t^k=1 \to G_{t-1}^k=1$), using $q(G_t^k=1\mid G_{t-1}^k=1,W) = 1$:
    \begin{equation*}
        q(G_{t-1}^k=1 \mid G_t^k=1, W) = \frac{q(G_t^k=1\mid G_{t-1}^k=1,W) \, q(G_{t-1}^k=1 \mid W)}{q(G_t^k=1 \mid W)} = \frac{1 \cdot (1 - \bar{\alpha}_{t-1})}{1 - \bar{\alpha}_t}.
    \end{equation*}
    The deterministic case for $G_t^k=0$ follows trivially from the monotonicity constraint $G_{t-1} \le G_t$.
\end{proof}

\textbf{Gaussian denoising backward kernel for $z_t$.} \quad
Once the masks $M_{t-1}$ and $M_t$ are fixed, the transition of $z$ is coordinate-wise independent.

\begin{lemma_ap}[Exact backward transition of $z$]
\label{app:lem:Exact backward transition kernel of z}
Fix $t \geq 1$. Conditional on $(M_{t-1}, M_t, x_0)$, the backward kernel of $z$ factorizes across coordinates:
\begin{equation*}
    q(z_{t-1} \mid M_{t-1}, M_t, z_t, x_0) = \prod_{u=1}^d q(z_{t-1}^u \mid  M_{t-1}^u, M_t^u, z_t^u, x_0^u).
\end{equation*}
With $z_0^u = e_u(x_0^u)$, each coordinate backward transition kernel is given by the following cases:
\begin{equation*}
    q(z_{t-1}^u \mid M_{t-1}^u, M_t^u, z_t^u, x_0^u) :=
    \begin{cases}
    \delta(z_{t-1}^u - z_0^u), & M_t^u=0, \\
    \delta(z_{t-1}^u - z_0^u), & M_t^u=1, \quad M_{t-1}^u=0 \\
    \calN(z_{t-1}^u; \tilde{\mu}_t^u, \tilde{\beta}_t(u) I), & M_t^u = 1, \quad M_{t-1}^u = 1
    \end{cases}
\end{equation*}
where
\begin{align*}
        \tilde{\mu}_t^u
        &:= \frac{\sqrt{\bar{\gamma}_{t-1}(u)}(1-\gamma_t(u))}{1-\bar{\gamma}_t(u)} z_0^u
        + \frac{\sqrt{\gamma_t(u)} (1-\bar{\gamma}_{t-1}(u)) }{1-\bar{\gamma}_t(u)} z_t^u, \\
        \tilde{\beta}_t(u)
        &:= \frac{(1-\bar{\gamma}_{t-1}(u))(1-\gamma_t(u))}{1-\bar{\gamma}_t(u)}.
\end{align*}
\end{lemma_ap}
\begin{proof}
    First, observe that since the forward transition kernel for $z_t$ factorizes across coordinates, the backward kernel also factorizes across coordinates given the conditioning variables. We analyze the coordinate-wise backward distribution $q(z_{t-1}^u \mid  M_{t-1}^u, M_t^u, z_t^u, x_0^u)$ by cases based on the mask values.

    \textbf{Case 1: $M_{t-1}^u = 0$.} \\
    In the forward process definition, if a coordinate is unmasked at time $t-1$ (i.e., $M_{t-1}^u = 0$), the augmented variable is set deterministically to $z_{t-1}^u = z_0^u$. This condition holds for the following two scenarios:
    \begin{enumerate}
        \item $M_t^u = 0$: Since the mask process is monotonic ($M_{t-1} \le M_t$), this implies $M_{t-1}^u = 0$.
        \item $M_t^u = 1, M_{t-1}^u = 0$: This explicitly states the feature was unmasked at $t-1$.
    \end{enumerate}
    In both scenarios, since $M_{t-1}^u = 0$, the backward probability mass is concentrated entirely on $z_0^u$:
    \begin{equation*}
        q(z_{t-1}^u \mid  M_{t-1}^u=0, M_t^u,  z_t^u, x_0^u) = \delta(z_{t-1}^u - z_0^u).
    \end{equation*}

    \textbf{Case 2: $M_t^u = 1$ and $M_{t-1}^u = 1$.} \\
    In this case, the feature is masked at both time steps. The forward process follows the standard Gaussian diffusion transition:
    \begin{align*}
        \text{Prior (at } t-1 \text{):} \quad & z_{t-1}^u \mid (M_{t-1}^u=1, x_0^u) \sim \calN(\sqrt{\bar{\gamma}_{t-1}(u)} z_0^u, (1-\bar{\gamma}_{t-1}(u)) I) \\
        \text{Transition (at } t \text{):} \quad & z_t^u \mid (z_{t-1}^u, M_t^u=1, M_{t-1}^u=1) \sim \calN(\sqrt{\gamma_t(u)} z_{t-1}^u, (1-\gamma_t(u)) I)
    \end{align*}
We derive the posterior below for positive variances and $0<\gamma_t(u)<1$. The final formulas extend by continuity to the boundary cases: zero variance means a fixed value (a Dirac distribution), while $\gamma_t(u)=0$ makes $z_t^u$ pure noise independent of $z_{t-1}^u$.
    Using Bayes' rule, the backward posterior is proportional to the product of the likelihood (transition) and the prior:
    \begin{align*}
        q(z_{t-1}^u \mid  M_{t-1}^u=1, M_t^u=1, z_t^u, x_0^u)
        &\propto q(z_t^u \mid z_{t-1}^u, M_{t-1}^u=1, M_t^u=1) \\
        &\qquad\quad \times q(z_{t-1}^u \mid M_{t-1}^u=1, x_0^u) \\
        &\propto \calN(z_t^u; \sqrt{\gamma_t(u)} z_{t-1}^u, (1-\gamma_t(u)) I) \\
        &\qquad\quad \times \calN(z_{t-1}^u; \sqrt{\bar{\gamma}_{t-1}(u)} z_0^u, (1-\bar{\gamma}_{t-1}(u)) I).
    \end{align*}
    Treating this as a function of $z_{t-1}^u$, the first term (likelihood) can be viewed as a Gaussian proportional to $\calN(z_{t-1}^u; \frac{1}{\sqrt{\gamma_t(u)}} z_t^u, \frac{1-\gamma_t(u)}{\gamma_t(u)} I)$.
    Multiplying two Gaussians yields a new Gaussian $\calN(z_{t-1}^u; \tilde{\mu}_t^u, \tilde{\beta}_t(u) I)$.

    The precision (inverse variance) is the sum of precisions:
    \begin{equation*}
        \tilde{\beta}_t(u)^{-1} = \frac{\gamma_t(u)}{1-\gamma_t(u)} + \frac{1}{1-\bar{\gamma}_{t-1}(u)} = \frac{1-\bar{\gamma}_t(u)}{(1-\gamma_t(u))(1-\bar{\gamma}_{t-1}(u))},
    \end{equation*}
    which gives $\tilde{\beta}_t(u) = (1-\bar{\gamma}_{t-1}(u))(1-\gamma_t(u))/(1-\bar{\gamma}_t(u))$.

    The mean $\tilde{\mu}_t^u$ is the precision-weighted average of the means:
    \begin{equation*}
        \tilde{\mu}_t^u = \tilde{\beta}_t(u) \left( \frac{\gamma_t(u)}{1-\gamma_t(u)} \cdot \frac{z_t^u}{\sqrt{\gamma_t(u)}} + \frac{1}{1-\bar{\gamma}_{t-1}(u)} \cdot \sqrt{\bar{\gamma}_{t-1}(u)} z_0^u \right).
    \end{equation*}
    Simplifying this expression yields the stated formula:
    \begin{equation*}
        \tilde{\mu}_t^u = \frac{\sqrt{\gamma_t(u)}(1-\bar{\gamma}_{t-1}(u))}{1-\bar{\gamma}_t(u)} z_t^u + \frac{\sqrt{\bar{\gamma}_{t-1}(u)}(1-\gamma_t(u))}{1-\bar{\gamma}_t(u)} z_0^u.
    \end{equation*}
\end{proof}
Combining the results above, we have the following full backward transition kernel:
\begin{corollary_ap}[Full backward transition kernel as a product]
    For each $t \geq 1$, it holds that
    \begin{equation*}
    \begin{aligned}
        q(x_{t-1}, z_{t-1} \mid x_t, z_t, x_0, W)
        &= \sum_{M_{t-1} \in \mbra{0,1}^d}
        q(M_{t-1} \mid M_t, W) \quad \times \delta(x_{t-1} - \mathsf{mask}(x_0, M_{t-1})) \\
        &\quad \times \prod_{u=1}^d
        q(z_{t-1}^u \mid M_{t-1}^u, M_t^u, z_t^u, x_0^u).
    \end{aligned}
    \end{equation*}
    with the per-feature term $q(z_{t-1}^u \mid M_{t-1}^u, M_t^u, z_t^u, x_0^u)$ defined in \cref{app:lem:Exact backward transition kernel of z}.
\end{corollary_ap}

\subsection{Parametrized backward process and transition kernels}
\label{app:subsec:Parametrized backward process and transition kernels}
In the previous subsection, we derived the exact backward transition kernel conditioned on the clean datum $x_0$ and the coordinate partition $W$:
\begin{equation*}
    q(s_{t-1} \mid s_t, x_0, W), \qquad s_t = (x_t, z_t).
\end{equation*}
Ideally, the marginal backward transition kernel $q(s_{t-1} \mid s_t, W)$ (without access to $x_0$) is obtained by marginalizing out the clean datum $x_0$ from the joint posterior:
\begin{equation*}
    q(s_{t-1} \mid s_t, W) = \int_{\calX} q(s_{t-1} \mid s_t, x_0, W) q(dx_0\mid s_t,W).
\end{equation*}
However, computing the true posterior distribution $q(x_0 \mid s_t, W)$ is generally intractable. To circumvent this issue, we approximate this term using a parametrized denoising distribution $p_\theta(x_0 \mid s_t, t)$, typically implemented via a neural network.

\textbf{Definition of the parametrized backward kernel.} \quad
We define the model backward transition $p_\theta (s_{t-1} \mid s_t, t, W)$ by replacing the intractable true posterior with our approximation. We employ a partition-agnostic model $p_\theta(x_0 \mid s_t, t)$ for the denoising step, leading to the following formulation:
\begin{align*}
    p_\theta(s_{t-1} \mid s_t, t, W) &:= \int_{\calX} q(s_{t-1} \mid s_t, x_0, W) p_\theta(dx_0\mid s_t,t).
\end{align*}
We remark that this formulation implicitly assumes the conditional independence $p_\theta(x_0 \mid s_t, W, t) = p_\theta(x_0 \mid s_t, t)$, effectively treating the denoising process as independent of the partition $W$. We justify this design choice in the remark below.

\begin{remark}[Justification for partition-agnostic denoising]
\label{app:remark:partition_agnostic}
Ideally, the model posterior should approximate the true posterior $q(x_0 \mid s_t, W)$. However, we show that conditioning on $W$ is mathematically redundant given $s_t$.
The forward process implies the following joint factorization:
\begin{equation*}
    q(x_0, W, M_t, s_t) = p_{\rm data}(x_0) \, p(w) \, q(M_t \mid W) \, q(s_t \mid x_0, M_t).
\end{equation*}
Note that $x_0 \perp W$ (priors are independent) and $s_t$ depends on $W$ only through $M_t$.
Crucially, as defined in \cref{app:remark:Mask information extraction}, the mask $M_t$ is deterministic given $s_t$. Therefore, when we derive the posterior $q(x_0 \mid s_t, W)$, the summation over latent masks collapses to a single term $M_t = (\bbI(x_t^u=m))_{u=1}^d$:
\begin{align*}
    q(x_0 \mid s_t, W) &\propto p_{\rm data}(x_0) \sum_{M_t \in \mbra{0,1}^d} q(s_t \mid x_0, M_t) q(M_t \mid W) \\
    &= p_{\rm data}(x_0) \, q(s_t \mid x_0, M_t=(\bbI(x_t^u=m))_{u=1}^d) \, \underbrace{q(M_t=(\bbI(x_t^u=m))_{u=1}^d \mid W)}_{\text{Constant w.r.t. } x_0}\\
    &\propto p_{\rm data}(x_0) q(s_t \mid x_0, M_t = (\bbI(x_t^u=m))_{u=1}^d)
\end{align*}
For a fixed $W$ and a supported mask, $q(M_t\mid W)>0$ depends on the partition and mask schedule, not on $x_0$, so it cancels during normalization. Hence $q(x_0\mid s_t,W)=q(x_0\mid s_t,M_t)=q(x_0\mid s_t)$, where the last equality uses the fact that $M_t$ is determined by $s_t$. This justifies a partition-agnostic predictor on the forward.

\textit{Practical implementation note:} Although $s_t$ theoretically contains $M_t$, in practice we explicitly feed the extracted mask $M_t$ into the network as $p_\theta(x_0 \mid s_t, t, M_t)$ to improve training stability and handle complex missingness mechanisms during imputation.
\end{remark}

Using the explicit factorization of the exact backward kernel derived in the previous section, this mixture admits the following concrete representation:

\begin{proposition_ap}[Parametrized backward transition kernel]
    For $t \geq1$, the parametrized backward transition kernel can be written as:
    \begin{align*}
        p_\theta(x_{t-1}, z_{t-1} & \mid x_t, z_t, t, W) \\
        &= \sum_{M_{t-1}} q(M_{t-1} \mid M_t, W)
        \int_{\calX} \delta(x_{t-1} - \mathsf{mask}(x_0, M_{t-1})) \\
        &\qquad\quad \times q(z_{t-1} \mid M_{t-1}, M_t, z_t, x_0)
        p_\theta(dx_0\mid s_t,t) \\
        &= \sum_{M_{t-1}} q(M_{t-1} \mid M_t, W)
        \bbE_{x_0 \sim p_\theta(\cdot \mid s_t, t)}\Big[
        \delta(x_{t-1} - \mathsf{mask}(x_0, M_{t-1})) \\
        &\qquad\quad \times q(z_{t-1} \mid M_{t-1}, M_t, z_t, x_0)
        \Big].
    \end{align*}
    where $M_t$ is the mask extracted from $x_t$ via $M_t^u=\bbI(x_t^u = m)$.
\end{proposition_ap}
\begin{proof}
    We start from the definition of the parametrized backward transition kernel:
    \begin{equation*}
        p_\theta(x_{t-1},z_{t-1}\mid x_t,z_t,t,W)=\int_{\calX}q(x_{t-1},z_{t-1}\mid x_t,z_t,x_0,W)\,p_\theta(dx_0\mid s_t,t).
    \end{equation*}
    Recall the factorization of the exact backward kernel derived in \cref{app:prop:Backward factorization}:
    \begin{equation*}
    \begin{aligned}
        q(x_{t-1}, z_{t-1} \mid x_t, z_t, x_0, W)
        &= \sum_{M_{t-1}} q(M_{t-1} \mid M_t, W)
        \delta(x_{t-1} - \mathsf{mask}(x_0, M_{t-1})) \\
        &\quad \times q(z_{t-1} \mid M_{t-1}, M_t, z_t, x_0).
    \end{aligned}
    \end{equation*}
    Substituting this explicit factorization into the parametrized backward transition kernel, we obtain:
    \begin{align*}
        &p_\theta(x_{t-1}, z_{t-1} \mid x_t, z_t, t, W)
        = \int_{\calX} \Bigg(\sum_{M_{t-1}} q(M_{t-1} \mid M_t, W) \\
        &\qquad\times \delta(x_{t-1} - \mathsf{mask}(x_0, M_{t-1}))\,
        q(z_{t-1} \mid M_{t-1}, M_t, z_t, x_0)
        \Bigg) p_\theta(dx_0\mid s_t,t) \\
        &= \sum_{M_{t-1}} q(M_{t-1} \mid M_t, W)
        \int_{\calX} \delta(x_{t-1} - \mathsf{mask}(x_0, M_{t-1})) \\
        &\qquad\quad \times q(z_{t-1} \mid M_{t-1}, M_t, z_t, x_0)
        p_\theta(dx_0\mid s_t,t).
    \end{align*}
    Rewriting the integral with respect to the measure $p_\theta(dx_0\mid s_t,t)$ as an expectation $\bbE_{x_0 \sim p_\theta(\cdot \mid s_t, t)}$ yields the stated formula.
\end{proof}

\begin{lemma_ap}[Two-stage sampling for the parametrized backward step]
    Fix $t \ge 1$. Sampling from $p_\theta(\cdot \mid s_t, t, W)$ is equivalent to the following two-stage procedure:
    \begin{enumerate}[leftmargin=20pt]
        \item \textbf{Prediction:} Sample an estimated clean datum $\hat{x}_0 \sim p_\theta(\cdot \mid s_t, t)$.
        \item \textbf{Transition:} Sample the previous state using the exact kernel conditioned on $\hat{x}_0$ and $W$:
        \begin{equation*}
            s_{t-1} \sim q(\cdot \mid s_t, \hat{x}_0, W).
        \end{equation*}
    \end{enumerate}
\end{lemma_ap}
\begin{proof}
    For any measurable set $A \subset \tilde{\calX} \times \calZ$, the probability of $s_{t-1} \in A$ under the two-stage procedure is given by integrating the transition probability over the predicted distribution:
    \begin{equation*}
        \int_{\calX} q(A \mid s_t, x_0, W) p_\theta(dx_0\mid s_t,t),
    \end{equation*}
    where $q(A \mid s_t, x_0, W) := \int_A q(ds'\mid s_t,x_0,W)$. This expression coincides precisely with the probability assigned to the set $A$ by the mixture-kernel definition of $p_\theta(s_{t-1} \mid s_t, t, W)$.
\end{proof}

Although it is trivial, this lemma provides the theoretical justification for implementing the backward step by first drawing a single estimated $\hat{x}_0$, rather than explicitly forming a mixture density. Based on this, the practical generation step proceeds as follows:

\textbf{1. Mask backward step:} \quad Sample $M_{t-1} \sim q(M_{t-1} \mid M_t, W)$. This is efficiently done by sampling group-level transitions $G_{t-1} \sim q(G_{t-1} \mid G_t, W)$ based on the partition $W$ and lifting to $M_{t-1}$.

\textbf{2. Deterministic data-state update:} \quad Set $x_{t-1} = \mathsf{mask}(\hat{x}_0, M_{t-1})$, where $\hat{x}_0 \sim p_\theta( \cdot  \mid s_t, t)$.

\textbf{3. Gaussian backward step for $z$:} \quad Sample $z_{t-1}$ from the factorized Gaussian kernel derived in \cref{app:lem:Exact backward transition kernel of z}:
\begin{equation*}
    z_{t-1}^u \sim q(z_{t-1}^u \mid z_t^u, M_{t-1}^u, M_t^u, \hat{x}_0^u).
\end{equation*}
Since $\hat{x}_0$ is fixed, this step simply uses the closed-form Gaussian parameters $\tilde{\mu}_t^u$ and $\tilde{\beta}_t(u)$ substituting $z_0^u = e_u(\hat{x}_0^u)$.

\subsection{Training Loss via Hybrid Path Matching}
\label{app:subsec:path_matching}

We now derive the training objective for our hybrid masked diffusion model. While maximizing the log-likelihood $\log p_\theta(s_0)$ via the Evidence Lower Bound (ELBO) is a standard and natural approach, it presents mathematical challenges in our hybrid framework. Specifically, the use of Dirac delta distributions for continuous feature prediction introduces singularity issues, making the KL divergence infinite when a newly revealed point prediction differs from its target. To circumvent this limitation while maintaining a rigorous framework, we adopt a \textit{path matching} approach, aiming to train the parametrized backward process $p_\theta(s_{0:T})$ to approximate the exact time-reversal of the forward process $q(s_{0:T})$. We note that this objective follows the spirit of denoising score matching \citep{vincent2011connection, song2019generative} and flow matching \citep{lipman2022flow}, minimizing the discrepancy between the generative and data-corrupting transition kernels rather than performing direct density estimation.

\textbf{Generative backward process.} \quad We assume the partition $W=\mbra{P_1, \dots, P_K}$ is sampled from the prior $p(w)$. Conditioned on $W$, the parametrized backward transitions factorize over the disjoint groups defined by the partition. Accordingly, the joint generative distribution is:
\begin{equation*}
    p_\theta(s_{0:T}\mid W) := p(s_T\mid W) \prod_{t=1}^T \prod_{k=1}^K p_\theta(s_{t-1}^{(k)} \mid s_t, t, W),
\end{equation*}
where $s_t^{(k)}$ denotes the subset of the state corresponding to the $k$-th group $P_k$. We recall that we parametrize the transition kernel via a shared network that predicts the clean data $x_0$, exploiting the tractable posterior structure of the forward process.

\textbf{Clean data prediction model.} \quad Here, we model the clean data distribution $p_\theta(x_0 \mid s_t, t)$ (shared across all $W$). Using factorized prediction heads conditioned on the full state, we define:
\begin{equation*}
    p_\theta(x_0 \mid s_t, t) = \prod_{u \in \calI_\ct} p_\theta(x_0^u \mid s_t, t) \times \prod_{u \in \calI_\dt} p_\theta(x_0^u \mid s_t, t).
\end{equation*}
The following heads apply when $M_t^u=1$; for $M_t^u=0$, the predictor copies $x_t^u$ exactly.
For continuous features ($u \in \calI_\ct$), we utilize a Dirac delta distribution centered at the prediction $\mu_\theta^u(s_t, t)$:
\begin{equation*}
    p_\theta(x_0^u \mid s_t, t) := \delta(x_0^u - \mu_\theta^u(s_t, t)).
\end{equation*}
For discrete features ($u \in \calI_\dt$), we use a categorical distribution parametrized by $\pi_\theta^u(s_t, t)$:
\begin{equation*}
    p_\theta(x_0^u \mid s_t, t) := \text{Cat}(x_0^u; \pi_\theta^u(s_t, t)).
\end{equation*}

\textbf{Hybrid ground cost and weighted Wasserstein distance.} \quad
To quantify generation quality on $\tilde{\calX}\times\calZ$, use the metric from \cref{subsec:training_objective}. For a state $s=(x,z)$, write $M^u:=\bbI(x^u=m)$ locally, and similarly $\hat M^u$ for $\hat s$. Set $\epsilon_u=\epsilon_\ct>0$ for continuous features and $\epsilon_u=\epsilon_\dt>0$ for discrete features, with $\tau>0$. Let $r_u(m)=0$, $r_u(x)=x$ for continuous values, and $r_u(x)=\operatorname{onehot}(x)/\sqrt2$ for categories. Define
\begin{equation*}
\Phi_u(s^u)=(\sqrt\tau M^u,r_u(x^u),\sqrt{\epsilon_u}z^u),
\qquad c_u^{(\epsilon,\tau)}(s^u,\hat s^u)=\|\Phi_u(s^u)-\Phi_u(\hat s^u)\|^2.
\end{equation*}
For matching masks, this measures feature and latent differences; when masks disagree, it also includes the penalty $\tau$. Explicitly:

\textit{1) Continuous coordinates ($u \in \calI_\ct$):}
\begin{equation*}
    c_u^{(\epsilon, \tau)}\sbra{s^u, \hat{s}^u} =
    \begin{cases}
        \tau+\|r_u(x^u)-r_u(\hat x^u)\|^2+\epsilon_u\|z^u-\hat z^u\|^2, & M^u\ne\hat M^u , \\
        \abs{x^u - \hat{x}^u}^2 + \epsilon_\ct \abs{z^u - \hat{z}^u}^2, & M^u=\hat M^u=0 , \\
        \epsilon_\ct \abs{z^u - \hat{z}^u}^2, & M^u=\hat M^u=1 .
    \end{cases}
\end{equation*}
When both are masked, the exact value of $x^u$ is semantically meaningless, so we only measure the discrepancy in the auxiliary latent $z$.

\textit{2) Discrete coordinates ($u \in \calI_\dt$):}
\begin{equation*}
    c_u^{(\epsilon, \tau)}\sbra{s^u, \hat{s}^u} =
    \begin{cases}
        \tau+\|r_u(x^u)-r_u(\hat x^u)\|^2+\epsilon_u\|z^u-\hat z^u\|^2, & M^u\ne\hat M^u, \\
        \bbI\sbra{x^u \neq \hat{x}^u} + \epsilon_\dt \norm{z^u-\hat z^u}_2^2, & M^u=\hat M^u=0, \\
        \epsilon_\dt \norm{z^u-\hat z^u}_2^2, & M^u=\hat M^u=1.
    \end{cases}
\end{equation*}

The global squared hybrid ground cost $d_{\epsilon, \tau}^2$ is the sum of coordinate costs:
\begin{equation*}
    d_{\epsilon, \tau}(s, \hat{s})^2 := \sum_{u=1}^d c_u^{(\epsilon, \tau)}\sbra{s^u, \hat{s}^u}.
\end{equation*}
The map $\Phi=(\Phi_u)_u$ is injective, so $d_{\epsilon,\tau}$ is a genuine metric; write $d=d_{\epsilon,\tau}$ as in the main text.
Accordingly, the squared $(\epsilon, \tau)$-weighted 2-Wasserstein distance between distributions  $Q$ and $P$ is:
\begin{equation*}
    W_{\epsilon, \tau}^2(Q, P) := \inf_{\gamma \in \Pi(Q, P)} \bbE_{(s, \hat{s}) \sim \gamma} \lbra{ d_{\epsilon, \tau}(s, \hat{s})^2 }.
\end{equation*}

We write $W_{p,d}$ for the $p$-Wasserstein distance with this metric, so $W_{\epsilon,\tau}=W_{2,d}$. The local cost below uses $W_{2,d}^2$, while generation-error propagation uses $W_{1,d}$.

For \cref{lem:wasserstein_bound} below, let $s_t=(x_t,z_t)$ denote the augmented state at time $t$. Given $W$, $q(s_t\mid W)$ is its forward distribution starting from $x_0\sim p_{\rm data}$, while $p_\theta(s_t\mid W)$ is its distribution under the model's backward process starting from $p(s_T\mid W)$. We assume finite second moments averaged over $W\sim p(w)$:
\begin{equation}
\label{eq:moment_assumptions}
\bbE_W\!\left[
\bbE_{q(s_t\mid W)}\|\Phi(s_t)\|^2+\bbE_{p_\theta(s_t\mid W)}\|\Phi(s_t)\|^2
\right]
<\infty, \qquad t=0,\ldots,T.
\end{equation}

\begin{lemma_ap}[Wasserstein Bound via Hybrid Path Matching]
\label{lem:wasserstein_bound}
Assume the moment conditions in \cref{eq:moment_assumptions} and $W_{1,d}$-Lipschitz backward kernels on compatible domains containing the supports of both processes, with constants $\kappa_t>0$ uniform in $W$:
\begin{equation*}
    W_{1,d}(p_\theta(\cdot \mid s, t, W), p_\theta(\cdot \mid s', t, W)) \le \kappa_t \, d_{\epsilon, \tau}(s, s').
\end{equation*}
Then, the squared $1$-Wasserstein distance between $q(s_0)$ and $p_\theta(s_0)$ is upper bounded by:
\begin{equation*}
    W_{1,d}^2(q(s_0),p_\theta(s_0))
    \le 2\sbra{\prod_{t=1}^T \kappa_t^2}
    \bbE_{W}\sbra{ W_{\epsilon, \tau}^2(q(s_T \mid W), p(s_T\mid W)) }
    + 2 S_\kappa \, \bbE_{W}\sbra{ \calJ^W_{\epsilon, \tau}(\theta) },
\end{equation*}
where $S_\kappa := \sum_{t=1}^T (\prod_{j=1}^{t-1} \kappa_j^2)$ is a structural constant determined by the Lipschitz coefficients. Here, $\calJ^W_{\epsilon, \tau}(\theta)$ represents the hybrid path matching objective conditioned on $W$, defined as:
\begin{equation*}
\begin{aligned}
    \calJ^W_{\epsilon, \tau}(\theta)
    &:= \sum_{t=1}^T
    \bbE_{x_0 \sim p_{\text{data}} }
    \bbE_{s_t \sim q(\cdot \mid x_0, W)} \lbra{
    W_{\epsilon, \tau}^2\sbra{
    q(\cdot \mid s_t, x_0, W),
    p_\theta(\cdot \mid s_t, t, W) }}.
\end{aligned}
\end{equation*}
\end{lemma_ap}

\begin{proof}
Let $q_t(\cdot) := q(s_t \mid W)$ and $p_t(\cdot) := p_\theta(s_t \mid W)$ denote the time-$t$ marginals conditioned on $W$, and define the error term $e_t(W):=W_{1,d}(q_t,p_t)$.
We denote the backward Markov kernel as $K_{t,W}(s, dy) := p_\theta(s_{t-1} \in dy \mid s_t=s, t, W)$. For a measure $\mu$, the pushforwarded measure is denoted by $(\mu K_{t,W})(A) := \int K_{t,W}(s, A) \, \mu(ds)$.

\noindent \textbf{1. Mixture bound over $W$.}
Since $W$ is a latent variable, the marginals $q(s_0)$ and $p_\theta(s_0)$ are mixtures of $q(s_0\mid W)$ and $p_\theta(s_0 \mid W)$ with respect to $p(w)$.
By coupling the mixtures and applying Jensen's inequality (by constructing a joint coupling $\bar{\gamma}(dW, ds, d\hat{s}) = p(dW)\gamma_W^\star(ds, d\hat{s})$ where $\gamma_W^\star$ is optimal coupling of $q(s_0 \mid W)$ and $p_\theta(s_0 \mid W)$ for each $W$), we have:
\begin{equation}
\label{eq:mixture_convexity}
W_{1,d}^2\sbra{q(s_0),p_\theta(s_0)}
\le \bbE_W \lbra{ W_{1,d}^2\sbra{q(s_0\mid W),p_\theta(s_0\mid W)} }
= \bbE_W \lbra{ e_0(W)^2 }.
\end{equation}

\noindent \textbf{2. Kernel contraction property.}
By the Lipschitz assumption of the backward transition kernel, for any $s, s'$, $W_{1,d}(K_{t,W}(s, \cdot), K_{t,W}(s', \cdot)) \le \kappa_t d(s, s')$.
Consider any two probability measures $\mu, \nu$. Let $\pi \in \Pi(\mu, \nu)$ be their optimal coupling. We construct a coupling for $\mu K_{t,W}$ and $\nu K_{t,W}$ by composing $\pi$ with the optimal kernel couplings given $(s, s')$. Then:
\begin{equation}
\label{eq:kernel_contraction}
\begin{aligned}
W_{1,d}(\mu K_{t,W},\nu K_{t,W})
&\le\int W_{1,d}(K_{t,W}(s,\cdot),K_{t,W}(s',\cdot))\,\pi(ds,ds')\\
&\le\kappa_t\int d(s,s')\,\pi(ds,ds')
=\kappa_t W_{1,d}(\mu,\nu).
\end{aligned}
\end{equation}

\noindent \textbf{3. One-step recursion.}
The backward process satisfies $p_{t-1} = p_t K_{t,W}$. By the triangle inequality and the contraction property \eqref{eq:kernel_contraction}:
\begin{align}
e_{t-1}(W) &= W_{1,d}(q_{t-1}, p_{t-1}) = W_{1,d}(q_{t-1}, p_t K_{t,W}) \nonumber \\
&\le W_{1,d}(q_{t-1}, q_t K_{t,W}) + W_{1,d}(q_t K_{t,W}, p_t K_{t,W}) \nonumber \\
&\le \delta_t(W) + \kappa_t e_t(W),
\label{eq:recursion_step}
\end{align}
where $\delta_t(W) := W_{1,d}(q_{t-1}, q_t K_{t,W})$ represents the one-step kernel approximation error.

\noindent \textbf{4. Bounding the kernel approximation error.}
Note that $q_{t-1}$ is the marginal of the joint $q(s_t, s_{t-1} \mid W)$, and $q_t K_{t,W}$ is the marginal of the joint induced by $s_t \sim q_t$ and transition $K_{t,W}$. Therefore, by $W_{1,d}\le W_{2,d}$ and convexity of $W_{2,d}^2=W_{\epsilon,\tau}^2$:
\begin{equation*}
\delta_t(W)^2 \le \bbE_{s_t \sim q_t} \lbra{ W_{\epsilon, \tau}^2\sbra{ q(\cdot \mid s_t, W), K_{t,W}(s_t, \cdot) } }.
\end{equation*}
Using the disintegration $q(\cdot \mid s_t, W) = \int q(\cdot \mid s_t, x_0, W) \, q(dx_0 \mid s_t, W)$ and applying convexity again over $x_0$:
\begin{align*}
\delta_t(W)^2 &\le \bbE_{s_t \sim q_t} \bbE_{x_0 \sim q(\cdot \mid s_t, W)} \lbra{ W_{\epsilon, \tau}^2\sbra{ q(\cdot \mid s_t, x_0, W), p_\theta(\cdot \mid s_t, t, W) } }\\
&= \bbE_{x_0 \sim p_{\text{data}}} \bbE_{s_t \sim q(\cdot \mid x_0, W)} \lbra{ W_{\epsilon, \tau}^2\sbra{ q(\cdot \mid s_t, x_0, W), p_\theta(\cdot \mid s_t, t, W) } }.
\end{align*}
Summing over $t$, we identify the RHS bound with the defined path matching cost in the lemma:
\begin{equation*}
\sum_{t=1}^T \delta_t(W)^2 \le \calJ^W_{\epsilon, \tau}(\theta).
\end{equation*}

\noindent \textbf{5. Unrolling and final bound.}
Iterating the recursion \eqref{eq:recursion_step} from $t=1$ to $T$:
\begin{equation*}
e_0(W) \le \sbra{\prod_{t=1}^T \kappa_t} e_T(W) + \sum_{t=1}^T \sbra{\prod_{j=1}^{t-1} \kappa_j} \delta_t(W).
\end{equation*}
Let $\bar{\kappa}_t := \prod_{j=1}^{t-1} \kappa_j$. Using the inequality $(X+Y)^2 \le 2X^2 + 2Y^2$ and the Cauchy-Schwarz inequality $(\sum \bar{\kappa}_t \delta_t)^2 \le (\sum \bar{\kappa}_t^2)(\sum \delta_t^2)$:
\begin{align*}
e_0(W)^2
&\le 2\bar{\kappa}_{T+1}^2 e_T(W)^2 + 2\sbra{\sum_{t=1}^T \bar{\kappa}_t^2}\sbra{\sum_{t=1}^T \delta_t(W)^2} \nonumber \\
&\le 2 \bar{\kappa}_{T+1}^2 e_T(W)^2 + 2 S_\kappa \, \calJ^W_{\epsilon, \tau}(\theta),
\end{align*}
where $S_\kappa := \sum_{t=1}^T \prod_{j=1}^{t-1} \kappa_j^2$.
Finally, $e_T(W)^2\le W_{2,d}^2(q(s_T\mid W),p(s_T\mid W))$. Taking expectation over $W$ and applying \eqref{eq:mixture_convexity} yields the result.
\end{proof}

\textbf{Coordinate-wise bound for the weighted Wasserstein distance.} \quad
To derive a tractable training objective from $\calJ^W_{\epsilon, \tau} (\theta)$, we establish a coordinate-wise bound for the weighted Wasserstein distance. For a single coordinate $u$, let $Q^u$ and $P^u$ be distributions on the coordinate state space $\tilde{\calX}_u \times \calZ_u$. We define the coordinate-wise weighted Wasserstein distance as:
\begin{equation*}
    W_{\epsilon, \tau, u}^2(Q^u, P^u) := \inf_{\gamma_u \in \Pi(Q^u, P^u)} \bbE_{(s^u, \hat{s}^u) \sim \gamma_u} \lbra{ c_u^{(\epsilon, \tau)}\sbra{s^u, \hat{s}^u} }.
\end{equation*}

A useful way to control this one-step distance is to couple the exact and parametrized backward kernels with the same backward mask transition. The following bound makes this shared-mask construction explicit.

\begin{proposition_ap}[Shared-mask coupling bound]
\label{app:prop:shared_mask_coupling_bound}
Fix $t\in\{1,\ldots,T\}$, $s_t=(x_t,z_t)$, $x_0$, and $W$. Let $Q:=q(\cdot\mid s_t,x_0,W)$ and $P:=p_\theta(\cdot\mid s_t,t,W)$ be the exact and parametrized one-step backward kernels on $s_{t-1}$. Then there exists a coupling $\gamma_{t,W}\in\Pi(Q,P)$ such that
\begin{equation*}
    W_{\epsilon,\tau}^2(Q,P)
    \le
    \bbE_{\gamma_{t,W}}
    \left[
        \sum_{u=1}^d
        c_u^{(\epsilon,\tau)}
        (s_{t-1}^u,\hat s_{t-1}^u)
    \right].
\end{equation*}
\end{proposition_ap}

\begin{proof}
Sample the backward group mask once, $G_{t-1}\sim q(G_{t-1}\mid G_t,W)$, and use this same $G_{t-1}$ for both kernels $Q$ and $P$. This induces the same feature-level mask $M_{t-1}^u=G_{t-1}^{g_W(u)}$ for all $u\in[d]$. Next sample the model clean-data prediction $\hat x_0\sim p_\theta(\cdot\mid s_t,t)$. For coordinates with $M_t^u=0$, both kernels copy the current unmasked state, so we set $\hat s_{t-1}^u=s_{t-1}^u=s_t^u$. For flip coordinates with $M_t^u=1$ and $M_{t-1}^u=0$, pair the exact clean value $x_0^u$ with the model prediction $\hat x_0^u$. For keep coordinates with $M_{t-1}^u=M_t^u=1$, couple the Gaussian $z$-backward transitions synchronously by using the same Gaussian noise. This defines $s_{t-1}\sim Q$ and $\hat s_{t-1}\sim P$, hence a valid coupling $\gamma_{t,W}\in\Pi(Q,P)$. Since $M_{t-1}$ is shared almost surely, the mask-mismatch term in $c_u^{(\epsilon,\tau)}$ is always zero. Finally, by the definition of the weighted Wasserstein distance as an infimum over couplings,
\begin{equation*}
    \begin{aligned}
    W_{\epsilon,\tau}^2(Q,P)
    &=
    \inf_{\gamma\in\Pi(Q,P)}
    \bbE_{\gamma}
    \left[
        \sum_{u=1}^d
        c_u^{(\epsilon,\tau)}
        (s_{t-1}^u,\hat s_{t-1}^u)
    \right] \le
    \bbE_{\gamma_{t,W}}
    \left[
        \sum_{u=1}^d
        c_u^{(\epsilon,\tau)}
        (s_{t-1}^u,\hat s_{t-1}^u)
    \right].
    \end{aligned}
\end{equation*}
\end{proof}

This bound shows that, once the backward mask transition is shared, the one-step kernel discrepancy can be controlled through coordinate-wise reconstruction errors. This is the link between the weighted Wasserstein trajectory objective and the explicit hybrid path-matching loss below.

\begin{proposition_ap}[Hybrid Path Matching Objective]
\label{prop:hybrid_traj_objective_rigorous}
Define the \textit{hybrid path matching objective} $\bbE_{W\sim p(w)}\lbra{\calJ^W_{\epsilon, \tau}(\theta)}$ between the forward trajectory $q(s_{0:T})$ and the parametrized backward trajectory $p_\theta(s_{0:T})$:
\begin{equation*}
\begin{aligned}
\bbE_{W\sim p(w)} \lbra{\calJ^W_{\epsilon, \tau}(\theta)}
&:= \sum_{t=1}^T
\bbE_{\substack{W\sim p(w),\; x_0 \sim p_{\text{data}}\\
s_t \sim q(\cdot \mid x_0, W)}}  \lbra{
W_{\epsilon, \tau}^2 \sbra{
q (\cdot \mid s_t, x_0, W),
p_\theta (\cdot \mid s_t, t, W)} }.
\end{aligned}
\end{equation*}
Then, the objective $\bbE_W\lbra{\calJ^W_{\epsilon, \tau}(\theta)}$ is upper bounded by the explicit training loss $\calL_{\epsilon, \tau}(\theta)$ as $ \bbE_W\lbra{\calJ^W_{\epsilon, \tau}(\theta)} \le T\,\calL_{\epsilon, \tau}(\theta)$, where the explicit training loss $\calL_{\epsilon, \tau}(\theta)$ is given by
\begin{equation*}
\begin{aligned}
\calL_{\epsilon, \tau}(\theta)
&:= \bbE_{t \sim \text{Unif}(\mbra{1,...,T}), W, x_0, s_t}
\Bigg[
\sum_{u\in\calI_\dt} M_t^u \Gamma_t^{\epsilon, \tau}(u)
\ell_{\text{CE}}\sbra{x_0^u;\pi_\theta^u(s_t,t)} \\
&\qquad\quad
+ \sum_{u\in\calI_\ct} M_t^u \Lambda_t^{\epsilon, \tau}(u)
\abs{x_0^u-\mu_\theta^u(s_t,t)}^2
\Bigg],
\end{aligned}
\end{equation*}
with the weighting terms defined as
\begin{align*}
 \Gamma_t^{\epsilon, \tau}(u)
 &:= \rho_t^{\text{flip}} (1 +\epsilon_\dt \Delta_u^2)
 + \rho_t^{\text{keep}} \epsilon_\dt A_t(u)^2 \Delta_u^2, \\
 \Lambda_t^{\epsilon, \tau}(u)
 &:= \rho_t^{\text{flip}} \sbra{ 1 + \epsilon_\ct}
 + \rho_t^{\text{keep}} \epsilon_\ct A_t(u)^2,
\end{align*}
where
\begin{align*}
    \rho_t^{\text{flip}}
    &:= \frac{\bar{\alpha}_{t-1} - \bar{\alpha}_t}{1-\bar{\alpha}_t}, \quad
    \rho_t^{\text{keep}}
    := \frac{1-\bar{\alpha}_{t-1}}{1-\bar{\alpha}_t}, \quad
    A_t(u):=\frac{\sqrt{\bar\gamma_{t-1}(u)}(1-\gamma_t(u))}{1-\bar\gamma_t(u)}
\end{align*}
and $\Delta_u := \sup_{x, \hat{x} \in \calV_u} \norm{e_u(x) - e_u(\hat{x})}_2$ is the embedding diameter for discrete coordinate $u$.
If the finite-second-moment and uniform $W_{1,d}$ kernel-stability assumptions of \cref{lem:wasserstein_bound} hold, then, writing $\mathcal C_{\rm prior}:=\mathbb E_W W_{2,d}^2(q(s_T\mid W),p(s_T\mid W))$,
\begin{equation*}
W_{1,d}^2(q(s_0),p_\theta(s_0))
\le 2\Bigl(\prod_{t=1}^T\kappa_t^2\Bigr)\mathcal C_{\rm prior}
+2T S_\kappa\calL_{\epsilon,\tau}(\theta).
\end{equation*}
\end{proposition_ap}

\begin{proof}
Fix $t \in \mbra{1,\dots,T}$. Let $Q := q(\cdot \mid s_t, x_0, W)$ and $P := p_\theta(\cdot \mid s_t, t, W)$ be distributions on $s_{t-1} \in \tilde{\calX} \times \calZ$. By \cref{app:prop:shared_mask_coupling_bound}, there exists an admissible coupling $\gamma_{t,W}\in\Pi(Q,P)$ such that
\begin{equation*}
    W_{\epsilon,\tau}^2(Q,P)
    \le
    \bbE_{\gamma_{t,W}}
    \left[
        \sum_{u=1}^d
        c_u^{(\epsilon,\tau)}(s_{t-1}^u,\hat s_{t-1}^u)
    \right].
\end{equation*}
By linearity of expectation, it suffices to bound the coordinate-wise costs under this constructed coupling:
\begin{equation*}
    \bbE_{\gamma_{t,W}}
    \left[
        \sum_{u=1}^d
        c_u^{(\epsilon,\tau)}(s_{t-1}^u,\hat s_{t-1}^u)
    \right]
    =
    \sum_{u=1}^d
    \bbE_{\gamma_{t,W}}
    \left[
        c_u^{(\epsilon,\tau)}(s_{t-1}^u,\hat s_{t-1}^u)
    \right].
\end{equation*}
Since $M_t^u$ is deterministic given $s_t$, we analyze the cases based on the mask status.

\textbf{Case 1: Currently unmasked coordinate ($M_t^u=0$).}
By monotonicity of the masking schedule $M_{t-1}^u \leq M_t^u$, we have $M_{t-1}^u = 0$. Under the shared coupling, both kernels copy the current unmasked state:
\begin{equation*}
    s_{t-1}^u=\hat s_{t-1}^u=s_t^u.
\end{equation*}
Hence
\begin{equation*}
    \bbE_{\gamma_{t,W}}
    \left[
    c_u^{(\epsilon,\tau)}(s_{t-1}^u,\hat s_{t-1}^u)
    \right]
    =0.
\end{equation*}
This justifies the filtering factor $M_t^u$ in the loss $\calL_{\epsilon, \tau}$.

\textbf{Case 2: Masked Discrete Feature ($M_t^u=1, u \in \calI_\dt$).}
We bound the coordinate cost under the shared coupling. Let $Q^u$ and $P^u$ be the coordinate marginals, and let $\gamma^u$ denote the corresponding coordinate marginal of $\gamma_{t,W}$. Note that both coordinate kernels are mixtures over the backward mask transition $M_{t-1}^u \in \mbra{0, 1}$ with the same mixing probabilities: $\rho_t^{\text{flip}} := q(M_{t-1}^u=0 \mid M_t^u=1)$ and $\rho_t^{\text{keep}} := q(M_{t-1}^u=1 \mid M_t^u=1)$.
The shared-mask coupling synchronizes the latent mask transition $M_{t-1}^u$ and applies a synchronous coupling conditioned on it:
\begin{equation*}
    \gamma^u := \sum_{b \in \mbra{0,1}} \rho_t^{(b)} \, \gamma^u_{b}, \quad \text{where } \gamma^u_{b} \in \Pi(Q^u(\cdot \mid M_{t-1}^u = b), P^u(\cdot \mid M_{t-1}^u=b)).
\end{equation*}
Specifically, for the keep case $(b=1, \rho_t^{(1)} :=\rho_t^\text{keep})$, we choose $\gamma^u_\text{keep}$ to be the \textit{synchronous coupling} (sharing the Gaussian noise) to cancel variance terms, while for the flip case $(b=0, \rho_t^{(0)} :=\rho_t^\text{flip})$, any coupling $\gamma^u_\text{flip}$ pairing $Q^u(\cdot \mid M_{t-1}^u = 0)$ and $ P^u(\cdot \mid M_{t-1}^u=0)$ suffices. In this construction, since the mask status matches almost surely, the mask mismatch penalty $\tau$ contributes zero.

\textit{(a) Flip subcase ($M_{t-1}^u=0$).} Condition on the event $\mbra{M_t^u = 1, M_{t-1}^u = 0}$, which occurs with probability $\rho_t^\text{flip}$. Under $Q^u$, $x_{t-1}^u = x_0^u$ and $z_{t-1}^u = e_u(x_0^u)$. Under $P^u$, the model predicts $\hat{x}_0^u \sim \pi_\theta^u(\cdot \mid s_t, t)$, setting $\hat{x}_{t-1}^u = \hat{x}_0^u$ and $\hat{z}_{t-1}^u = e_u(\hat{x}_0^u)$. Thus, the coordinate-wise ground cost is:
\begin{align*}
    c_u^{(\epsilon, \tau)}(s^u, \hat{s}^u)
    &\le \bbI(x_0^u \neq \hat{x}_0^u)
    + \epsilon_\dt \norm{ e_u(x_0^u) - e_u(\hat{x}_0^u)}^2 \\
    &\le (1 + \epsilon_\dt \Delta_u^2) \bbI(x_0^u \neq \hat{x}_0^u),
    \qquad (s^u,\hat s^u)\sim\gamma^u(\cdot\mid M_{t-1}^u=0).
\end{align*}
Also, by taking the expectation over $\gamma^u$,
\begin{equation}
    \label{eqn:cross_entropy_argument}
    \bbE_{\gamma^u}[\bbI \sbra{x_0^u \neq \hat{x}_0^u}] = 1- \pi_\theta^u(x_0^u \mid s_t,t) \leq -\log \pi_\theta^u (x_0^u \mid s_t, t) = \ell_{\text{CE}}(x_0^u ; \pi_\theta^u (s_t, t)),
\end{equation}
holds using an identity $1-p \leq -\log p$ \ for $0 \leq p \leq 1$. Therefore, this gives:
\begin{equation}
    \bbE_{\gamma^u}\lbra{c_u^{(\epsilon, \tau)}(s^u, \hat{s}^u) \mid M_{t-1}^u = 0} \leq (1 + \epsilon_\dt \Delta_u^2) \ell_{\text{CE}}(x_0^u ; \pi_\theta^u (s_t, t)).
\end{equation}

\textit{(b) Keep subcase ($M_{t-1}^u=1$).} Condition on the event $\mbra{M_t^u = 1, M_{t-1}^u = 1}$, which happens with probability $\rho_t^{\text{keep}}$.
Because the feature $x_{t-1}^u$ stays masked ($x_{t-1}^u = m$), the cost of discrete part $x_u$ is zero, and the cost arises solely from the augmented $z^u$.
Under $Q^u$, $z_{t-1}^u \sim \calN(\tilde{\mu}_t^u(e_u(x_0^u), z_t^u), \tilde{\beta}_t(u)I)$. Under $P^u$, $\hat{z}_{t-1}^u \sim \calN(\tilde{\mu}_t^u(e_u(\hat{x}_0^u), z_t^u), \tilde{\beta}_t(u)I)$ with $\hat{x}_0^u \sim \pi_\theta^u (\cdot \mid s_t, t)$. Therefore, the coordinate-wise ground cost becomes:
\begin{equation*}
    c_u^{(\epsilon, \tau)} (s^u, \hat{s}^u) = 0 + \epsilon_\dt \norm{z_{t-1}^u - \hat{z}_{t-1}^u}_2^2, \qquad (s^u,\hat s^u)\sim\gamma^u(\cdot\mid M_{t-1}^u=1).
\end{equation*}
Hence, under the shared-mask coupling $\gamma^u \in \Pi(Q^u, P^u)$ ,
\begin{align*}
    \bbE_{\gamma^u} \lbra{c_u^{(\epsilon, \tau)} (s^u, \hat{s}^u) \mid M_{t-1}^u = 1} &= \epsilon_\dt \bbE_{\hat{x}_0^u \sim \pi_\theta^u} \lbra{\norm{\tilde{\mu}_t^u(e_u(x_0^u),z_t^u) - \tilde{\mu}_t^u(e_u(\hat{x}_0^u),z_t^u)}_2^2} \\
    &= \epsilon_\dt A_t(u)^2 \bbE_{\hat{x}_0^u \sim \pi_\theta^u} \lbra{\norm{e_u(x_0^u) - e_u(\hat{x}_0^u)}_2^2} \\
    &\leq \epsilon_\dt A_t(u)^2 \Delta_u^2 \bbE_{\hat{x}_0^u \sim \pi_\theta^u} \lbra{\bbI\sbra{x_0^u \neq \hat{x}_0^u}} \\
    &\leq \epsilon_\dt A_t(u)^2 \Delta_u^2 \ell_{\text{CE}}(x_0^u; \pi_\theta^u(s_t, t)),
\end{align*}
where the last inequality comes from the same argument used in \eqref{eqn:cross_entropy_argument}.

Finally, combining (a) and (b), we obtain the weighted CE loss:
\begin{equation*}
    \bbE_{\gamma_{t,W}}
    \left[
    c_u^{(\epsilon,\tau)}(s_{t-1}^u,\hat s_{t-1}^u)
    \right]
    \le
    M_t^u
    \underbrace{\lbra{ \rho_t^{\text{flip}}(1 + \epsilon_\dt \Delta_u^2) + \rho_t^{\text{keep}} \epsilon_\dt A_t(u)^2 \Delta_u^2 }}_{:= \Gamma_t^{\epsilon, \tau}(u)}
    \ell_{\text{CE}}(x_0^u; \pi_\theta^u(s_t, t)).
\end{equation*}

\textbf{Case 3: Masked continuous feature ($M_t^u=1, u \in \calI_\ct$).}
We apply the same shared-mask coupling strategy. For continuous coordinates, we use the identity embedding $e_u(x)=x$.

\textit{(a) Flip subcase ($M_{t-1}^u=0$).} Condition on the event $\mbra{M_t^u = 1, M_{t-1}^u =0}$, whose probability is $\rho_t^{\text{flip}}$.
Under $Q^u$, the state is deterministic: $x_{t-1}^u = x_0^u$ and $z_{t-1}^u = e_u(x_0^u)$. Under $P^u$, the model predicts a deterministic mean $\mu_\theta^u(s_t, t)$, setting $\hat{x}_{t-1}^u = \mu_\theta^u$ and $\hat{z}_{t-1}^u = e_u(\mu_\theta^u)$.
The coordinate-wise ground cost is:
\begin{equation*}
    c_u^{(\epsilon, \tau)}(s^u, \hat{s}^u) = \abs{x_0^u - \mu_\theta^u}^2 + \epsilon_\ct \norm{e_u(x_0^u) - e_u(\mu_\theta^u)}^2 = (1 + \epsilon_\ct)\abs{x_0^u - \mu_\theta^u}^2.
\end{equation*}
Since the distributions are Dirac measures, the expected cost is simply the cost evaluated at the locations:
\begin{equation*}
    \bbE_{\gamma^u}\lbra{c_u^{(\epsilon, \tau)}(s^u, \hat{s}^u) \mid M_{t-1}^u = 0} = (1 + \epsilon_\ct) \abs{x_0^u - \mu_\theta^u}^2.
\end{equation*}

\textit{(b) Keep subcase ($M_{t-1}^u=1$).} Condition on the event $\mbra{M_t^u = 1, M_{t-1}^u = 1}$, which happens with probability $\rho_t^{\text{keep}}$.
Similarly, because the feature $x_{t-1}^u$ stays masked ($x_{t-1}^u = m$), the cost arises solely from the augmented latent $z^u$.
Under $Q^u$, $z_{t-1}^u \sim \calN(\tilde{\mu}_t^u(e_u(x_0^u), z_t^u), \tilde{\beta}_t(u)I)$. Under $P^u$, since the model predicts a deterministic $\mu_\theta^u$, the backward latent is a single Gaussian $\hat{z}_{t-1}^u \sim \calN(\tilde{\mu}_t^u(e_u(\mu_\theta^u), z_t^u), \tilde{\beta}_t(u)I)$.
Therefore, under the shared-mask coupling $\gamma^u \in \Pi(Q^u, P^u)$,
\begin{align*}
    \bbE_{\gamma^u}\lbra{c_u^{(\epsilon, \tau)}(s^u, \hat{s}^u) \mid M_{t-1}^u = 1} &= \epsilon_\ct \norm{\tilde{\mu}_t^u(e_u(x_0^u), z_t^u) - \tilde{\mu}_t^u(e_u(\mu_\theta^u), z_t^u)}_2^2 \\
    &= \epsilon_\ct A_t(u)^2 \norm{e_u(x_0^u) - e_u(\mu_\theta^u)}_2^2 \\
    &= \epsilon_\ct A_t(u)^2 \abs{x_0^u - \mu_\theta^u}^2.
\end{align*}

Combining (a) and (b), we obtain the weighted MSE loss:
\begin{equation*}
    \bbE_{\gamma_{t,W}}
    \left[
    c_u^{(\epsilon,\tau)}(s_{t-1}^u,\hat s_{t-1}^u)
    \right]
    \le
    M_t^u
    \underbrace{\lbra{ \rho_t^{\text{flip}}(1 + \epsilon_\ct) + \rho_t^{\text{keep}} \epsilon_\ct A_t(u)^2 }}_{:= \Lambda_t^{\epsilon, \tau}(u)}
    \abs{x_0^u - \mu_\theta^u(s_t,t)}^2.
\end{equation*}

\textbf{Final Aggregation.}
Combining the three coordinate-wise bounds with the shared-coupling bound and summing over coordinates gives
\begin{equation*}
    \begin{aligned}
    W_{\epsilon, \tau}^2(Q, P)
    \le
    &\sum_{u \in \calI_\dt}
    M_t^u \Gamma_t^{\epsilon, \tau}(u)
    \ell_{\text{CE}}(x_0^u; \pi_\theta^u(s_t,t))+
    \sum_{u \in \calI_\ct}
    M_t^u \Lambda_t^{\epsilon, \tau}(u)
    \abs{x_0^u - \mu_\theta^u(s_t,t)}^2.
    \end{aligned}
\end{equation*}
Taking expectation over $W\sim p(w)$, $x_0\sim p_{\rm data}$, and $s_t\sim q(\cdot\mid x_0,W)$, then summing over $t=1,\ldots,T$, yields
\begin{equation*}
    \bbE_W\lbra{\calJ^W_{\epsilon, \tau}(\theta)}
    \le
    T\calL_{\epsilon, \tau}(\theta),
\end{equation*}
because $\calL_{\epsilon, \tau}$ samples $t$ uniformly from $\mbra{1,\ldots,T}$. The generation-error bound follows from \cref{lem:wasserstein_bound}.
\end{proof}

\section{Adaptation of CAHMD to missing data imputation problem}
\label{app:sec:adaptation_imputation}
While the previous section established the generative framework of CAHMD on fully observed data, practical applications often involve datasets with inherent missing values. In this section, we adapt the framework to the missing data imputation task.

\subsection{Problem definition and notations}
\label{app:subsec:imputation_problem_def}
In the missing data setting, the clean sample $x_0 \in \calX$ is not fully accessible. Instead, each data point is associated with a static \textit{observation mask} $O \in \mbra{0,1}^d$. We define the sets of observed and missing indices as:
\begin{equation*}
    \Omega := \mbra{ u \in [d] : O^u = 1 }, \qquad \Omega^c := \mbra{ u \in [d] : O^u = 0 }.
\end{equation*}
Using these index sets, we partition the clean datum $x_0$ into the observed part (sub-vector) $x_{\Omega}$ and the missing part (sub-vector) $x_{\Omega^c}$, defined as:
\begin{equation*}
    x_{\Omega} := (x_0^u)_{u \in \Omega}, \qquad x_{\Omega^c} := (x_0^u)_{u \in \Omega^c}.
\end{equation*}
Conceptually, the full vector $x_0$ is recovered by combining these parts: $x_0 = (x_{\Omega}, x_{\Omega^c})$ (up to index reordering). The training dataset consists of i.i.d. pairs of the observed part and the mask:
\begin{equation*}
    \calD_{\text{obs}} = \mbra{ (x_{\Omega}^{(i)}, O^{(i)}) }_{i=1}^n.
\end{equation*}

\textbf{Missingness mechanisms.} \quad
Following the foundational framework established by \citet{rubin1976inference} and \citet{little2019statistical}, we categorize the dependency between the observation mask $O$ and the data $x_0$ into three mechanisms:
\begin{itemize}
    \item Missing Completely At Random (MCAR): The missingness is entirely independent of the data values, i.e., $p(O \mid x_0) = p(O)$.
    \item Missing At Random (MAR): The missingness depends only on the observed components, i.e., $p(O \mid x_{\Omega}, x_{\Omega^c}) = p(O \mid x_{\Omega})$.
    \item Missing Not At Random (MNAR): The missingness depends on the unobserved (missing) values $x_{\Omega^c}$, and potentially on the observed values $x_{\Omega}$ as well. In this case, the probability $p(O \mid x_0)$ cannot be simplified to depend solely on $x_{\Omega}$.
\end{itemize}
While standard imputation methods often rely on the MCAR or MAR assumption to ensure identifiability, real-world scenarios frequently involve MNAR mechanisms where the mask $O$ itself carries non-trivial information about the underlying data.

\textbf{Imputation goal.} \quad Given a tuple $(x_{\Omega}, O)$, the goal involves generating a completed sample $\hat{x}\in\calX$ from the learned conditional distribution $p_\theta(x_0 \mid x_{\Omega}, O)$. A valid completion must satisfy the consistency constraint on the observed entries:
\begin{equation*}
    \hat{x}^u=x_0^u\quad \text{for all } u \in \Omega,
\end{equation*}
while the missing part $\hat{x}_{\Omega^c} := (\hat{x}^u)_{u\in\Omega^c}$ is drawn from the conditional distribution $p_\theta(x_{\Omega^c} \mid x_{\Omega})$, approximating the true data conditional $p_{\rm data}(x_{\Omega^c}\mid x_\Omega)$.

We remark that the conditional-sampling result below concerns $p_{\rm data}(x_{\Omega^c}\mid x_\Omega)$ for fixed observed indices. Under MNAR, this can differ from the observation-aware law $p_{\rm data}(x_{\Omega^c}\mid x_\Omega,O)$.

Now, we note that the training objective $\calL(\theta)$ defined in \cref{subsec:training_objective} implicitly assumes access to the full ground truth $x_0$. However, in $\calD_{\text{obs}}$, the true values $x_{\Omega^c}$ are unavailable. Consequently, the fully observed loss cannot be directly evaluated. The following subsection introduces two training schemes to address this limitation.

\subsection{Training scheme for missing data imputation}
Since the full ground truth $x_0$ is inaccessible in the missing data setting, the fully-observed path matching objective $\calL(\theta)$ cannot be directly evaluated. To address this, we propose two distinct training strategies: (1) \textit{EM-style self-training} and (2) \textit{Observed-mask gating}. These are the two training routes in \cref{sec:imputation_adaptation}: observed-mask gating is our default, and EM-style self-training is included as a tabular reference.

\textbf{1. EM-style Self-Training.} \quad
This strategy adopts the Expectation-Maximization (EM)-style training framework, treating the missing values $x_{\Omega^c}$ as latent variables. Inspired by prior diffusion-based imputation work \citep{zhang2025diffputer}, the training alternates between two steps:
\begin{itemize}
    \item \textbf{E-step (Imputation):} Given the current model parameters $\theta^{(k)}$, generate samples for the missing part $\hat{x}_{\Omega^c}^{(k)} \sim p_{\theta^{(k)}}(\cdot \mid x_{\Omega}, O)$ to form a completed dataset $\hat{\calD}^{(k)}$.
    \item \textbf{M-step (Optimization):} Update $\theta$ by minimizing the standard unconditional objective $\calL(\theta)$ on the completed dataset $\hat{\calD}^{(k)}$.
\end{itemize}

Because the reconstruction objective is a surrogate and imputations use the current approximate model, these are EM-style updates, without a claim of monotonic likelihood improvement.

\textbf{2. Observed-mask Gating.} \quad
Alternatively, we employ a computationally efficient strategy that trains directly on the available data without explicit imputation steps. We define the \textit{effective training mask} $\widetilde M_t$ as the logical disjunction of the diffusion mask and the data missingness:
\begin{equation*}
    \widetilde M_t := M_t \vee (1-O).
\end{equation*}
This ensures that a feature is treated as masked if it is either inherently missing ($O^u=0$) or masked by the diffusion process ($M_t^u=1$).
Observed coordinates follow the forward marginal in \cref{eq:latent_forward_marginal}. Originally missing values are unavailable, so we use the zero-signal channel for their latents at every sampled training time:
\begin{equation*}
    x_t^u = m, \quad z_t^u \sim \calN(0,I)\quad\text{independently, for }t\in\{1,\ldots,T\}, \quad \text{if } O^u = 0.
\end{equation*}
Using these definitions, we define a surrogate objective $\calL_{\text{obs}}(\theta)$ that gates the loss terms by the observation mask $O$, ensuring the model is penalized only for predictions on observed features:
\begingroup
\thinmuskip=1mu
\medmuskip=1mu
\thickmuskip=1mu
\begin{equation*}
    \calL_{\text{obs}}(\theta):=\bbE\bigg[
    \sum_{u\in\calI_\dt}\mkern-4mu O^u\widetilde M_t^u\Gamma_t(u)
    \ell_{\text{CE}}\sbra{x_0^u;\pi_\theta^u(s_t,t,\widetilde M_t)}
    +\sum_{u\in\calI_\ct}\mkern-4mu O^u\widetilde M_t^u\Lambda_t(u)
    \abs{x_0^u-\mu_\theta^u(s_t,t,\widetilde M_t)}^2\bigg].
\end{equation*}
\endgroup
This objective reconstructs masked observed entries, following the available-data supervision principle in CSDI \citep{tashiro2021csdi} and Ambient Diffusion \citep{daras2023ambient}. When $O=\mathbf1$, it reduces to $\calL$.

\subsection{Conditional sampling on CAHMD}
\label{app:subsec:conditional_sampling}
Given observed indices $\Omega=\{u:O^u=1\}$ and values $a=x_\Omega$, initialize at $t=T$ with
\begin{equation*}
(x_T^u,z_T^u)=
\begin{cases}
(a^u,e_u(a^u)), & u\in\Omega,\\
(m,\xi^u), & u\in\Omega^c,
\end{cases}
\qquad \xi^u\sim\calN(0,I)\ \text{independently}.
\end{equation*}
Denote this initial law by $r_T(\cdot\mid a,W)$ and sample $s_{t-1}\sim p_\theta(\cdot\mid s_t,t,W)$ for $t=T,\ldots,1$. The copying rule preserves observed values; the following proposition gives conditions for exact conditional generation.

\begin{proposition_ap}[Validity of Conditional Sampling]
\label{app:prop:exact_conditional_sampling}
Fix $W\in\operatorname{supp}p(w)$ with $q(M_T=1-O\mid W)>0$. Assume $\bar\gamma_T(u)=0$ for $u\in\Omega^c$, $0<\bar\alpha_T<1$, and
\begin{equation*}
p_\theta(s_{t-1}\mid s_t,t,W)=q(s_{t-1}\mid s_t,W),
\qquad t=T,\ldots,1,
\end{equation*}
Then, for $p_{\rm data}(x_\Omega)$-almost every $a$, the sampler above yields
\begin{equation*}
\hat x_\Omega=a,\qquad
\hat x_{\Omega^c}\sim p_{\rm data}(\cdot\mid x_\Omega=a).
\end{equation*}
The mask-support condition holds for the singleton partition; for grouped masking, each group must lie entirely within $\Omega$ or $\Omega^c$.
\end{proposition_ap}

\begin{proof}
\begingroup
\setlength{\abovedisplayskip}{5pt}
\setlength{\belowdisplayskip}{5pt}
\setlength{\abovedisplayshortskip}{3pt}
\setlength{\belowdisplayshortskip}{3pt}
Fix $W$ and an observed value $a$ for which the conditional laws are defined, and set $E_M=\{M_T=1-O\}$.
On $E_M$, $s_T^u=(a^u,e_u(a^u))$ for $u\in\Omega$. For $u\in\Omega^c$, $\bar\gamma_T(u)=0$ gives $x_T^u=m$ and independent $z_T^u\sim\calN(0,I)$, independent of $x_0$. Hence the conditional terminal law is exactly the sampler's initialization:
\begin{equation*}
\begin{aligned}
q(ds_T\mid x_{0,\Omega}=a,E_M,W)
&=\bigotimes_{u\in\Omega}\delta_{(a^u,e_u(a^u))}(ds_T^u)
  \otimes\bigotimes_{u\in\Omega^c}\bigl[\delta_m(dx_T^u)\calN(dz_T^u;0,I)\bigr]\\
&=r_T(ds_T\mid a,W).
\end{aligned}
\end{equation*}

In the forward process, every transition using $x_0^u$ has $M_{t-1}^u=0$, so $x_0^u=x_{t-1}^u$. Otherwise, the update uses only $z_{t-1}^u$. Thus
\begin{equation*}
q(ds_t\mid s_{0:t-1},x_0,W)=q(ds_t\mid s_{t-1},W),
\qquad
q(ds_{t-1}\mid s_{t:T},W)=q(ds_{t-1}\mid s_t,W).
\end{equation*}
Moreover, on $E_M$, $x_{0,\Omega}=x_{T,\Omega}$, so the conditioning information is contained in $s_T$:
\begin{equation*}
\{x_{0,\Omega}=a,E_M\}
=\{x_{T,\Omega}=a,M_T=1-O\}.
\end{equation*}
Consequently, conditioning changes only the initial law of the backward chain. By the assumed equality of learned and true backward kernels,
\begin{equation*}
\begin{aligned}
\mathbb P_{\rm gen}(ds_{0:T}\mid a,W)
&=r_T(ds_T\mid a,W)\prod\nolimits_{t=1}^T p_\theta(ds_{t-1}\mid s_t,t,W)\\
&=q(ds_T\mid x_{0,\Omega}=a,E_M,W)\prod\nolimits_{t=1}^T q(ds_{t-1}\mid s_t,W)\\
&=q(ds_{0:T}\mid x_{0,\Omega}=a,E_M,W).
\end{aligned}
\end{equation*}
By independence of $x_0$ from $(W,E_M)$, the time-zero marginal satisfies
\begin{equation*}
\mathbb P_{\rm gen}(\hat x_{\Omega^c}\in A\mid a,W)
=q(x_{0,\Omega^c}\in A\mid x_{0,\Omega}=a,E_M,W)
=p_{\rm data}(A\mid x_\Omega=a)
\end{equation*}
for every measurable $A$. Finally, $M_{t-1}\le M_t$ and $M_T^\Omega=0$ imply $M_t^\Omega=0$ for all $t$, and the copying rule gives $x_t^\Omega=a$ throughout.
\endgroup
\end{proof}

\section{Experiment settings and Supplementary Results}
\label{app:sec:Experiment settings and Supplementary Results}

\textbf{Settings.} \quad We use PyTorch \citep{paszke2019pytorch} on Ubuntu. The main tabular benchmarks use one NVIDIA L40S (48GB), image experiments one H200 (141GB), and image--text experiments eight RTX 6000 Blackwell GPUs (96GB each).

\subsection{Dataset description.}
\Cref{tab:datasets} lists the datasets by modality. For the UCI and California Housing benchmarks, we follow DiffPuter's $70/30$ splitting procedure \citep{zhang2025diffputer} for direct comparison. IEEE-CIS retains its 45.2\% natural missingness; we additionally mask 30\% of observed test entries and evaluate only on these held-out values. Vision datasets use canonical splits, with CelebA resized to $64\times64$; IU X-Ray provides paired images and reports.

\begin{table*}[h!]
\centering
\setlength{\tabcolsep}{5pt}
\renewcommand{\arraystretch}{1.15}
\caption{Datasets used in our experiments. $d_\ct$ and $d_\dt$ count continuous and discrete coordinates. UCI and California Housing sizes are after removing incomplete or ill-defined records and prediction-target columns; IEEE-CIS retains its 45.2\% natural missingness.}
\vspace{2mm}
\label{tab:datasets}
\resizebox{\textwidth}{!}{
\begin{tabular}{ll rr rr l}
\toprule
\textbf{Modality} & \textbf{Dataset} & \textbf{$d_\ct$} & \textbf{$d_\dt$} & \textbf{Train} & \textbf{Test} & \textbf{Notes} \\
\midrule
\multicolumn{7}{l}{\textbf{Tabular}} \\
\midrule
Tabular & Adult (Census Income) \citep{adult_2}                     & 6  & 8  & 22{,}792 & 9{,}769  & UCI \\
Tabular & Default (Credit Card) \citep{uci_repository}             & 14 & 9  & 21{,}000 & 9{,}000  & UCI \\
Tabular & Dry Bean \citep{dry_bean_602}                             & 16 & 0  & 9{,}527  & 4{,}083  & UCI \\
Tabular & Gesture Phase Segmentation \citep{gesture_phase_segmentation_302}
                                                                      & 32 & 0  & 6{,}665  & 2{,}857  & UCI \\
Tabular & Letter Recognition \citep{letter_recognition_59}          & 16 & 0  & 14{,}000 & 6{,}000  & UCI \\
Tabular & MAGIC Gamma Telescope \citep{magic_gamma_telescope_159}    & 10 & 0  & 13{,}314 & 5{,}706  & UCI \\
Tabular & Online News Popularity \citep{online_news_popularity_332} & 45 & 2  & 27{,}750 & 11{,}894 & UCI \\
Tabular & Online Shoppers \citep{online_shoppers_purchasing_intention_dataset_468}
                                                                      & 10 & 7  & 8{,}631  & 3{,}699  & UCI \\
Tabular & California Housing \citep{pace1997sparse}                 & 9  & 0  & 14{,}303 & 6{,}337  & non-UCI \\
Tabular & IEEE-CIS \citep{ieeecis2019fraud} & 383 & 49 & 100{,}000 & 20{,}000 & non-UCI \\
\midrule
\multicolumn{7}{l}{\textbf{Vision}} \\
\midrule
Vision & Fashion-MNIST \citep{xiao2017fashion}                      & $28{\times}28{\times}1$ & 0 & 60{,}000  & 10{,}000 & \multicolumn{1}{c}{-} \\
Vision & CIFAR-10 \citep{krizhevsky2009learning}                    & $32{\times}32{\times}3$ & 0 & 50{,}000  & 10{,}000 & \multicolumn{1}{c}{-} \\
Vision & Tiny-ImageNet \citep{le2015tiny, russakovsky2015imagenet}                           & $64{\times}64{\times}3$ & 0 & 100{,}000 & 10{,}000 & \multicolumn{1}{c}{-} \\
Vision & CelebA (resized) \citep{liu2015faceattributes}             & $64{\times}64{\times}3$ & 0 & 162{,}770 & 19{,}962 & resized \\
\midrule
\multicolumn{7}{l}{\textbf{Vision--Text}} \\
\midrule
Vision--Text & IU X-Ray \citep{demner2016preparing}                 & $2{\times}(256{\times}256{\times}1)$ & 128 & 2{,}701 & 338 & \multicolumn{1}{c}{-}\\
\bottomrule
\end{tabular}
}
\end{table*}

\subsection{Implementation of CAHMD.}
\Cref{tab:hyperparameters} lists the hyperparameters by modality.

\textbf{Training configuration.}\quad
Observed-mask gating is the default. In the EM-style variant, the first EM iteration uses observed-mask gating to train the model and obtain an initial completion; subsequent iterations alternate training on completed data with re-imputation.

\textbf{Masking strategy and coordinate partitions.}\quad
We use coordinate-wise masking for tabular data, MNAR images, and text. For block-missing images, we use randomized block masking with $B_{\max}=8$ for FMNIST, CIFAR-10, CelebA, and Tiny-ImageNet, and $B_{\max}=32$ for IU X-Ray.

For image MNAR, we use PRDIM's rule \citep{sim2026missing} \(p(O^u=0\mid x^u)=1/(1+\exp(-\operatorname{logit}^u))\), where \(x^u\in[0,1]\) is a normalized channel value and \(\operatorname{logit}^u=\omega(x^u-b)\) with \((\omega,b)=(7,0.6)\).
For example, this masks about 35\% of RGB channel values on CIFAR-10.
We generate MCAR, MAR, and MNAR masks for tabular data using code adapted from DiffPuter \citep{zhang2025diffputer}.

\textbf{Sampling configuration.}\quad
At test time, we use the singleton partition ($B=1$), which is compatible with any observation mask. For Vision and Vision--Text, we delay unmasking until $t\le0.2T$ to allow latent refinement before reveal.

\begin{table}[h]
\centering
\caption{Hyperparameter settings for Tabular, Vision, and Vision--Text experiments.}
\vspace{2mm}
\label{tab:hyperparameters}
\setlength{\tabcolsep}{6pt}
\renewcommand{\arraystretch}{1.12}

\begin{tabularx}{\columnwidth}{@{}l *{3}{>{\centering\arraybackslash}X}@{}}
\toprule
\textbf{Hyperparameter} & \textbf{Tabular} & \textbf{Vision} & \textbf{Vision--Text} \\
\midrule

\multicolumn{4}{@{}l}{\textbf{Optimization}} \\
Training epochs & 20000 & 1000 & 1000 \\
Batch size & 4096 & 256 & 256 \\
Learning rate & $0.005$ & $0.001$ & $0.0005$ \\
Weight decay & $0.001$ & 0.0 & $0.02$ \\
Gradient clipping & 1.0 & 1.0 & 1.0 \\
LR scheduler & \makecell{Cosine+ warmup} & \makecell{Cosine+ warmup} & \makecell{Cosine+ warmup} \\
Warmup ratio & 0.05 & 0.05 & 0.05 \\
Label smoothing & 0.0 & 0.0 & 0.1 \\
\addlinespace
\midrule

\multicolumn{4}{@{}l}{\textbf{Diffusion process}} \\
Diffusion steps ($T$) & 20 & 50 & 50 \\
Noise schedule $(\bar{\gamma}_t)$ & Cosine & Cosine & Cosine \\
Masking schedule $(\bar{\alpha}_t)$ & Cosine & Cosine & Cosine \\
\addlinespace
\midrule

\multicolumn{4}{@{}l}{\textbf{Model architecture}} \\
Backbone & DiT & DiT & DiT \\
Hidden dim.\ ($d_{\text{model}}$) & 64 & 256 & 768 \\
Layers & 3 & 8 & 15 \\
Attention heads & 4 & 8 & 12 \\
Patch size & (feature-wise tokenization) & $4\times4$ & $16\times16$ \\
Dropout & 0.0 & 0.0 & 0.1 \\
\addlinespace
\bottomrule
\end{tabularx}

\vspace{3pt}
\begin{minipage}{\columnwidth}
\footnotesize
\emph{Note.} We use $\bar{\alpha}_{\min}=0.01$ and $\bar{\gamma}_{\min}=0.001$ across all experiments.
For the tabular setting (when EM training), each EM iteration uses 2000 epochs, for a total of 10 EM iterations.
Following DiffPuter \citep{zhang2025diffputer}, we average predictions over 20 samples per tabular row. We use one sample per input for Vision and Vision--Text.
For Vision--Text, the text encoder is Bio--ClinicalBERT \citep{alsentzer2019publicly} and the loss weights are
$\lambda_{\mathrm{cont}}=50.0$ and $\lambda_{\mathrm{disc}}=0.1$.
\end{minipage}
\end{table}

\subsection{Implementation details of baselines.}
We use official implementations where available, with the adaptations specified below.

\textbf{Tabular Data.} We use DiffPuter's official baseline framework and missing-mask generation \citep{zhang2025diffputer}\footnote{\url{https://github.com/hengruizhang98/DiffPuter}}.

\textbf{Vision Data.} We use official MCFlow \citep{richardson2020mcflow}\footnote{\url{https://github.com/trevor-richardson/MCFlow}} training and tune official MisGAN \citep{li2019misgan}\footnote{\url{https://github.com/steveli/misgan}}, notably increasing the observed-entry reconstruction weight $\gamma$ in its official implementation from $0$ to $100$ for stability. Image DiffPuter uses the shared DiT/EDM implementation below with $K=10$ RePainting inner loops.

\textbf{Shared diffusion implementation.} \quad
We adapt Ambient Diffusion \citep{daras2023ambient}\footnote{\url{https://github.com/giannisdaras/ambient-diffusion}} and CSDI \citep{tashiro2021csdi}\footnote{\url{https://github.com/ermongroup/CSDI}}, and implement PRDIM from its supplementary description \citep{sim2026missing} because official code was unavailable. All re-implemented diffusion baselines use a DiT \citep{peebles2023scalable} with $4\times4$ patches, width 256, 8 layers, and 8 attention heads, with EDM preconditioning and loss weighting \citep{karras2022elucidating}.

Ambient Diffusion, CSDI, and PRDIM additionally mask 10\% of observed pixels during training. Under MNAR, targets are selected feature-wise at random. Under block missingness, Ambient Diffusion uses random blocks, while CSDI and PRDIM select targets from the 4-neighbors of missing regions. Ambient Diffusion uses fixed-mask sampling at inference.

\vspace{-3pt}
\subsection{Additional Ablations}
\label{app:sec:component_ablations}
\vspace{-3pt}

\paragraph{Sensitivity to loss weights.}
We first examine how the loss coefficients affect imputation on Adult under MNAR (\cref{app:tab:raw_weight_sweep}). With $\epsilon_\ct=1$, increasing $\epsilon_\dt$ from $0$ to $0.5$ reduces MAE from $0.46$ to $0.39$ and RMSE from $0.95$ to $0.88$, with similar results across larger values. By contrast, varying $\epsilon_\ct$ alone with $\epsilon_\dt=0$ gives little improvement in reconstruction error and can reduce categorical accuracy. This motivates retaining both discrete and continuous supervision; our experiments use the stabilized weights in \cref{subsec:training_objective}.

\begin{table}[t]
\centering
\caption{\textbf{Raw-weight sweep on Adult under MNAR.} We vary $\epsilon_\dt$ and $\epsilon_\ct$, which control the discrete CE and continuous MSE loss weights, respectively, to assess sensitivity to loss weighting. Our default uses the stabilized weights in \cref{subsec:training_objective}.}
\label{app:tab:raw_weight_sweep}
\vspace{2pt}
\normalsize
\setlength{\tabcolsep}{8.0pt}
\renewcommand{\arraystretch}{1.10}
\begin{tabular}{lccc}
\toprule
\((\epsilon_{\dt}/\epsilon_{\ct})\) & MAE \(\downarrow\) & RMSE \(\downarrow\) & ACC \(\uparrow\) \\
\midrule
\(0.0/1.0\)  & 0.46 & 0.95 & 0.74 \\
\(0.5/1.0\)  & \best{0.39} & \best{0.88} & 0.75 \\
\(1.0/1.0\)  & \best{0.39} & \best{0.88} & 0.75 \\
\(2.0/1.0\)  & 0.40 & \best{0.88} & \best{0.76} \\
\(5.0/1.0\)  & 0.40 & \best{0.88} & 0.75 \\
\(10.0/1.0\) & 0.41 & 0.89 & 0.75 \\
\midrule
\(0.0/0.0\)  & 0.45 & 0.95 & 0.74 \\
\(0.0/0.5\)  & 0.45 & 0.95 & 0.74 \\
\(0.0/2.0\)  & 0.45 & 0.94 & 0.73 \\
\(0.0/5.0\)  & 0.45 & 0.94 & 0.69 \\
\(0.0/10.0\) & 0.45 & 0.94 & 0.69 \\
\bottomrule
\end{tabular}
\vspace{-4pt}
\end{table}

\paragraph{Comparison with unit weights.}
We next test whether time-dependent continuous loss weighting improves over ordinary reconstruction losses. In \cref{app:tab:unit_loss_control}, we replace $\Lambda_t(u)$ with $1$ under MNAR, keeping $\Gamma_t(u)=1$ and all other settings fixed. The default weighting improves all four CIFAR-10 metrics, while differences on Adult and News are small and metric-dependent.

\begin{table}[htbp]
\centering
\captionsetup{position=top,skip=7pt}
\caption{\textbf{Path-matching weighting versus unit-weight reconstruction under MNAR.} Dashes mark metrics not used for that modality.}
\label{app:tab:unit_loss_control}
\small
\setlength{\tabcolsep}{5pt}
\begin{tabular}{llccccc}
\toprule
Dataset & Weighting & MAE $\downarrow$ & RMSE $\downarrow$ & FID $\downarrow$ & LPIPS $\downarrow$ & ACC $\uparrow$ \\
\midrule
CIFAR-10 & Path-matching & \best{0.026} & \best{0.040} & \best{9.3} & \best{0.036} & -- \\
 & Unit MSE & 0.048 & 0.076 & 26.5 & 0.084 & -- \\
\midrule
News & Path-matching & \best{0.241} & 0.514 & -- & -- & 0.448 \\
 & Unit CE+MSE & 0.243 & \best{0.496} & -- & -- & \best{0.454} \\
Adult & Path-matching & \best{0.485} & \best{0.944} & -- & -- & \best{0.741} \\
 & Unit CE+MSE & 0.490 & 0.951 & -- & -- & 0.739 \\
\bottomrule
\end{tabular}
\end{table}

\begin{table}[htbp]
\centering
\captionsetup{position=top,skip=7pt}
\caption{\textbf{IEEE-CIS mixed-type imputation.} Training totals include E-step imputation of DiffPuter; final test-time inference is reported separately per sample.}
\label{app:tab:ieee_scalability}
\small
\setlength{\tabcolsep}{7pt}
\begin{tabular}{lcccc}
\toprule
Method & MAE $\downarrow$ & RMSE $\downarrow$ & ACC (\%) $\uparrow$ & Categorical F1 $\uparrow$ \\
\midrule
CAHMD & \best{0.083} & \best{0.444} & \best{75.5} & \best{0.463} \\
DiffPuter & 0.212 & 1.547 & 64.8 & 0.240 \\
\bottomrule
\end{tabular}
\par\smallskip
\begin{tabular}{lccc}
\toprule
Method & E-step (min) & Total training (min) & Inference/sample (ms) \\
\midrule
CAHMD & 0 & 19.9 & 14.1 \\
DiffPuter & 353.3 & 360.8 & 56.6 \\
\bottomrule
\end{tabular}
\end{table}

\subsection{Supplementary results for tabular experiments}
\label{app:sec:supp_tabular_experiments}
We report in-sample (training-set) and out-of-sample (test-set) imputation under MCAR, MAR, and MNAR, using MAE/RMSE for continuous features and accuracy for discrete features.
For the MNAR results in \cref{tab:mnar_best3_train_long,tab:mnar_best3_test_long}, we trained CAHMD using observed-mask gating. We excluded any mask on which a baseline produced an outlier. For each dataset, we then randomly selected five of the remaining masks and averaged each method's results over those same five masks.
We remark that the random seeds used to generate masks for \cref{tab:mnar_best3_train_long,tab:mnar_best3_test_long} differ from those used for \cref{fig:tabular_mnar_results}.

\begingroup
\normalsize
\setlength{\tabcolsep}{3.8pt}
\renewcommand{\arraystretch}{1.08}
\begin{longtable}{@{}llccccc@{}}
\caption{\textbf{In-sample tabular imputation.}
MNAR 30\% performance averaged over 5 random missingness realizations. MAE/RMSE are reported for all datasets; ACC only for hybrid datasets. \best{Bold}=best; \second{underline}=second best.}
\label{tab:mnar_best3_train_long}\\
\toprule
Dataset & Metric & CAHMD & DiffPuter & ReMasker & HyperImpute & IGRM \\
\midrule
\endfirsthead
\toprule
Dataset & Metric & CAHMD & DiffPuter & ReMasker & HyperImpute & IGRM \\
\midrule
\endhead
\midrule
\multicolumn{7}{r}{\emph{Continued on next page}} \\
\endfoot
\bottomrule
\endlastfoot
Adult & MAE \(\downarrow\) & \best{0.411} & 0.489 & \second{0.474} & 0.522 & 0.566 \\
 & RMSE \(\downarrow\) & \second{0.845} & 0.891 & \best{0.832} & 0.891 & 0.925 \\
 & ACC \(\uparrow\) & \best{0.730} & 0.681 & \second{0.720} & 0.699 & 0.688 \\
\midrule
Bean & MAE \(\downarrow\) & \best{0.080} & 0.152 & \second{0.111} & 0.118 & 0.123 \\
 & RMSE \(\downarrow\) & \best{0.260} & 0.524 & \second{0.278} & 0.293 & 0.296 \\
\midrule
California & MAE \(\downarrow\) & \best{0.262} & 0.348 & \second{0.310} & 0.344 & 0.321 \\
 & RMSE \(\downarrow\) & \best{0.484} & 0.587 & \second{0.517} & 0.584 & 0.524 \\
\midrule
Default & MAE \(\downarrow\) & \best{0.188} & \second{0.260} & 0.351 & 0.358 & 0.462 \\
 & RMSE \(\downarrow\) & \best{0.636} & 0.800 & 0.788 & \second{0.727} & 0.847 \\
 & ACC \(\uparrow\) & \best{0.763} & 0.740 & \best{0.763} & \second{0.759} & 0.743 \\
\midrule
Gesture & MAE \(\downarrow\) & \best{0.248} & 0.379 & \second{0.326} & 0.365 & 0.360 \\
 & RMSE \(\downarrow\) & \best{0.666} & 0.895 & \second{0.681} & 0.712 & 0.703 \\
\midrule
Letter & MAE \(\downarrow\) & \best{0.275} & 0.336 & \second{0.329} & 0.413 & 0.392 \\
 & RMSE \(\downarrow\) & \best{0.419} & 0.513 & \second{0.465} & 0.588 & 0.537 \\
\midrule
Magic & MAE \(\downarrow\) & \best{0.401} & 0.440 & 0.436 & \second{0.433} & \best{0.401} \\
 & RMSE \(\downarrow\) & 0.699 & 0.716 & \second{0.691} & 0.711 & \best{0.638} \\
\midrule
News & MAE \(\downarrow\) & \best{0.227} & 0.312 & 0.288 & \second{0.274} & 0.472 \\
 & RMSE \(\downarrow\) & \best{0.528} & 0.665 & 0.594 & \second{0.590} & 0.786 \\
 & ACC \(\uparrow\) & \second{0.453} & 0.443 & \best{0.470} & 0.427 & 0.426 \\
\midrule
Shoppers & MAE \(\downarrow\) & \best{0.286} & 0.363 & 0.376 & \second{0.359} & 0.528 \\
 & RMSE \(\downarrow\) & 0.793 & 0.843 & \best{0.774} & \second{0.786} & 0.922 \\
 & ACC \(\uparrow\) & \best{0.594} & 0.554 & 0.579 & \second{0.588} & 0.575 \\
\end{longtable}
\endgroup

\clearpage
\begingroup
\normalsize
\setlength{\tabcolsep}{3.8pt}
\renewcommand{\arraystretch}{1.08}
\begin{longtable}{@{}llccccc@{}}
\caption{\textbf{Out-of-sample tabular imputation.}
MNAR 30\% performance averaged over 5 random missingness realizations. MAE/RMSE are reported for all datasets; ACC only for hybrid datasets. \best{Bold}=best; \second{underline}=second best.}
\label{tab:mnar_best3_test_long}\\
\toprule
Dataset & Metric & CAHMD & DiffPuter & ReMasker & HyperImpute & IGRM \\
\midrule
\endfirsthead
\toprule
Dataset & Metric & CAHMD & DiffPuter & ReMasker & HyperImpute & IGRM \\
\midrule
\endhead
\midrule
\multicolumn{7}{r}{\emph{Continued on next page}} \\
\endfoot
\bottomrule
\endlastfoot
Adult & MAE \(\downarrow\) & \best{0.417} & \second{0.483} & 0.505 & 0.540 & 1.290 \\
 & RMSE \(\downarrow\) & \best{0.827} & 0.890 & \second{0.874} & 0.936 & 1.599 \\
 & ACC \(\uparrow\) & \best{0.742} & 0.684 & \second{0.721} & 0.702 & 0.398 \\
\midrule
Bean & MAE \(\downarrow\) & \best{0.077} & 0.122 & \second{0.121} & 0.128 & 1.145 \\
 & RMSE \(\downarrow\) & \best{0.245} & 0.328 & \second{0.280} & 0.307 & 1.413 \\
\midrule
California & MAE \(\downarrow\) & \best{0.272} & 0.329 & \second{0.311} & 0.360 & 1.275 \\
 & RMSE \(\downarrow\) & \best{0.504} & 0.560 & \second{0.515} & 0.603 & 1.620 \\
\midrule
Default & MAE \(\downarrow\) & \best{0.190} & \second{0.254} & 0.356 & 0.306 & 1.374 \\
 & RMSE \(\downarrow\) & \best{0.586} & 0.711 & 0.736 & \second{0.692} & 1.746 \\
 & ACC \(\uparrow\) & \second{0.759} & 0.745 & \best{0.769} & 0.742 & 0.252 \\
\midrule
Gesture & MAE \(\downarrow\) & \best{0.229} & \second{0.325} & \second{0.325} & 0.354 & 1.429 \\
 & RMSE \(\downarrow\) & \best{0.582} & 0.713 & \second{0.661} & 0.663 & 1.709 \\
\midrule
Letter & MAE \(\downarrow\) & \best{0.268} & \second{0.304} & 0.336 & 0.417 & 1.052 \\
 & RMSE \(\downarrow\) & \best{0.406} & \second{0.471} & 0.480 & 0.602 & 1.319 \\
\midrule
Magic & MAE \(\downarrow\) & \best{0.415} & \second{0.430} & 0.448 & 0.433 & 1.175 \\
 & RMSE \(\downarrow\) & 0.737 & \second{0.707} & 0.721 & \best{0.690} & 1.499 \\
\midrule
News & MAE \(\downarrow\) & \best{0.229} & 0.305 & 0.326 & \second{0.298} & 1.423 \\
 & RMSE \(\downarrow\) & \best{0.514} & \second{0.649} & 3.910 & 7.906 & 4.638 \\
 & ACC \(\uparrow\) & 0.442 & \second{0.443} & \best{0.463} & 0.422 & 0.165 \\
\midrule
Shoppers & MAE \(\downarrow\) & \best{0.292} & \second{0.348} & 0.370 & 0.365 & 1.175 \\
 & RMSE \(\downarrow\) & \best{0.744} & 0.785 & \second{0.754} & 0.781 & 1.549 \\
 & ACC \(\uparrow\) & \best{0.605} & 0.575 & \second{0.580} & 0.564 & 0.382 \\
\end{longtable}
\endgroup

\begin{figure*}[h!]
    \centering
    \includegraphics[width=0.9\textwidth]{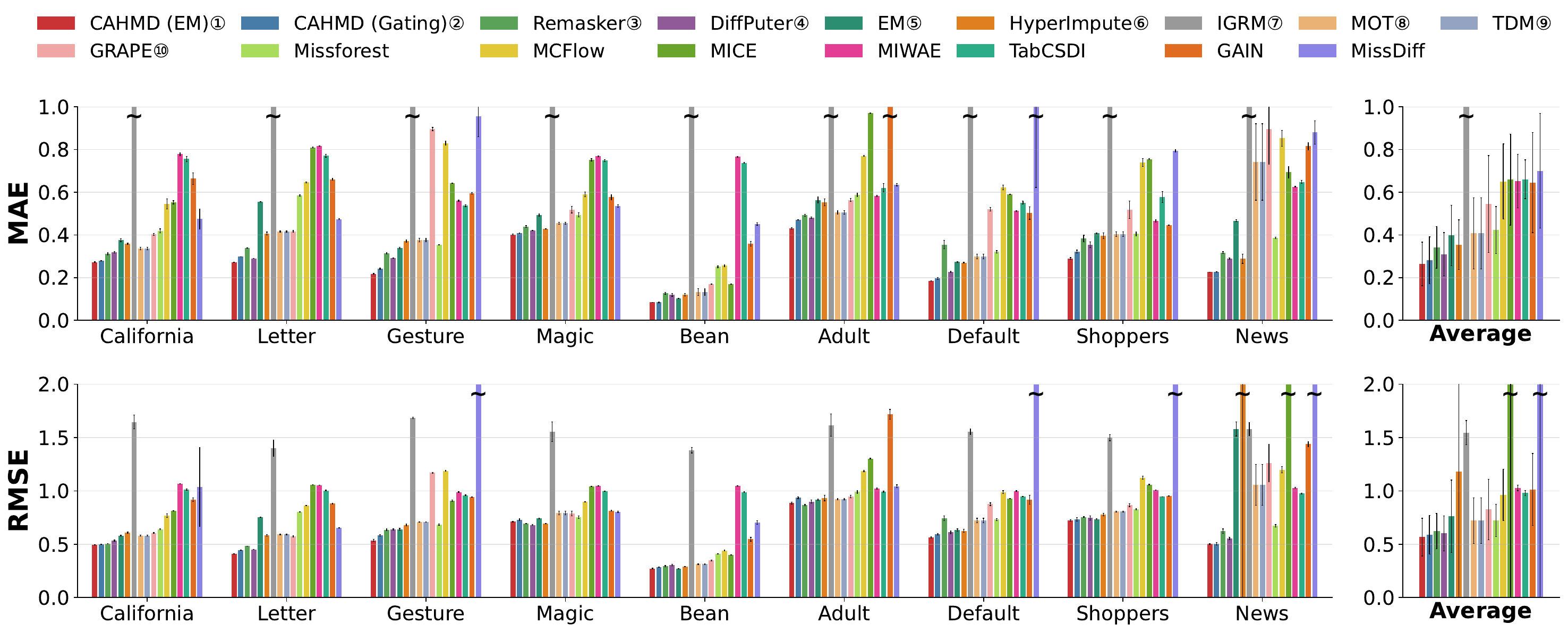}
    \caption{\textbf{Continuous Data Imputation (MCAR Test).} Comparison of MAE and RMSE on continuous features under MCAR mechanism (Test set / Out-of-sample).}
    \label{fig:app_mcar_test_cont}
\end{figure*}

\begin{figure*}[t]
    \centering
    \includegraphics[width=0.9\textwidth]{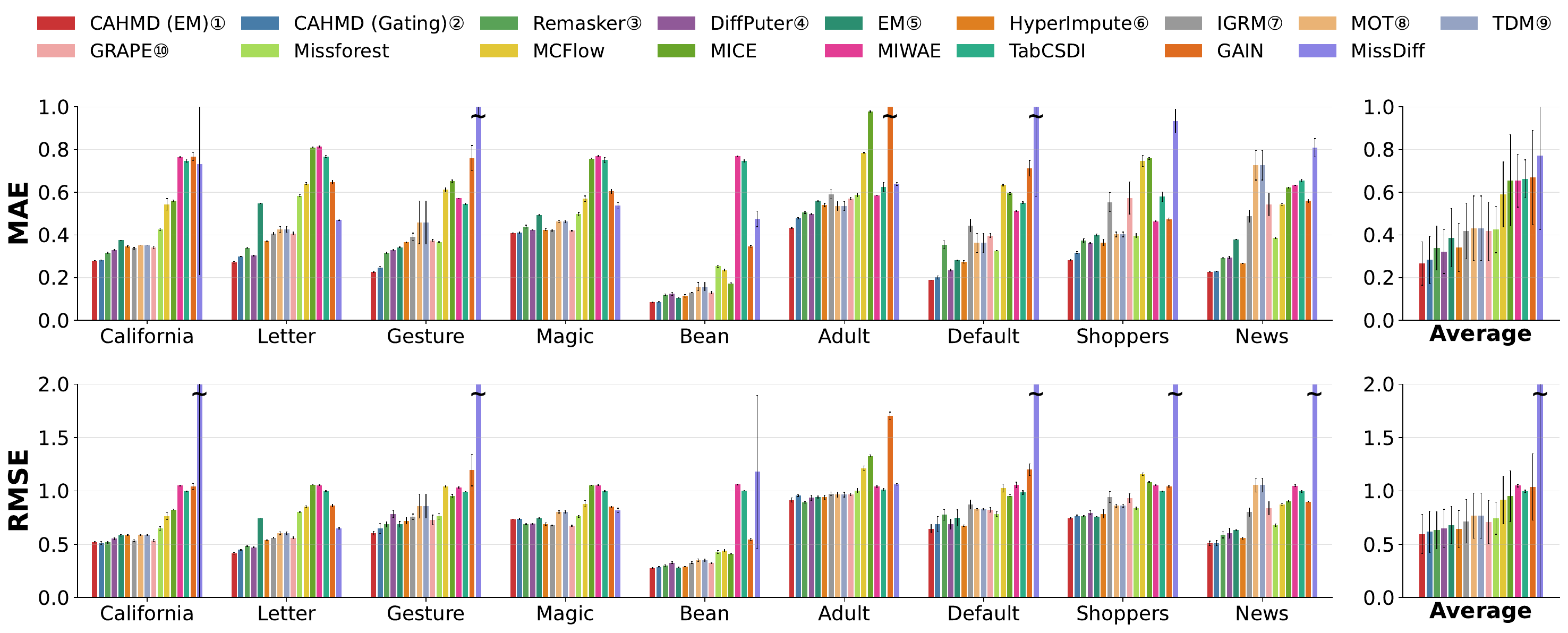}
    \caption{\textbf{Continuous Data Imputation (MCAR Train).} Comparison of MAE and RMSE on continuous features under MCAR mechanism (Train set / In-sample).}
    \label{fig:app_mcar_train_cont}
\end{figure*}

\begin{figure*}[t]
    \centering
    \includegraphics[width=0.9\textwidth]{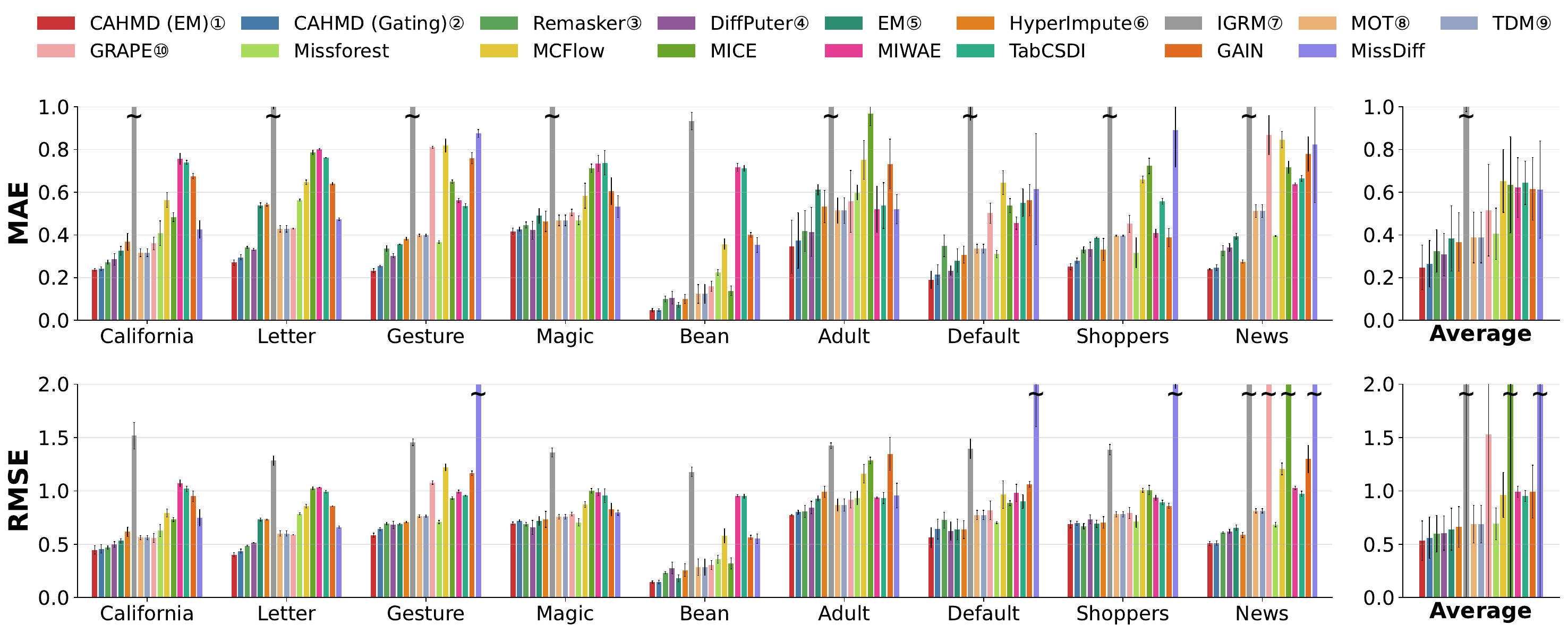}
    \caption{\textbf{Continuous Data Imputation (MAR Test).} Comparison of MAE and RMSE on continuous features under MAR mechanism (Test set / Out-of-sample).}
    \label{fig:app_mar_test_cont}
\end{figure*}

\begin{figure*}[t]
    \centering
    \includegraphics[width=0.9\textwidth]{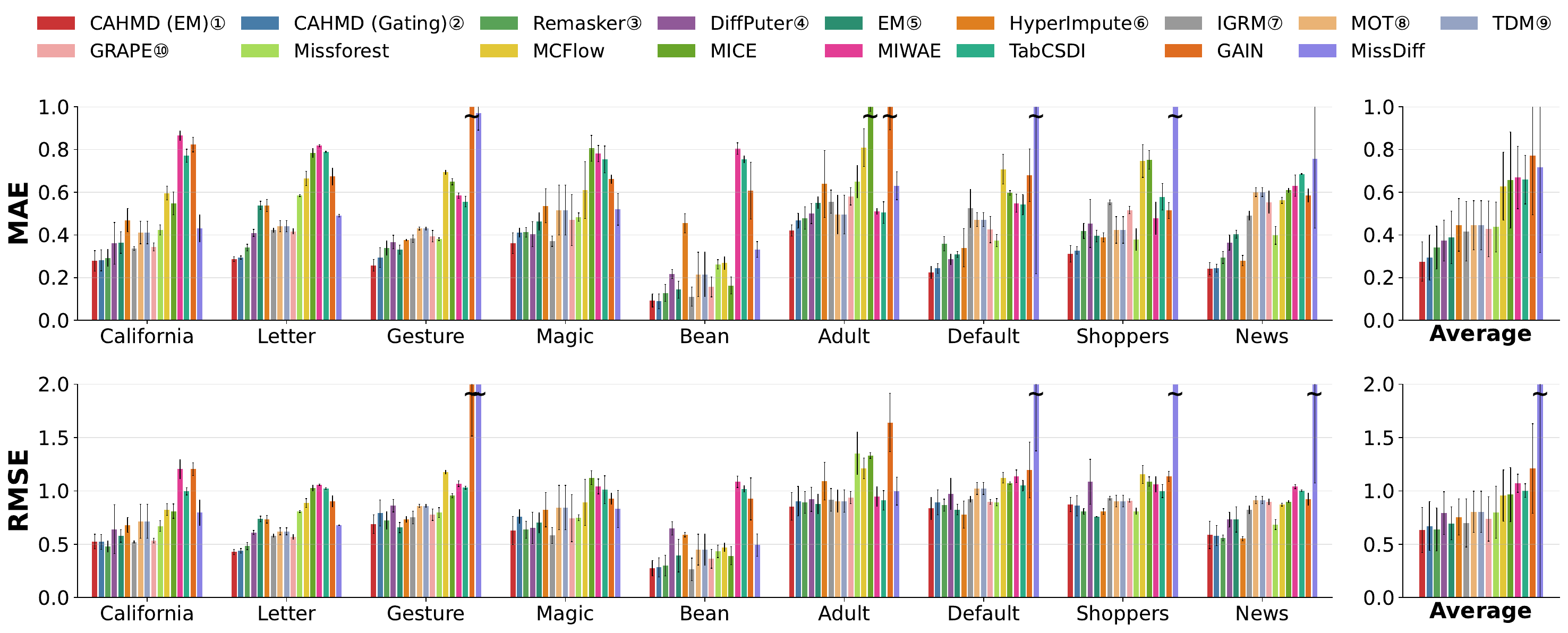}
    \caption{\textbf{Continuous Data Imputation (MAR Train).} Comparison of MAE and RMSE on continuous features under MAR mechanism (Train set / In-sample).}
    \label{fig:app_mar_train_cont}
\end{figure*}

\begin{figure*}[t]
    \centering
    \includegraphics[width=0.8\textwidth]{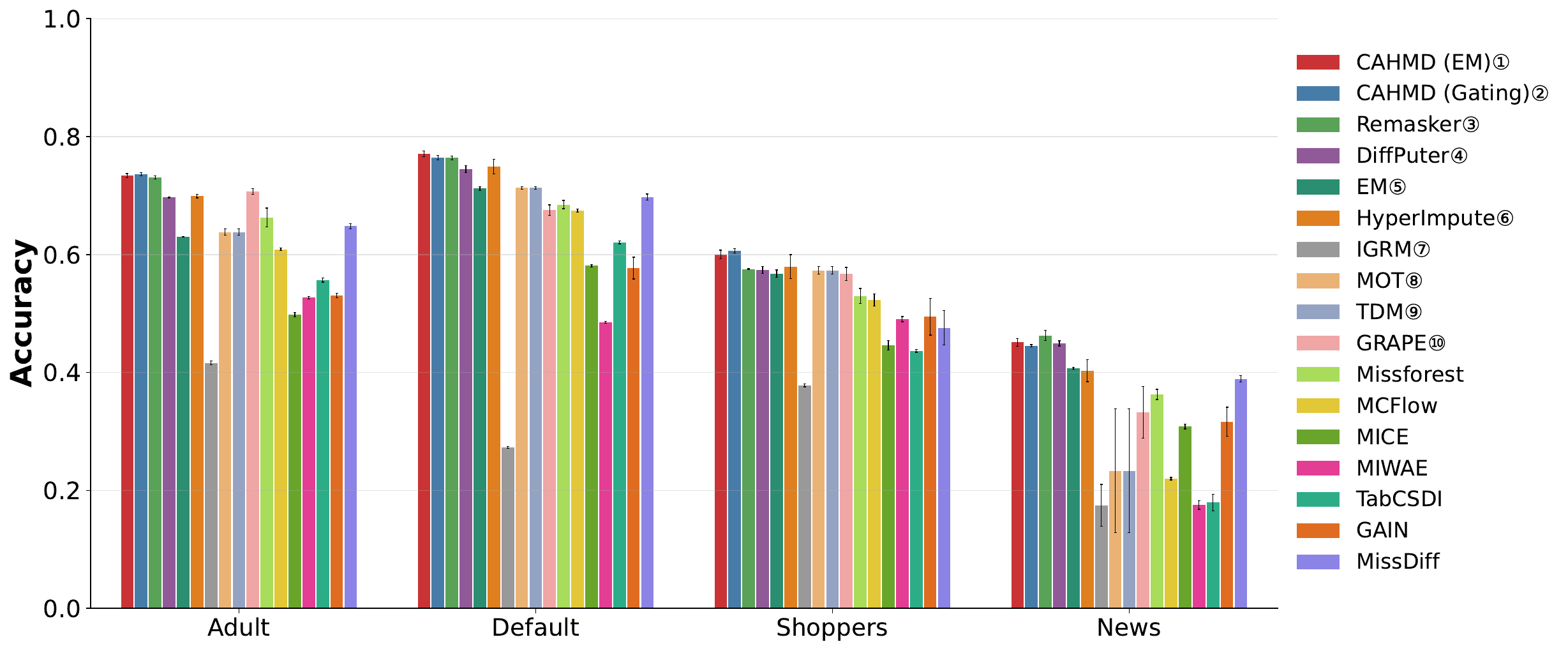}
    \caption{\textbf{Discrete Data Imputation (MCAR Test).} Comparison of Accuracy on discrete features under MCAR mechanism (Test set / Out-of-sample).}
    \label{fig:app_mcar_test_disc}
\end{figure*}

\begin{figure*}[t]
    \centering
    \includegraphics[width=0.8\textwidth]{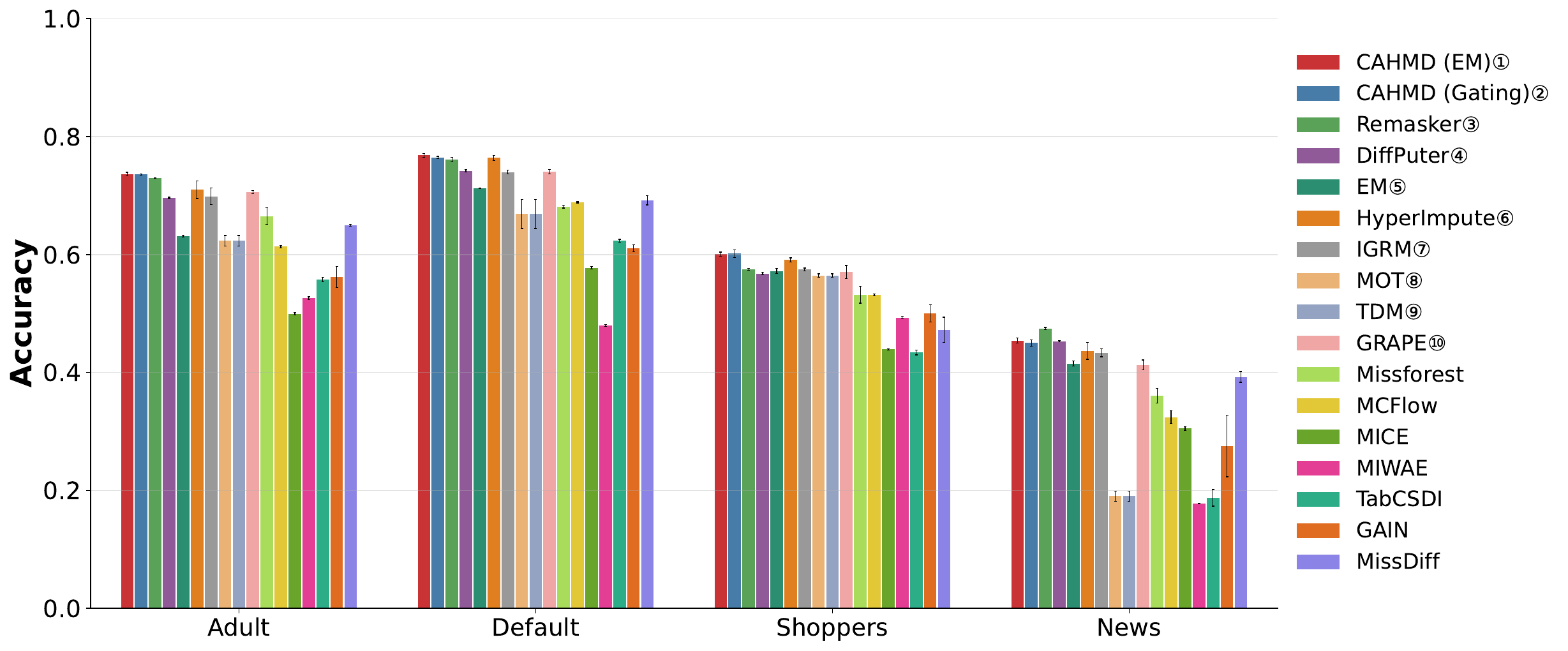}
    \caption{\textbf{Discrete Data Imputation (MCAR Train).} Comparison of Accuracy on discrete features under MCAR mechanism (Train set / In-sample).}
    \label{fig:app_mcar_train_disc}
\end{figure*}

\begin{figure*}[ht]
    \centering
    \includegraphics[width=0.8\textwidth]{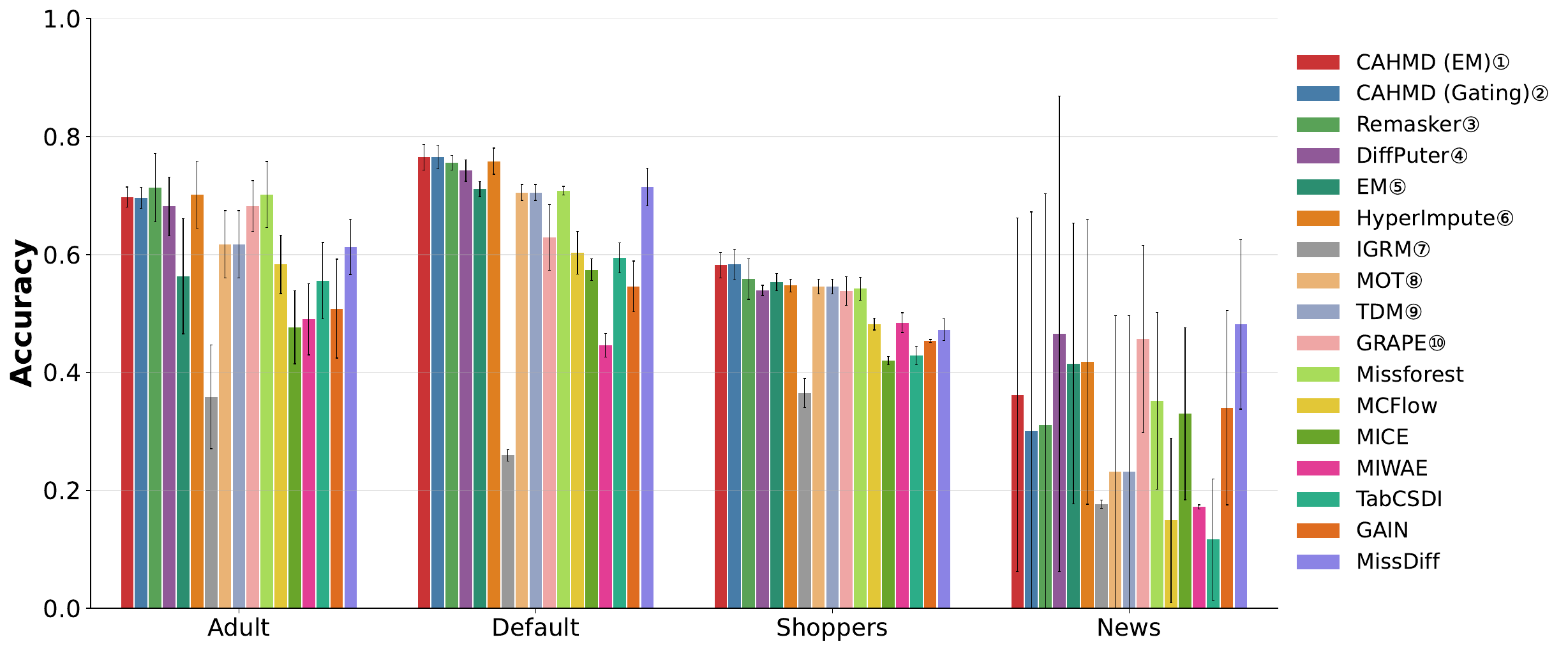}
    \caption{\textbf{Discrete Data Imputation (MAR Test).} Comparison of Accuracy on discrete features under MAR mechanism (Test set / Out-of-sample).}
    \label{fig:app_mar_test_disc}
\end{figure*}

\begin{figure*}[t]
    \centering
    \includegraphics[width=0.8\textwidth]{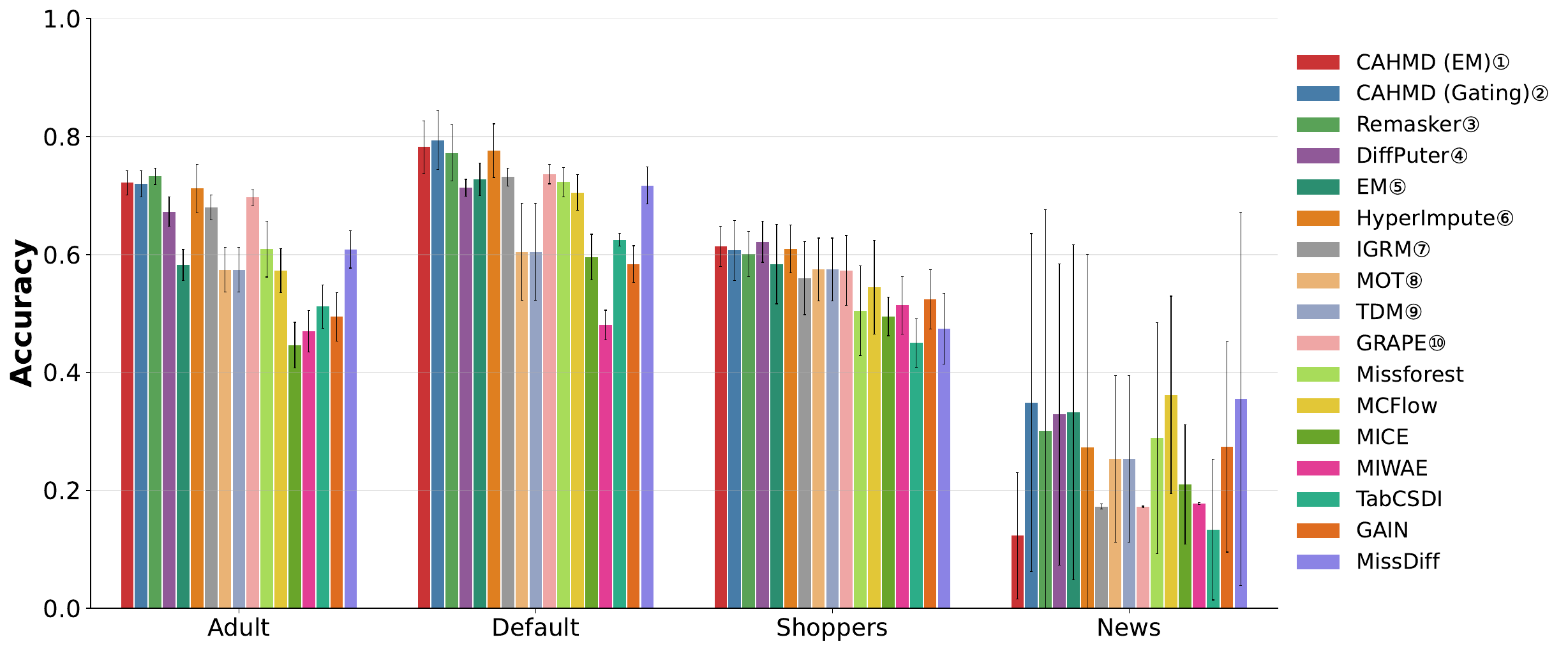}
    \caption{\textbf{Discrete Data Imputation (MAR Train).} Comparison of Accuracy on discrete features under MAR mechanism (Train set / In-sample).}
    \label{fig:app_mar_train_disc}
\end{figure*}

\begin{table*}[t]
\centering
\caption{\textbf{Out-of-sample image imputation results.}
Test-set RMSE, FID, and LPIPS (all lower is better). \best{Bold}=best; \second{underline}=second best.}
\label{app:tab:image_heldout_results}
\vspace{-3pt}
\renewcommand{\arraystretch}{1.12}
\setlength{\tabcolsep}{4.2pt}
\small
\resizebox{0.985\textwidth}{!}{
\begin{tabular}{
l
c c c c c c
c c c c c c
}
\toprule
& \multicolumn{6}{c}{\textbf{FMNIST}} & \multicolumn{6}{c}{\textbf{CIFAR-10}} \\
\cmidrule(lr){2-7}\cmidrule(lr){8-13}
& \multicolumn{3}{c}{Block (30\%)} & \multicolumn{3}{c}{MNAR}
& \multicolumn{3}{c}{Block (30\%)} & \multicolumn{3}{c}{MNAR} \\
\cmidrule(lr){2-4}\cmidrule(lr){5-7}\cmidrule(lr){8-10}\cmidrule(lr){11-13}
\textbf{Method}
& RMSE & FID & LPIPS
& RMSE & FID & LPIPS
& RMSE & FID & LPIPS
& RMSE & FID & LPIPS \\
\midrule
AmbientDiff & \best{0.131} & 10.15 & 0.068 & \best{0.104} & \second{4.83} & \best{0.032} & \best{0.153} & 27.77 & 0.198 & 0.132 & 24.29 & 0.170 \\
DiffPuter   & 0.189 & \best{3.91} & \second{0.064} & 0.215 & 27.63 & 0.108 & 0.224 & \second{15.56} & \second{0.190} & 0.115 & \second{21.93} & \second{0.109} \\
CSDI        & 0.215 & 36.62 & 0.141 & \second{0.114} & \best{4.52} & \second{0.033} & 0.196 & 34.58 & 0.232 & \second{0.103} & 48.73 & 0.188 \\
PRDIM       & 0.455 & 89.70 & 0.315 & 0.429 & 140.6 & 0.312 & 0.246 & 50.39 & 0.275 & 0.129 & 53.80 & 0.225 \\
MisGAN      & 0.213 & 16.51 & 0.101 & 0.311 & 76.72 & 0.189 & 0.247 & 33.56 & 0.261 & 0.266 & 134.4 & 0.441 \\
MCFlow      & 0.368 & 59.01 & 0.184 & 0.219 & 48.05 & 0.152 & 0.463 & 99.09 & 0.362 & 0.382 & 179.9 & 0.527 \\
\addlinespace[0.25em]
\midrule
\rowcolor{black!4}
\textbf{CAHMD (Ours)}
& \second{0.151} & \second{6.65} & \best{0.058}
& 0.122 & 5.81 & 0.040
& \second{0.189} & \best{12.34} & \best{0.160}
& \best{0.040} & \best{9.29} & \best{0.036} \\
\midrule
\addlinespace[0.45em]
& \multicolumn{6}{c}{\textbf{CelebA}} & \multicolumn{6}{c}{\textbf{Tiny-ImageNet}} \\
\cmidrule(lr){2-7}\cmidrule(lr){8-13}
& \multicolumn{3}{c}{Block (30\%)} & \multicolumn{3}{c}{MNAR}
& \multicolumn{3}{c}{Block (30\%)} & \multicolumn{3}{c}{MNAR} \\
\cmidrule(lr){2-4}\cmidrule(lr){5-7}\cmidrule(lr){8-10}\cmidrule(lr){11-13}
\textbf{Method}
& RMSE & FID & LPIPS
& RMSE & FID & LPIPS
& RMSE & FID & LPIPS
& RMSE & FID & LPIPS \\
\midrule
AmbientDiff & \best{0.131} & 10.17 & 0.113 & 0.118 & 18.61 & \second{0.109} & \best{0.175} & 30.44 & 0.230 & 0.175 & 27.88 & 0.210 \\
DiffPuter   & 0.194 & \best{1.84} & \second{0.100} & 0.199 & 74.66 & 0.266 & 0.258 & 26.65 & 0.239 & 0.197 & \best{10.44} & \second{0.118} \\
CSDI        & 0.217 & 66.45 & 0.250 & 0.094 & \second{16.66} & 0.112 & 0.238 & 29.47 & 0.228 & \second{0.139} & 23.86 & 0.193 \\
PRDIM       & 0.408 & 122.1 & 0.431 & \second{0.092} & 17.87 & 0.127 & 0.304 & 72.05 & 0.288 & 0.162 & 24.92 & 0.220 \\
MisGAN      & 0.469 & 30.34 & 0.188 & 1.029 & 204.2 & 0.528 & 0.510 & \second{26.51} & \second{0.223} & 1.009 & 86.31 & 0.486 \\
MCFlow      & 0.204 & 62.82 & 0.218 & 0.193 & 69.67 & 0.280 & 0.224 & 62.54 & 0.302 & 0.222 & 56.58 & 0.298 \\
\addlinespace[0.25em]
\midrule
\rowcolor{black!4}
\textbf{CAHMD (Ours)}
& \second{0.138} & \second{5.19} & \best{0.090}
& \best{0.033} & \best{4.73} & \best{0.033}
& \second{0.201} & \best{12.23} & \best{0.163}
& \best{0.132} & \second{16.09} & \best{0.114} \\
\bottomrule
\end{tabular}
}
\vspace{-8pt}
\end{table*}

\clearpage
\subsection{Supplementary results for image experiments}
\label{app:sec:supp_image_experiments}
We compare image completions on CelebA, Tiny-ImageNet, CIFAR-10, and FMNIST under block missingness and MNAR.

\begin{figure}[ht]
    \centering
    \includegraphics[width=0.9\textwidth]{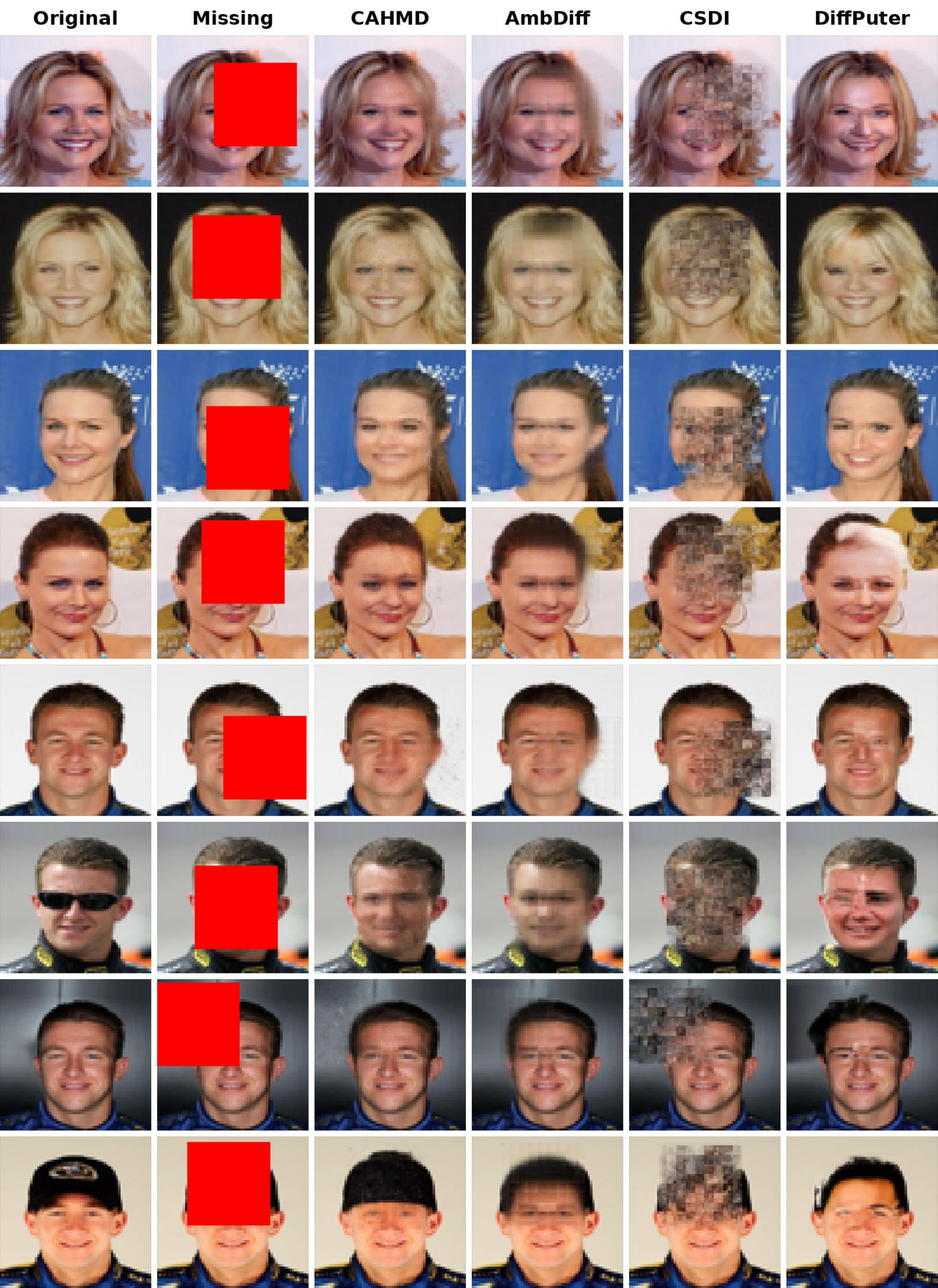}
    \caption{\textbf{Qualitative comparison on CelebA (Block 30\%).} Visual results of imputed samples where a $30\%$ block is missing. CAHMD recovers high-fidelity facial features compared to baselines.}
    \label{fig:app_celeb_block}
\end{figure}
\clearpage

\begin{figure}[p]
    \centering
    \includegraphics[width=0.9\textwidth]{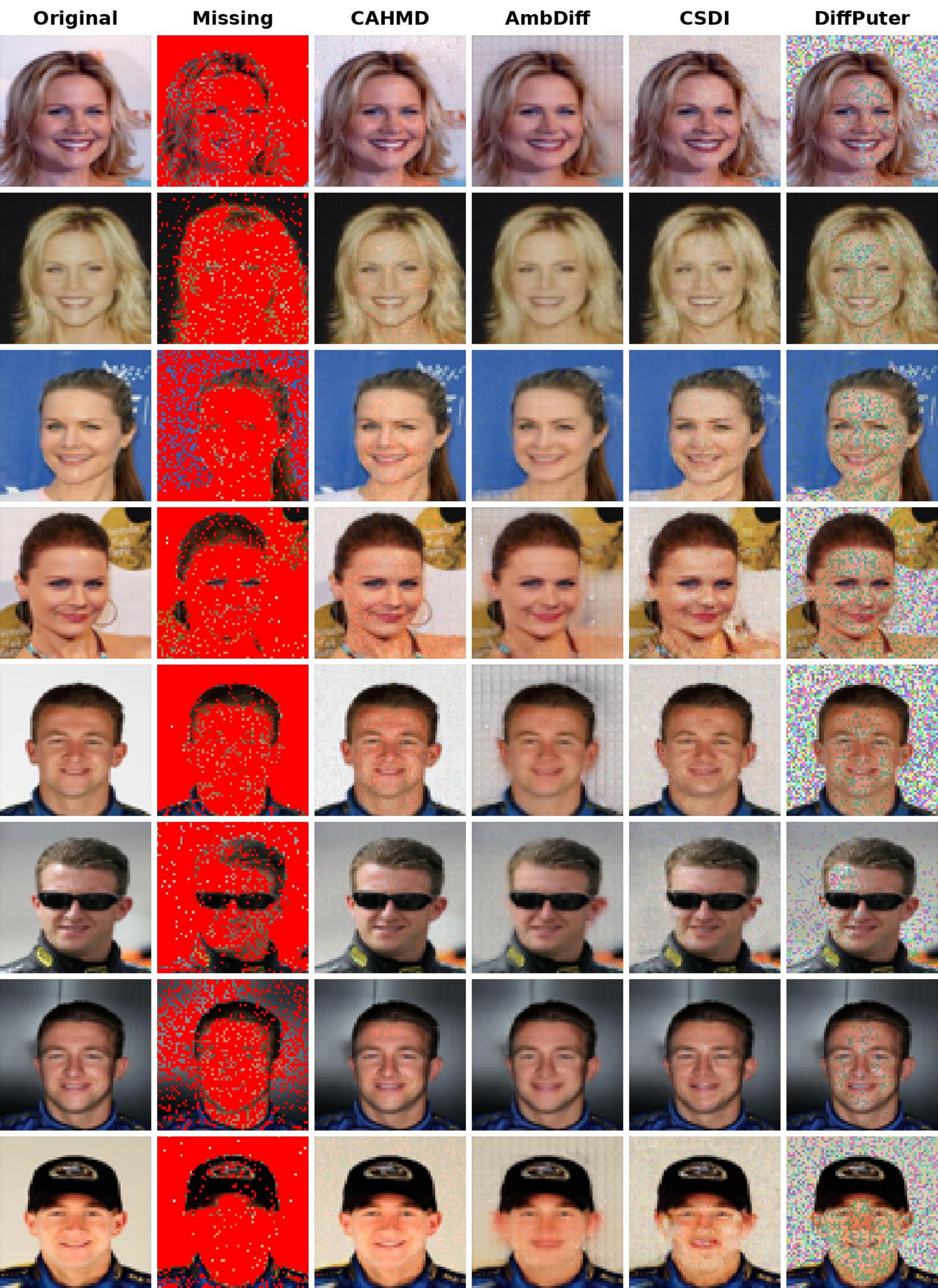}
    \caption{\textbf{Qualitative comparison on CelebA (MNAR).} Visual results of imputed samples under the MNAR mechanism.}
    \label{fig:app_celeb_mnar}
\end{figure}
\clearpage

\begin{figure}[p]
    \centering
    \includegraphics[width=0.9\textwidth]{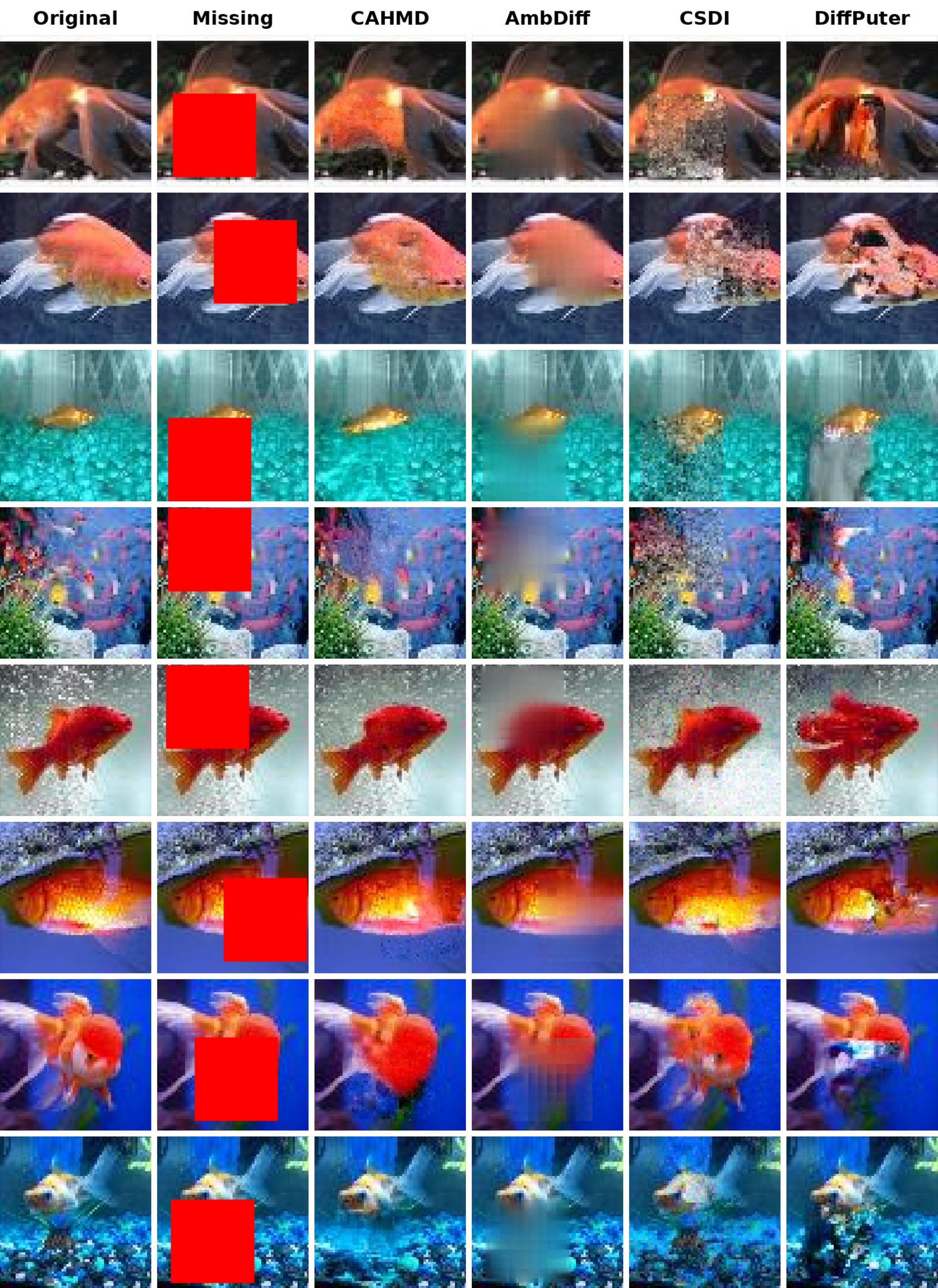}
    \caption{\textbf{Qualitative comparison on Tiny-ImageNet (Block 30\%).} Visual results of imputed samples where a $30\%$ block is missing.}
    \label{fig:app_tiny_block}
\end{figure}
\clearpage

\begin{figure}[p]
    \centering
    \includegraphics[width=0.9\textwidth]{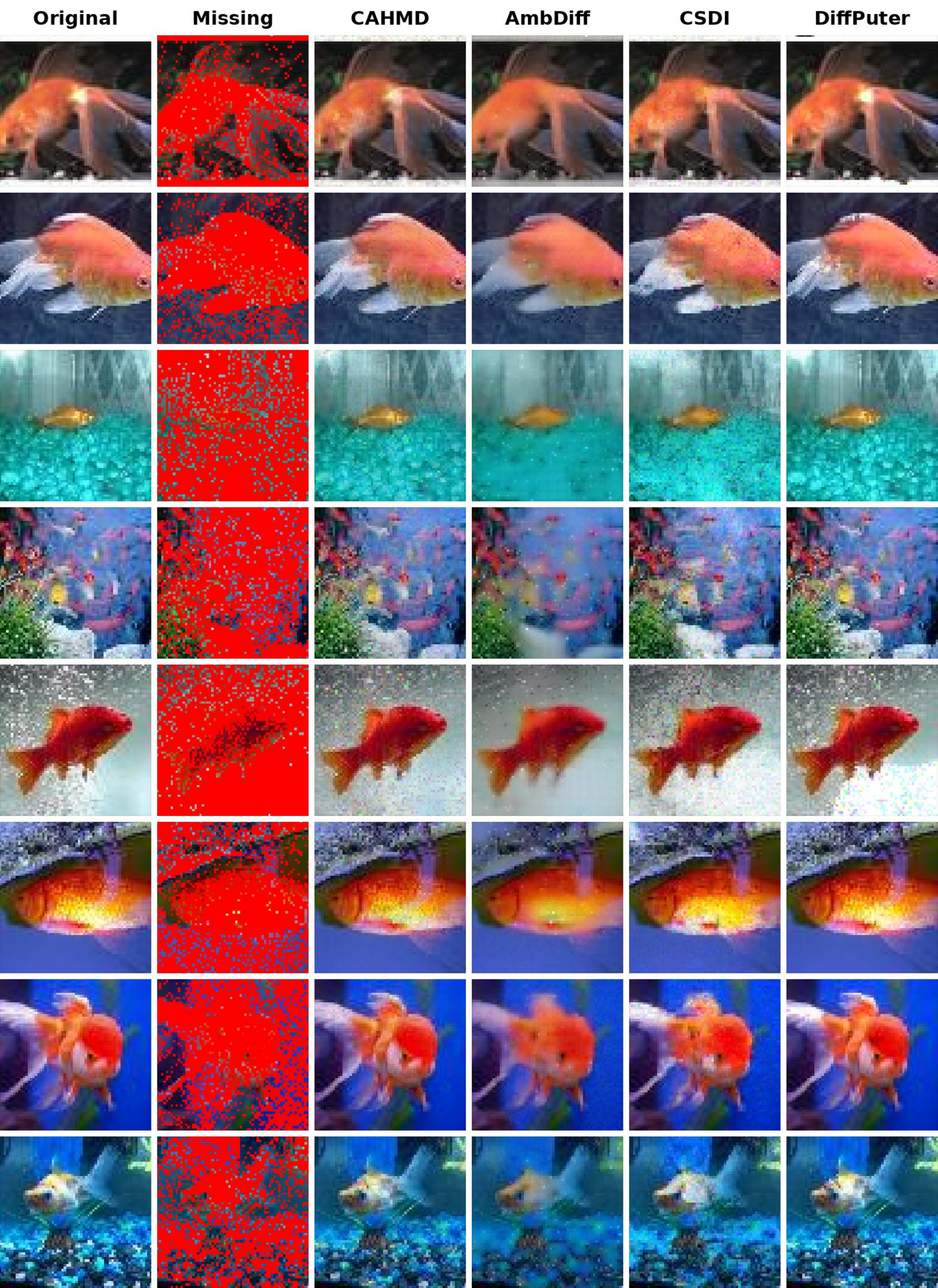}
    \caption{\textbf{Qualitative comparison on Tiny-ImageNet (MNAR).} Visual results of imputed samples under the MNAR mechanism.}
    \label{fig:app_tiny_mnar}
\end{figure}
\clearpage

\begin{figure}[p]
    \centering
    \includegraphics[width=0.9\textwidth]{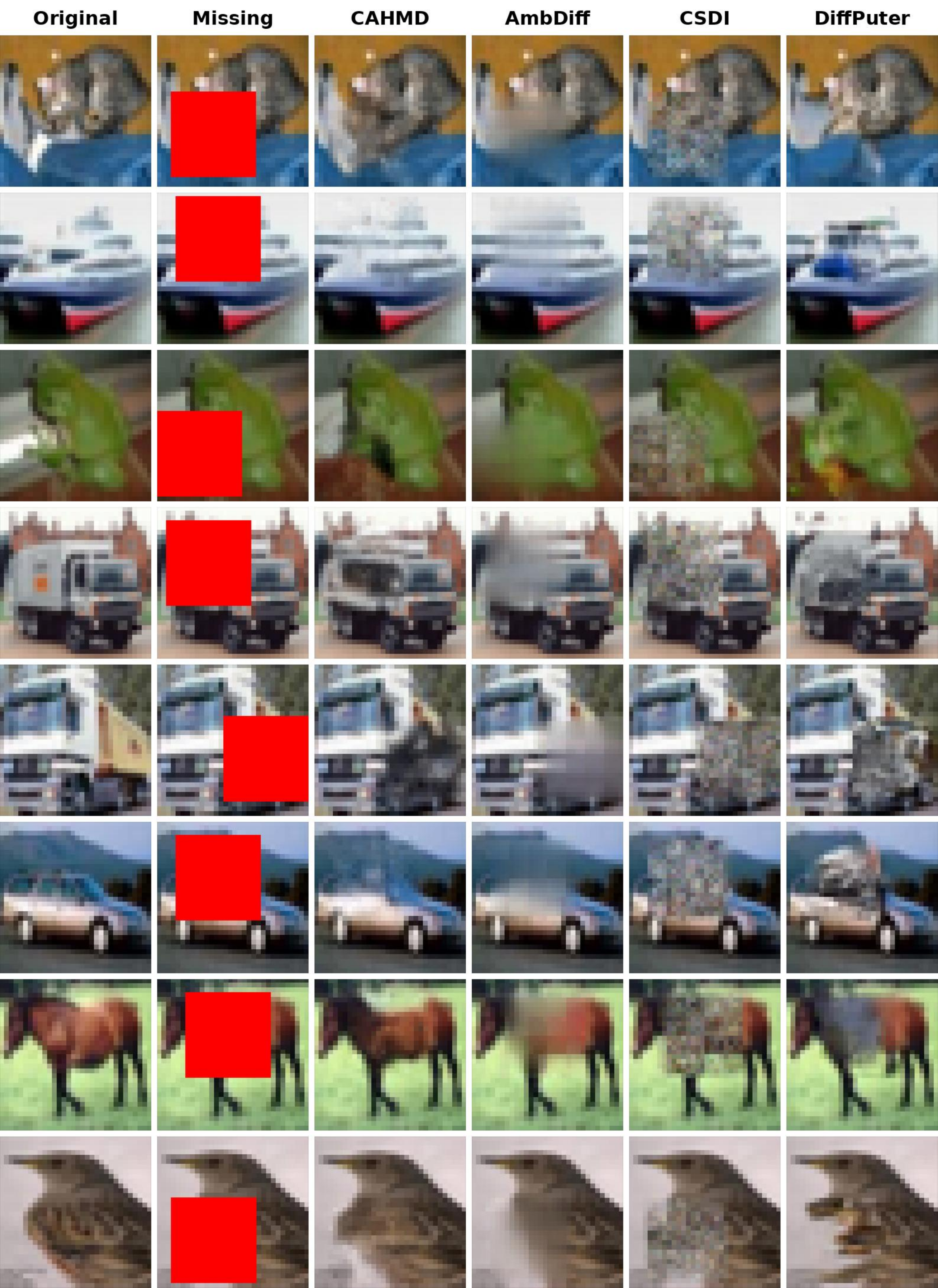}
    \caption{\textbf{Qualitative comparison on CIFAR-10 (Block 30\%).} Visual results of imputed samples where a $30\%$ block is missing.}
    \label{fig:app_cifar_block}
\end{figure}
\clearpage

\begin{figure}[p]
    \centering
    \includegraphics[width=0.9\textwidth]{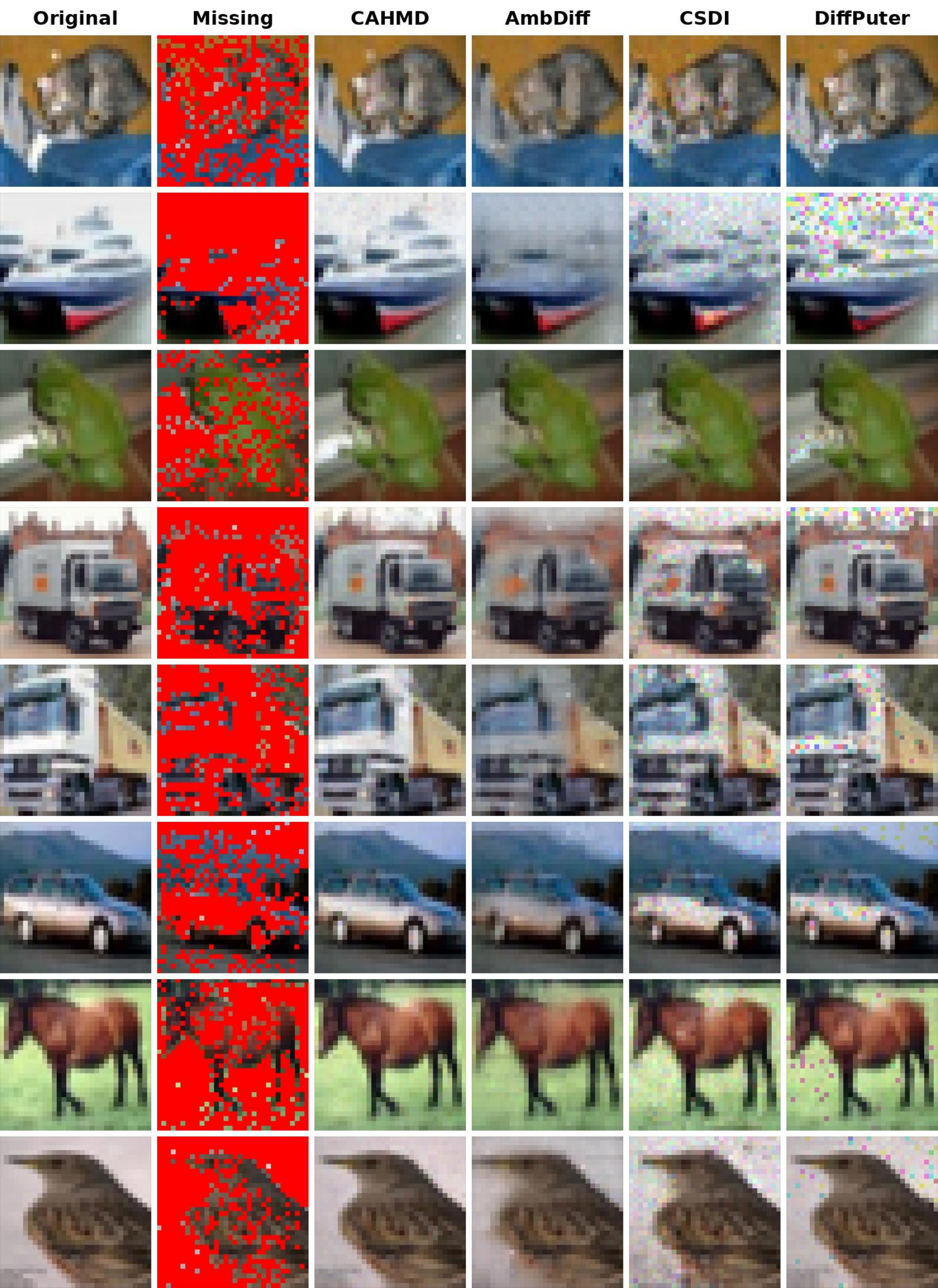}
    \caption{\textbf{Qualitative comparison on CIFAR-10 (MNAR).} Visual results of imputed samples under the MNAR mechanism.}
    \label{fig:app_cifar_mnar}
\end{figure}
\clearpage

\begin{figure}[p]
    \centering
    \includegraphics[width=0.9\textwidth]{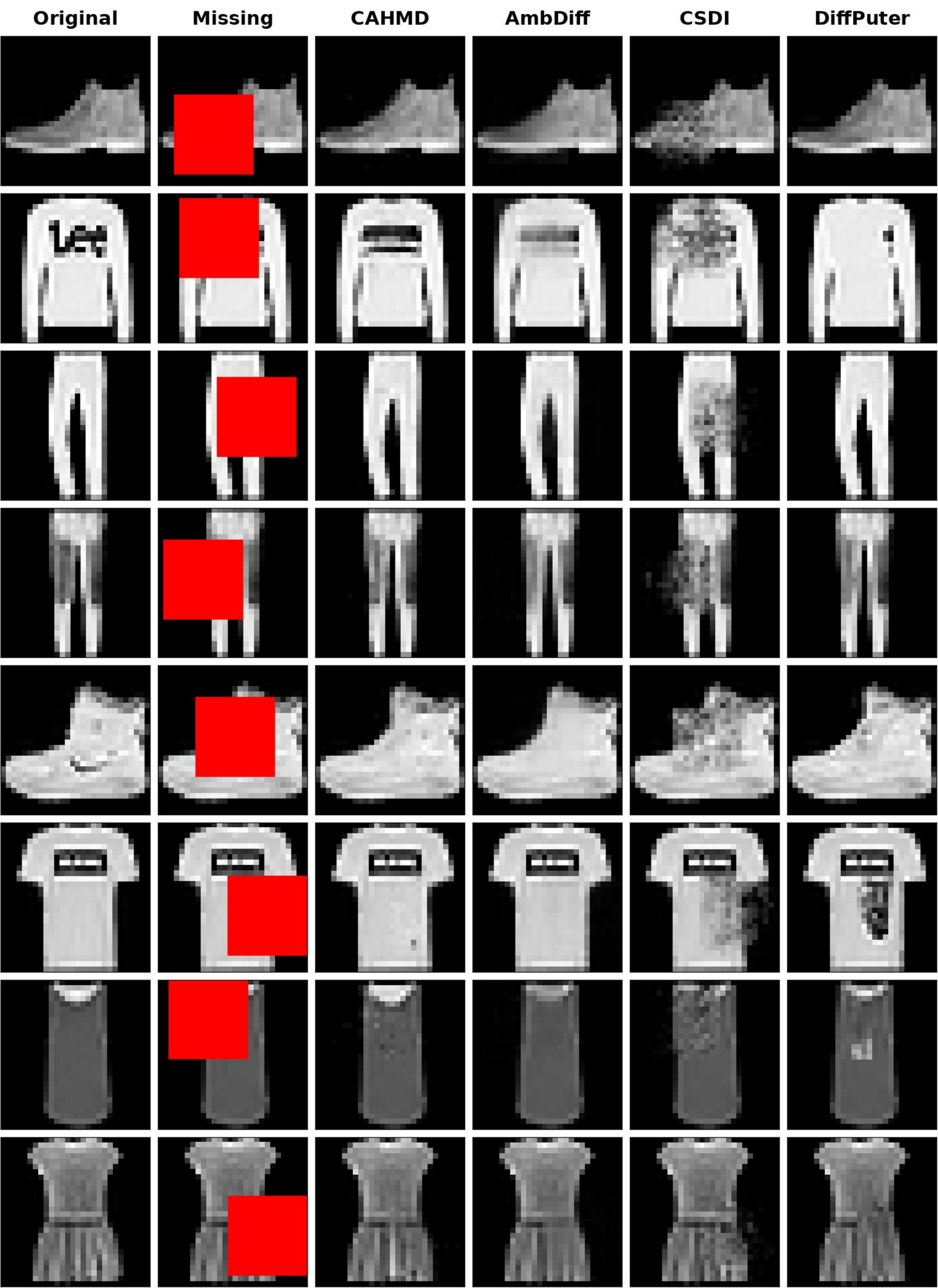}
    \caption{\textbf{Qualitative comparison on FMNIST (Block 30\%).} Visual results of imputed samples where a $30\%$ block is missing.}
    \label{fig:app_fmnist_block}
\end{figure}
\clearpage

\begin{figure}[p]
    \centering
    \includegraphics[width=0.9\textwidth]{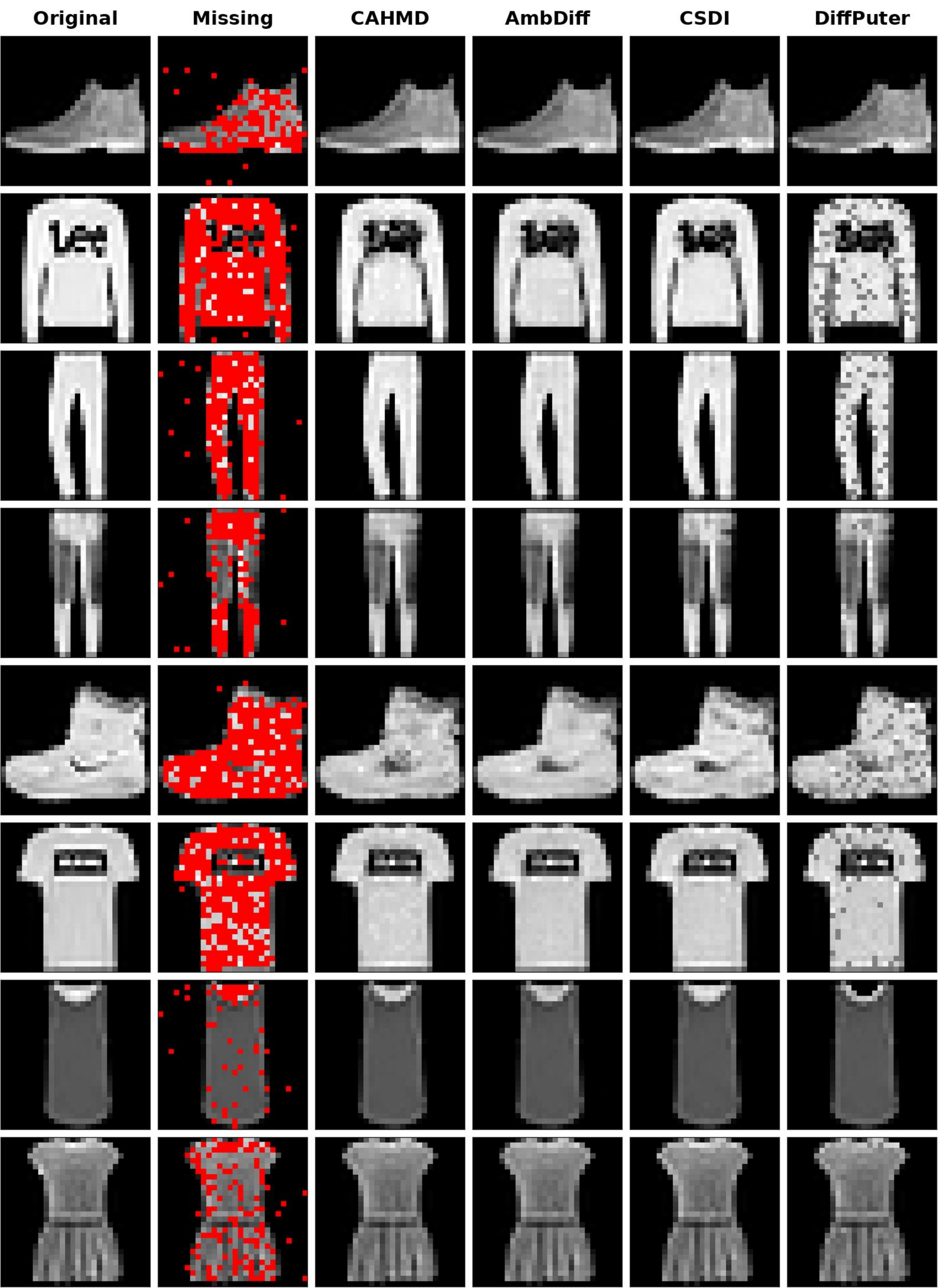}
    \caption{\textbf{Qualitative comparison on FMNIST (MNAR).} Visual results of imputed samples under the MNAR mechanism.}
    \label{fig:app_fmnist_mnar}
\end{figure}
\clearpage
\raggedbottom
\subsection{Supplementary results for image with captions experiments}
\label{app:sec:supp_image_with_caption_experiments}

The following IU X-Ray examples show CAHMD's imputed images and report findings.

\vspace{6pt}
\xrayblock{0000}
{the cardiac \green{silhouette} \green{and} media\green{st}inum \green{size} \green{are} within \green{normal} limits. there \green{is} no pulmonary \green{ed}ema. there is no \green{focal} consolidation. \green{there} are no \green{xxxx} of \green{a} \green{p}leural e\green{ff}usion\green{.} there \green{is} \green{no} evidence of \green{p}neumothorax.}
{the cardiac \blue{silhouette} \blue{and} media\blue{st}inum \red{are} \blue{are} within \blue{normal} limits. there \blue{is} no pulmonary \blue{ed}ema. there is no \blue{focal} consolidation. \blue{there} are no \blue{xxxx} of \red{no} \blue{p}leural e\blue{ff}usion\blue{.} there \red{there} \red{no} evidence of \blue{p}neumothorax.}
\vspace{0.5cm}

\xrayblock{0001}
{\green{borderline} \green{card}iome\green{gal}y. mid\green{line} stern\green{oto}my \green{x}xxx. enlarged pulmonary arteries\green{.} clear lungs. inferior x\green{x}\green{x}x x\green{x}xx x\green{x}x\green{x}\green{.}}
{\red{lungs.} \blue{card}iome\blue{gal}y. mid\blue{line} stern\blue{oto}my \blue{x}xxx. enlarged pulmonary arteries\blue{.} clear lungs. inferior x\blue{x}\blue{x}x x\blue{x}xx x\blue{x}x\blue{x}\blue{.}}
\vspace{0.5cm}

\xrayblock{0003}
{there are diffuse \green{bilateral} interstitial and alveolar \green{opacities} consistent with chronic \green{obstructive} lung disease and bullous \green{em}physema. \green{there} are irregular \green{opacities in} the left \green{lung} apex, \green{that} could represent a cavitary les\green{ion} in \green{the} left lung \green{apex. there} are}
{there are diffuse \blue{bilateral} interstitial and alveolar \blue{opacities} consistent with chronic \red{lung in lesive} lung disease and bullous \blue{em}physema. \blue{there} are irregular \blue{opacities in} the left \blue{lung} apex, \red{there} could represent a cavitary les\red{ring} in \blue{the} left lung \red{lung lung lungs} are}
\vspace{0.5cm}

\xrayblock{0004}
{heart \green{size and} mediast\green{inal} contour are \green{within normal} limits. there is no focal \green{airs}pace consolidation or suspicious \green{pulmonary} opacity. \green{no} p\green{ne}umothorax or large \green{p}leural \green{eff}usion\green{.} mild degene\green{rative change} of the thora\green{xi}c spine.}
{heart \red{silhouette and} mediast\blue{inal} contour are \blue{within normal} limits. there is no focal \blue{airs}pace consolidation or suspicious \blue{pulmonary} opacity. \blue{no} p\blue{ne}umothorax or large \blue{p}leural \blue{eff}usion\blue{.} mild degene\red{rative changes} of the thora\blue{xi}c spine.}
\vspace{0.5cm}

\xrayblock{0005}
{the \green{cardiac} contours \green{are} normal. \green{xxxx} basilar atelectasis. \green{the lungs} are clear. \green{thora}c s\green{pon}dylosis. lower \green{c}ervic\green{al} \green{xx}xx art\green{hr}itis.}
{the \red{lung} contours \blue{are} normal. \red{xxx of} basilar atelectasis. \blue{the lungs} are clear. \red{ca cacic} s\blue{pon}dylosis. lower \blue{c}ervic\blue{al} \blue{xx}xx art\blue{hr}itis.}
\vspace{0.5cm}

\xrayblock{0007}
{the xx\green{xx} examination \green{consists of} frontal and \green{lateral} radio\green{graphs of} the chest\green{.} the cardiac silhouette is \green{not enlarged.} there has \green{been apparent} interval increase in low \green{density} convex\green{ity} at the left \green{card}iophrenic x\green{xxx.} calcified g\green{ran}uloma is again seen in the right}
{the xx\blue{xx} examination \blue{consists of} frontal and \blue{lateral} radio\blue{graphs of} the chest\blue{.} the cardiac silhouette is \red{mildly..} there has \red{. is} interval increase in low \red{left} convex \red{density} at the left \blue{card}iophrenic x\blue{xxx.} calcified g\blue{ran}uloma is again seen in the right}
\vspace{0.5cm}

\xrayblock{0008}
{the cardiomediast\green{inal} silhouette \green{is} within \green{normal} limits for size \green{and} contour\green{.} the lungs are \green{normally} in\green{f}lated without \green{evidence} of focal airspace \green{disease}, ple\green{ural} effusion, or \green{p}neumothorax. stable ca\green{lci}fied \green{g}ran\green{ulo}ma within the right upper lung\green{.} no \green{acute bone} abnormality\green{...}}
{the cardiomediast\blue{inal} silhouette \blue{is} within \blue{normal} limits for size \blue{and} contour\blue{.} the lungs are \red{lungs} in\blue{f}lated without \blue{evidence} of focal airspace \blue{disease}, ple\blue{ural} effusion, or \blue{p}neumothorax. stable ca\blue{lci}fied \green{g}ran\blue{ulo}ma within the right upper lung \red{within} no \red{acute acute} abnormality\red{ma.}}
\vspace{0.5cm}

\xrayblock{0009}
{cardiomedia\green{stinal} silhouette \green{and} pulmonary vasculature are within \green{normal limits.} lungs are clear. no pne\green{um}oth\green{orax} or pleural \green{effusion.} no acute osseous findings.}
{cardiomediastinal silhouette\red{,} pulmonary vasculature are within \blue{normal limits. the} lungs are clear. no pne\blue{um}oth\blue{orax} or pleural \red{effusions.} no acute osseous findings.}
\vspace{0.5cm}
\clearpage
\flushbottom

\end{document}